\pdfoutput=1
\documentclass[10pt,twocolumn,letterpaper]{article}

\usepackage[pagenumbers]{cvpr} % camera-ready style with page numbers, for the arXiv version

\newcommand{\Loc}{\mathrm{Loc}}
\newcommand{\IoU}{\mathrm{IoU}}
\newcommand{\histset}{\mathcal{H}}

\usepackage{tabularx}
\usepackage{fvextra}            % prompts and outputs, with line breaking
\usepackage{float}              % tables and figures stay where they are written
\usepackage{placeins}           % floats stay inside their section (enabled by \startsupplementary)

\definecolor{cvprblue}{rgb}{0.21,0.49,0.74}
\usepackage[pagebackref,breaklinks,colorlinks,allcolors=cvprblue]{hyperref}
\hypersetup{pdftitle={Grounding One Object at a Time: History Heads Read Generated Boxes to Avoid Repeating Objects in Vision-Language Models},pdfauthor={Yuya Masuda, Tatsuya Harada}}

\newcommand{\widetab}{\footnotesize\setlength{\tabcolsep}{3.5pt}}

\newcommand{\mainsec}[1]{Sec.~\ref{M-#1}}
\newcommand{\mainfig}[2][]{Fig.~\ref{M-#2}#1}   % optional argument: panel letters
\newcommand{\maintab}[1]{Tab.~\ref{M-#1}}

\newcommand{\inputsupp}[1]{%
  \IfFileExists{supp_en/#1.tex}{\input{supp_en/#1}}{%
    \GenericWarning{}{main_en.tex Warning: supp_en/#1.tex not found; part skipped}}}

\makeatletter
\newcommand{\mainlabelalias}[1]{%
  \@ifundefined{r@#1}{}{%
    \expandafter\global\expandafter\let\csname r@M-#1\expandafter\endcsname\csname r@#1\endcsname}}
\AtBeginDocument{%
  \@for\@tempa:=sec:intro,sec:related,sec:setup,sec:task,sec:units,sec:interventions,sec:premise,%
sec:history,sec:read,sec:hh,sec:distinct,sec:lower,sec:chain,sec:content,sec:where-history,%
sec:regions,sec:context,sec:application,sec:discussion,%
fig:example,fig:positions,fig:premise,fig:read,fig:heads,fig:maps,fig:region,%
tab:application,eq:po,eq:selection,eq:loc,eq:contrast\do{%
    \expandafter\mainlabelalias\expandafter{\@tempa}}}

\newcommand{\startsupplementary}{%
  \clearpage
  \raggedbottom   % tables are placed where they are written; do not stretch the page to fill it
  \setcounter{section}{0}\setcounter{subsection}{0}%
  \setcounter{table}{0}\setcounter{figure}{0}\setcounter{equation}{0}%
  \renewcommand{\thesection}{\Alph{section}}%
  \renewcommand{\thetable}{S\arabic{table}}%
  \renewcommand{\thefigure}{S\arabic{figure}}%
  \renewcommand{\theequation}{S\arabic{equation}}%
  \renewcommand{\theHsection}{S.\Alph{section}}%
  \renewcommand{\theHtable}{S\arabic{table}}%
  \renewcommand{\theHfigure}{S\arabic{figure}}%
  \renewcommand{\theHequation}{S\arabic{equation}}%
  \expandafter\renewcommand\expandafter\section\expandafter{\expandafter\@fb@secFB\section}%
  \newcommand\@fb@secFB{\FloatBarrier
    \gdef\@fb@afterHHook{\@fb@topbarrier \gdef\@fb@afterHHook{}}}%
  \g@addto@macro\@afterheading{\@fb@afterHHook}%
  \gdef\@fb@afterHHook{}%
  \addtocontents{toc}{\protect\setcounter{tocdepth}{1}}%
}
\makeatother

\title{Grounding One Object at a Time: History Heads Read Generated Boxes\\to Avoid Repeating Objects in Vision-Language Models}

\author{Yuya Masuda$^{1}$ \qquad Tatsuya Harada$^{1,2}$\\
$^{1}$The University of Tokyo \qquad $^{2}$RIKEN\\
{\tt\small \{masuda, harada\}@mi.t.u-tokyo.ac.jp}}

\begin{document}
\maketitle
\addtocontents{toc}{\protect\setcounter{tocdepth}{0}}   % sections of the main paper are not listed in the contents
\begin{abstract}
Recent vision-language models (VLMs) ground all objects of a given category by writing bounding boxes as text, one box at a time.
They have no explicit step for removing duplicates, such as non-maximum suppression.
On images with many objects, they sometimes fail to stop and keep writing the same box.
Mechanistic interpretability studies have found localization heads that read object locations from the image.
But the image does not change during generation, and the same heads are used for every box.
The information needed to avoid objects that already have a box must therefore come from the model's own output.
We discover a small set of attention heads in Qwen3-VL-2B and InternVL3.5-2B that read this information, and we name them history heads.
They are the top 16 of the 448 heads in each model ranked by causal effect, and none of them is a localization head.
Before each new box, history heads read all previously generated boxes and lower the localization heads' attention to the image regions those boxes point to.
Their reading of these boxes accounts for most of the model's ability to avoid objects that already have a box.
The information they read is formed at the text of each box in the context of the image and represents the image region the box points to.
The generated boxes thus serve both as the output and as the model's own memory of which image regions are already covered.
This finding enables a training-free inference-time intervention, namely contrastive decoding against a forward pass in which the history heads cannot read the generated boxes.
It reduces non-terminating outputs from 25\% to 2\% for Qwen3-VL-2B and from 8\% to 1\% for InternVL3.5-2B and raises F1 for both models.
\end{abstract}

\section{Introduction}
\label{sec:intro}

Recent vision-language models (VLMs) perform visual grounding by writing a bounding box for every object of a given category, one box at a time, as part of the language model's output~\cite{bai2025qwen3vl,jiang2026rexomni}.
Yet VLMs make more errors when an image contains several objects~\cite{chen2024rope,rahmanzadehgervi2024blind,campbell2024binding}.
They may write a box for the same object twice, and they sometimes fail to stop and keep writing the same box~\cite{jiang2026rexomni,wang2026winardet}.
Conventional object detectors handle duplicates explicitly, through non-maximum suppression or set prediction~\cite{ren2015faster,carion2020detr}.
VLMs have no such explicit step, and what keeps them from writing duplicate boxes is unknown.

\begin{figure}[t]
\centering
\includegraphics[width=\linewidth]{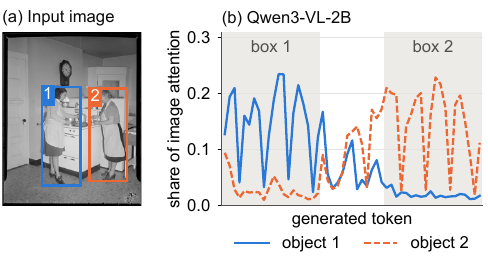}
\caption{When the model writes boxes one at a time, each generated token attends to the object of its box.
(a) Input image and the two objects to be grounded.
(b) For each token that Qwen3-VL-2B generated from the first box through the second box, the share of image attention that goes to each object.
Values are averaged over all layers and heads, and the shaded areas mark the coordinate tokens of the two boxes.}
\label{fig:example}
\end{figure}

Mechanistic interpretability research is beginning to clarify how VLMs locate a single object.
Information about an object resides in its image tokens~\cite{neo2025interpreting}, and a few attention heads, called localization heads, attend to the object that the text refers to~\cite{kang2025fewheads}.
Causal interventions further show that a few heads determine the location that the model outputs~\cite{schaumloffel2026localization,park2026retrievalvision}.

These analyses, however, do not address how a model avoids the objects that already have a box.
With a single target, the model needs to find the location only once.
With several targets, it must choose a new target among the remaining objects for every box.
Schaumlöffel et al.~\cite{schaumloffel2026localization} restrict their causal analysis of localization to images with a single instance of the queried category.
Haputhanthri et al.~\cite{haputhanthri2026binding} report that a VLM keeps a record of the objects already counted when it counts by pointing at objects one by one, but where that record resides has not been identified.

The information needed to avoid objects that already have a box cannot come from the image alone.
The model attends to a different object in the image for each box (\cref{fig:example}).
Yet the image tokens do not change during generation, and the localization heads that read them are the same for every box (\cref{sec:premise}).
This information must therefore come from the model's own output.
We call it the history.
We ask which heads read the history, how it changes the attention of the localization heads, where in the output it resides, and what it represents.

We answer these questions in Qwen3-VL-2B and InternVL3.5-2B by intervening causally on the model's own output.
Prior analyses of localization intervene on the image, the prompt, and the heads.
We additionally intervene on the boxes that the model has already generated, which we refer to as generated boxes.
We prevent selected heads from reading a generated box, or replace the content of a generated box with that of another box, and measure which object the model writes next.

We find that the models avoid duplicates by reading their own generated boxes, and we use this mechanism to nearly eliminate non-terminating outputs.
\begin{enumerate}
\item A few attention heads read the history from all generated boxes before the model writes the next box and lower the localization heads' attention to the image regions that the boxes point to.
These heads, which we call history heads, have not been reported before.
Their reading of the generated boxes accounts for most of the model's ability to avoid objects that already have a box, and most of this effect passes through the attention of the localization heads (\cref{sec:history}).
\item The history is formed at the text tokens of each box in the context of the image and represents the image region that the coordinates point to.
The model uses the history of every generated box.
The generated boxes thus double as the model's memory of which image regions are already covered (\cref{sec:content}).
\item Contrastive decoding against a forward pass in which the history heads cannot read the generated boxes reduces non-terminating outputs by about a factor of ten and raises F1 without any training (\cref{sec:application}).
\end{enumerate}

\section{Related work}
\label{sec:related}

VLMs perform visual grounding by writing box coordinates as part of the language model's output.
Coordinates are written in one of two forms, as dedicated coordinate tokens~\cite{chen2022pix2seq,peng2024kosmos2,xiao2024florence2,jiang2026rexomni} or as ordinary digit text~\cite{chen2023shikra,bai2023qwenvl,bai2025qwen25vl,bai2025qwen3vl,wang2025internvl35}.
The models we study use the latter.
When all objects of a category are written in sequence~\cite{bai2025qwen3vl,jiang2026rexomni,zhan2024griffon}, the output can contain duplicate boxes, and prior work reduces them through additional training~\cite{jiang2026rexomni} or a modified generation procedure~\cite{wang2026winardet}.
In contrast, we explain the internal computation by which a model avoids duplicates.

Mechanistic interpretability of VLMs has shown that image information moves through attention from image tokens to later tokens~\cite{neo2025interpreting,kaduri2025whats,zhang2025crossmodal} and has identified heads that read the location of a target~\cite{kang2025fewheads,schaumloffel2026localization,park2026retrievalvision}.
Closer to our setting, Haputhanthri et al.~\cite{haputhanthri2026binding} identify search heads that control the serial search when a VLM points at objects one by one.
They also report that the VLM follows an intrinsic order and keeps a record of the objects it has counted.
When a VLM describes an image, some of its heads track the region being described~\cite{gandikota2026gaze}.
For counting, Hasani et al.~\cite{hasani2026counting} report a counter that is updated with each item and held mainly at the token of the last item.
These analyses of VLMs do not identify where the model keeps the information about what it has already output, what that information represents, or which heads read it.
Text-only language models contain heads that suppress tokens or answers already present in the context~\cite{wang2023ioi,mcdougall2024copy,yan2025promote}.
We identify the history heads and show that they suppress attention to image regions, whereas those heads act on text tokens.

Contrastive decoding selects the next token by amplifying the difference between the outputs of two forward passes and requires no training~\cite{li2023contrastive}.
In VLMs, hallucination has been reduced by contrasting against a pass on a distorted image~\cite{leng2024vcd} or a pass in which the heads that attend strongly to the image are disabled~\cite{deng2025maskcd}.
For repeated tokens, the standard remedy is the repetition penalty~\cite{keskar2019ctrl}.
We also contrast against a pass with heads disabled, but we use the mechanism identified in \cref{sec:history} to select the heads and the token positions they are blocked from reading, and we target non-terminating outputs rather than hallucination.

\section{Setup and methods}
\label{sec:setup}

\subsection{VLMs and task}
\label{sec:task}

In the VLMs we study, a vision encoder and a projector turn the image into a sequence of image tokens, and a decoder-only language model reads them together with the text tokens of the prompt.
The language model takes the image tokens of an image $I$, the text tokens of the prompt, and the tokens generated so far as one input sequence and generates the next token.
We refer to the index of a token in this sequence as its token position.
Each attention head computes the attention logit $e_{i\to j}=\mathbf{q}_i^{\top}\mathbf{k}_j/\sqrt{d}$ from the query $\mathbf{q}_i$ at token position $i$ and the key $\mathbf{k}_j$ at each token position $j\le i$.
Here $d$ is the dimension of the queries and keys.
The attention is $a_{i\to j}=\exp(e_{i\to j})/\sum_{j'\le i}\exp(e_{i\to j'})$, and the output of the head is $\sum_{j\le i}a_{i\to j}\mathbf{v}_j$ with the values $\mathbf{v}_j$.
Because the image tokens come before the generated tokens, the representations at the image-token positions do not change during generation~\cite{kaduri2025whats}.
We study Qwen3-VL-2B and InternVL3.5-2B, whose language models both have the configuration of Qwen3-1.7B~\cite{yang2025qwen3,bai2025qwen3vl,wang2025internvl35}.
Each has 28 layers with 16 attention heads per layer, 448 heads in total.

Given an image $I$ and a category name $c$, the model is asked to output the bounding boxes of all objects of that category.
Let $\mathcal{O}=\{o_1,\dots,o_N\}$ be the set of the $N$ objects of that category in the image.
We write $p_\theta(w\mid I,c,y_{<t})$ for the probability that the VLM with parameters $\theta$ generates token $w$ after the input and the tokens generated so far, $y_{<t}=(y_1,\dots,y_{t-1})$.
The output is generated by greedy decoding, $y_t=\arg\max_{w\in\mathcal{W}}p_\theta(w\mid I,c,y_{<t})$, where $\mathcal{W}$ is the vocabulary.
The output is a sequence of boxes $b_1,b_2,\dots$, and each box is written as digit text that gives four numbers, the coordinates of its top-left and bottom-right corners.
We use 600 evaluation images from COCO~\cite{lin2014coco}, each containing two to four objects of the given category.
For each model, we analyze the images in which it grounds all objects correctly, which make up 53\% of the evaluation images for Qwen3-VL-2B and 33\% for InternVL3.5-2B.
Most interventions are run on up to 150 of these images.
Some analyses, among them all those of outputs with five or more boxes, use additional COCO images.
The supplementary material lists the images of each experiment (Sec.~B) and reports confidence intervals and tests.

\begin{figure*}[t]
\centering
\includegraphics[width=\linewidth]{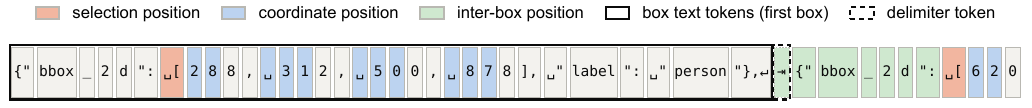}
\caption{Three roles of output token positions (\cref{sec:units}).
The example is part of an actual output of Qwen3-VL-2B, and each cell is one token that the language model reads.
The color is set by the token that the model outputs next at that token position.
The thick outline marks the box text tokens of the first box, and the dashed outline marks the delimiter token.}
\label{fig:positions}
\end{figure*}

\subsection{Units of analysis and metrics}
\label{sec:units}

Each output box is matched one-to-one to a ground-truth object at an intersection over union (IoU) of 0.5 or higher.
We write the matching as $\pi$.
If box $b_k$ is matched to object $o$, then $\pi(b_k)=o$, and we call $o$ the object of that box.
If it is matched to no object, then $\pi(b_k)=\varnothing$.
We say that the model writes an object when it writes a box matched to that object.
It writes an object again when it later writes another box that overlaps that object at an IoU of 0.5 or higher.
After the model has written $k$ boxes, the set of grounded objects is $\mathcal{G}_k=\{\pi(b_1),\dots,\pi(b_k)\}\setminus\{\varnothing\}$, and the set of pending objects is the remaining objects of the category, $\mathcal{P}_k=\mathcal{O}\setminus\mathcal{G}_k$.
The history is the information that tells the model which objects are grounded.
The object tokens of object $o$ are the image tokens that it covers.
The box text tokens of a generated box are the text tokens that represent it, that is, all tokens of its JSON object (key, coordinates, and label).
The delimiter tokens are the tokens between the JSON objects of two consecutive boxes.

We divide the output token positions into three types by their role (\cref{fig:positions}).
A selection position is the token position at which the model outputs the first coordinate digit of the next box.
The choice of the next object first appears in the output at this position.
A coordinate position is a token position at which the model outputs one of the remaining coordinate digits of a box.
An inter-box position is a token position after the box text tokens of one box and before the selection position of the next box.

The selection score $S(o)$ measures how likely the model is to write object $o$ next at the selection position.
Let $s^{o}=(s^{o}_1,s^{o}_2,\dots)$ be the token sequence that writes the ground-truth box of $o$, and write $s^{o}_{<m}$ for its first $m-1$ tokens.
We write $y_{\mathrm{sel}}$ for the tokens generated up to the selection position.
We feed $s^{o}$ after $y_{\mathrm{sel}}$ with teacher forcing and define
\begin{align}
\mathcal{D}_o&=\{m:\ \exists\,o'\neq o,\ s^{o'}_{<m}=s^{o}_{<m},\ s^{o'}_{m}\neq s^{o}_{m}\},\nonumber\\
p_o&=\prod_{m\in\mathcal{D}_o}p_\theta\left(s^{o}_{m}\mid I,c,y_{\mathrm{sel}},s^{o}_{<m}\right),\label{eq:po}\\
S(o)&=\frac{p_o}{\sum_{o'\in\mathcal{O}}p_{o'}}.\label{eq:selection}
\end{align}
Here $\mathcal{D}_o$ is the set of indices at which $s^{o}$ diverges from the sequence of another object, $p_o$ is the probability that the model chooses the sequence of $o$ at every such index, and the selection score is $p_o$ normalized over the objects.

We extend the localization score of Schaumlöffel et al.~\cite{schaumloffel2026localization} to multiple objects as
\begin{align}
\Loc_\tau&=\frac{1}{N}\sum_{o\in\mathcal{O}}\mathbf{1}\left[\exists\,k:\ \pi(b_k)=o,\ \IoU(b_k,o)\ge\tau\right],\nonumber\\
\Loc&=\frac{1}{3}\sum_{\tau\in\{0.5,0.7,0.9\}}\Loc_\tau.\label{eq:loc}
\end{align}
Here $\mathbf{1}[\cdot]$ is the indicator function.

\subsection{Interventions}
\label{sec:interventions}

We use four interventions in \cref{sec:history,sec:content}, three of which are applied to generated boxes.
In attention knockout, we set to zero the attention that a head pays from token position $i$ to a set of token positions $\mathcal{J}$ and renormalize the rest.
That is, $\tilde{a}_{i\to j}=0$ for $j\in\mathcal{J}$ and $\tilde{a}_{i\to j}=a_{i\to j}/\sum_{j'\notin\mathcal{J}}a_{i\to j'}$ for $j\notin\mathcal{J}$, and the output of the head is computed with $\tilde{a}_{i\to j}$.
To prevent a generated box from being read, we set $\mathcal{J}$ to the positions of its box text tokens.
In key-value patching, we replace, in every layer, the keys and values at the box text token positions with those of another run.
In coordinate rewriting, we change the numbers of a generated box while keeping its format and its number of tokens.
In attention restoration, we take a run with some intervention and restore only the attention of selected heads at one token position to that of the run without intervention, which tests whether the effect of the intervention passes through the attention of those heads.
These interventions build on those established for the analysis of language models~\cite{vig2020causal,meng2022rome,zhang2024patching,geva2023dissecting,wang2023ioi,goldowskydill2023pathpatching}.

We use only two head sets, and both are selected on images separate from the evaluation images.
For the localization heads, we knock out, one head at a time, the attention from the coordinate positions of a box to the object tokens of its object and select the six heads whose knockout most increases the negative log-likelihood of the coordinates.
The history heads are the top 16 heads of the ranking described in \cref{sec:hh}.
As controls, we use layer-matched random heads, which are random heads with the same number of heads per layer as the head set they are compared with, and we report the mean over three such sets.

% Fig. 3 is the only float of Sec. 4. Figs. 3 and 4 stand at the top of page 5, and the columns below them
% were 11.8pt higher than 12 lines: the left column ended that much above the right one, and the right one
% had that much space between two paragraphs. The space below the caption of Fig. 3 is enlarged by 11.5pt,
% so that both columns hold 12 lines without the extra space. The pages after page 5 do not change.
\addtolength{\belowcaptionskip}{11.5pt}
\section{Premise: The same localization heads read object locations for every box}
\label{sec:premise}

For a single target and for several targets handled one after another, prior work has shown that attention follows the current target and that a few heads determine the output location~\cite{kang2025fewheads,schaumloffel2026localization,park2026retrievalvision,haputhanthri2026binding,gandikota2026gaze}.
We confirm that both findings hold when the two models write boxes one at a time.

\begin{figure*}[t]
\centering
\includegraphics[width=\linewidth]{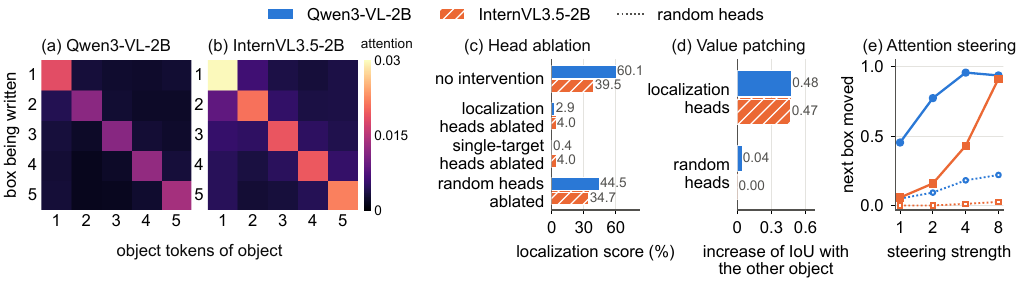}
\caption{Localization heads read object locations for every box.
(a)(b) Attention from the coordinate positions of the $k$-th box to the object tokens of each object.
Values are averaged over all layers and heads on images where the model writes five boxes.
(c) Localization score under head ablation, on images drawn separately from the evaluation images.
The third row ablates six heads selected by the same procedure on single-target images.
(d) Increase in the IoU between the written box and the other object when the values read by the localization heads are patched with those of that other object.
(e) Rate at which the next box moved to the object that would have been written third, under attention steering toward that object.
Solid lines show localization heads, and dotted lines show random heads.}
\label{fig:premise}
\end{figure*}

While a box is written, attention to the image concentrates on the object of that box.
In the example of \cref{fig:example}, the box text tokens of each box attend to the object of that box.
Averaged over images where the model writes five boxes, the coordinate positions of the $k$-th box still attend most strongly to the $k$-th object (\cref{fig:premise}a, b).

The same six localization heads read object locations for every box, and the object they read determines the box that is written.
Head ablation, which sets the outputs of selected heads to zero during generation, lowers the localization score sharply for the six localization heads and far less for six layer-matched random heads (\cref{fig:premise}c).
When we repeat the selection on single-target images, five of the six selected heads coincide with the localization heads for Qwen3-VL-2B and all six for InternVL3.5-2B, and ablating the reselected heads lowers the localization score to a similar level (\cref{fig:premise}c).
In value patching, we replace the values at the object tokens of the object being written with those of another object.
Applied to the localization heads while the second box is written, it moves the written box toward the other object, whereas with random heads the box does not change (\cref{fig:premise}d).
In attention steering, we add a constant $\beta>0$ to the attention logits $e_{i\to j}$ of selected token positions.
When we steer the attention of the localization heads, after the first box, toward the object that the model would have written third, the next box moves to that object more often as $\beta$ increases, and far less often with random heads even at the largest $\beta$ (\cref{fig:premise}e).
Since the keys and values of the image tokens are fixed, the history must reside in the internal representations of the generated tokens.

\addtolength{\belowcaptionskip}{-11.5pt}
\section{History heads read the history and suppress localization heads}
\label{sec:history}

The model avoids grounded objects by reading its generated boxes.
Most of this reading is done by a few previously unreported heads, the history heads.

\begin{figure*}[t]
\centering
\includegraphics[width=\linewidth]{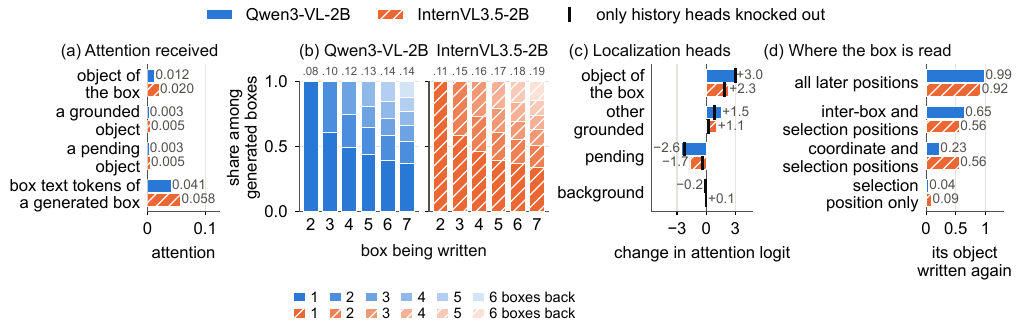}
\caption{The model reads generated boxes to avoid grounded objects.
(a) Attention from the coordinate positions.
Values are averaged over all layers and heads on images where the model writes five boxes.
(b) Distribution of attention among the generated boxes on images where the model writes seven boxes.
The number above each bar is the total attention to all generated boxes.
(c) Change in the attention logits of the localization heads at the next selection position when no head can read the second generated box (bars) and when only the history heads cannot read it (black marks).
(d) Rate at which the object of one generated box was written again when the attention to that box was knocked out in all heads at the token positions shown.
Rates are counted among well-formed outputs.}
\label{fig:read}
\end{figure*}

\begin{figure*}[t]
\centering
\includegraphics[width=\linewidth]{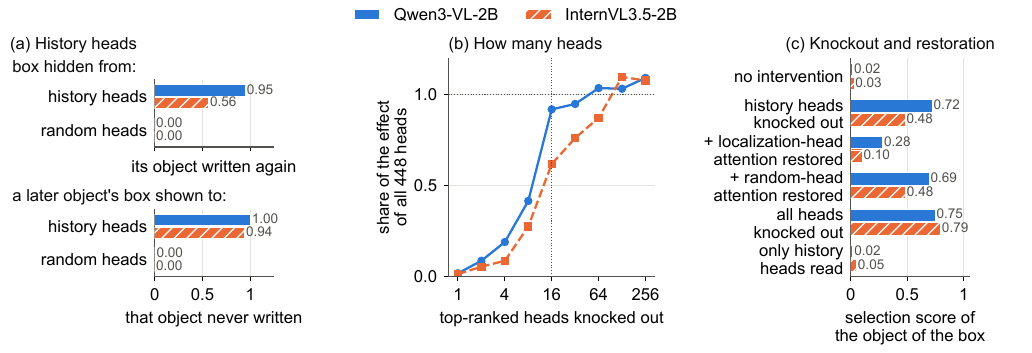}
\caption{History heads read generated boxes, and most of their effect passes through the attention of the localization heads.
(a) Top: rate at which the object of a generated box was written again when only the history heads or only random heads could not read that box.
Bottom: rate at which a later object was never written when only the history heads or only random heads read the box of that object in place of the second generated box.
(b) Effect of knocking out the top $k$ heads in the history-head ranking.
The effect of knocking out all 448 heads is set to 1.
(c) Selection score of the object of one generated box.}
\label{fig:heads}
\end{figure*}

\subsection{The model reads generated boxes to avoid grounded objects}
\label{sec:read}

The model pays little attention to grounded objects in the image and attends strongly to the box text tokens of generated boxes.
At the coordinate positions, the model attends strongly only to the object of the current box, and a grounded object receives far less attention, about as much as a pending object (\cref{fig:read}a).
The box text tokens of one generated box, in contrast, receive more attention than the object of the current box (\cref{fig:read}a).
This attention is not limited to the most recent generated box.
When the model writes the seventh box, the most recent box receives about 35\% of this attention, and the rest is split almost evenly among the five older ones (\cref{fig:read}b).

When a generated box cannot be read, the localization heads attend to its object and the model writes that object again.
In outputs with three or more boxes, we knock out the attention from all later positions to the box text tokens of the second box in all heads.
The attention logits of the localization heads at the next selection position then rise on the region of that box's object and fall on the regions of pending objects.
On the background, they barely change (\cref{fig:read}c).
The model writes that box's object again in almost every image (\cref{fig:read}d).
When this attention is knocked out only at the selection position, the model rarely writes the object again.
It does so far more often when the knockout also covers the inter-box positions or the coordinate positions (\cref{fig:read}d).
The generated boxes are thus not read at the selection position alone.

\subsection{History heads}
\label{sec:hh}

A few heads carry most of the effect of reading the generated boxes.
For each head in turn, we knock out its attention from the inter-box positions and the selection position to the box text tokens of all generated boxes and measure how much the summed selection score of the grounded objects rises.
We rank all heads by this rise and call the top 16 heads history heads.
Knocking out the top 16 heads accounts for 0.92 of the effect of knocking out all 448 heads for Qwen3-VL-2B and 0.62 for InternVL3.5-2B (\cref{fig:heads}b).
History heads read every generated box.
At the inter-box positions and the selection position before the seventh box, the history heads direct 46\% of their attention to the box text tokens of the six generated boxes for Qwen3-VL-2B and 41\% for InternVL3.5-2B.
For 16 layer-matched random heads, the values are 28\% and 23\%, respectively.
Among the generated boxes, about 40\% goes to the most recent one, and the rest is split almost evenly among the older ones.
When only the 16 history heads are prevented from reading one generated box from later positions, the model writes that box's object again in 95\% of the images for Qwen3-VL-2B and 56\% for InternVL3.5-2B, and never with 16 random heads (\cref{fig:heads}a, top).

What the history heads read largely determines which objects are treated as grounded.
We write $o_A$ for the object of the second generated box $b_2$ and $o_B$ for the object of one of the later boxes.
We patch the keys and values at the box text token positions of $b_2$ with those of a run that wrote the box of $o_B$ there.
Only the history heads read the patched keys and values, and the other heads read the original ones.
The history heads alone thus read the second box as the box of $o_B$.
In almost every image, the model never writes $o_B$ in the rest of the output.
When only 16 random heads read the patched keys and values, $o_B$ is written (\cref{fig:heads}a, bottom).

\subsection{History heads are distinct from localization heads}
\label{sec:distinct}

\begin{figure}[t]
\centering
\includegraphics[width=\linewidth]{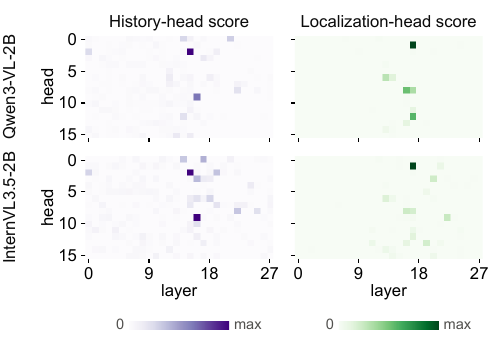}
\caption{History heads and localization heads are different heads.
The panels show the two scores of all 448 heads (28 layers $\times$ 16 heads), and the shade of each panel is scaled to its maximum.
An enlarged version that marks the selected heads is given in Sec.~C of the supplementary material.}
\label{fig:maps}
\end{figure}

Across all 448 heads, the score used to select the history heads and the score used to select the localization heads are high in different heads (\cref{fig:maps}).
The two head sets are disjoint, and each score is concentrated in a few heads.

\subsection{History heads lower localization-head attention to the region the box points to}
\label{sec:lower}

When only the 16 history heads are prevented from reading the second generated box, the attention logits of the localization heads on the region of that box's object rise almost as much as when no head can read the box (\cref{fig:read}c).
By reading a generated box, the history heads thus lower the attention logits of the localization heads, most of all on the object of that box.
When the box coordinates are rewritten to the location of another object, the region where reading the box lowers these logits also moves to that object (Sec.~F of the supplementary material).

\subsection{History heads act mostly through localization heads}
\label{sec:chain}

We write $\histset$ for the set of history heads and compare the selection score of the object of the second generated box across runs (\cref{fig:heads}c).
Let $S_{\mathrm{clean}}$ be the value in the run without intervention, $S_{\mathrm{all}}$ the value when no head can read that box, $S_{-\histset}$ the value when only the history heads cannot read it, and $S_{\histset}$ the value when only the history heads read it.
We define the effect of the history as $\Delta=S_{\mathrm{all}}-S_{\mathrm{clean}}$.
Necessity, $(S_{-\histset}-S_{\mathrm{clean}})/\Delta$, is 0.96 for Qwen3-VL-2B and 0.59 for InternVL3.5-2B, and sufficiency, $(S_{\mathrm{all}}-S_{\histset})/\Delta$, is 1.00 and 0.97, respectively.
The history heads thus carry most of the effect of the history.
A change in where the localization heads attend could also arise if another component selected the next object and the localization heads only followed it.
We therefore apply attention restoration to the six localization heads at the selection position in the run with the history heads knocked out and denote the resulting selection score by $S^{\mathrm{restore}}_{-\histset}$.
The fraction of the history-head effect that is canceled, $(S_{-\histset}-S^{\mathrm{restore}}_{-\histset})/(S_{-\histset}-S_{\mathrm{clean}})$, is 0.62 for Qwen3-VL-2B and 0.84 for InternVL3.5-2B.
Attention restoration on six random heads barely changes the selection score.
Adding the history-head output for the box of one object to the input of the localization-head queries also makes the model less likely to write that object next (Sec.~F of the supplementary material).

% Fig. 7 is the only float of Sec. 6. The space around its caption is reduced by one line in total,
% so that the last line of Sec. 8 stays on page 8 and is not carried over to page 9.
\addtolength{\abovecaptionskip}{-4pt}\addtolength{\belowcaptionskip}{-8pt}
\section{Location and content of the history}
\label{sec:content}

\begin{figure*}[t]
\centering
\includegraphics[width=\linewidth]{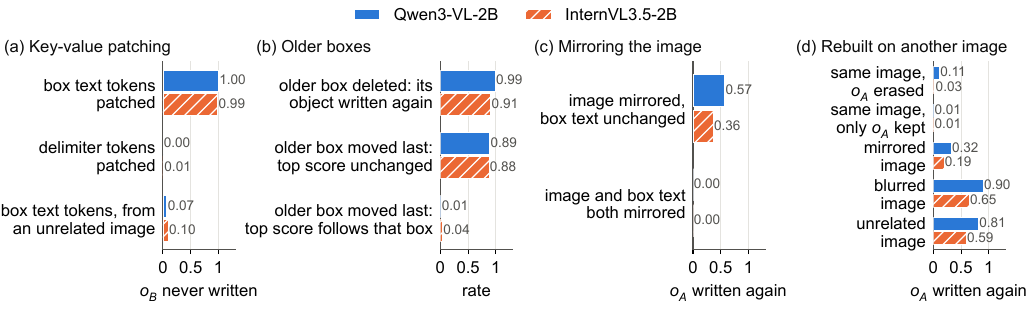}
\caption{The model reads the history from the box text tokens, and the history represents image regions.
Here $o_A$ is the object of the second generated box $b_2$, and $o_B$ is an object written later.
(a) Rate at which $o_B$ was never written when the keys and values of the box text tokens of $b_2$, or of the delimiter tokens after it, were patched with those of a run that wrote the box of $o_B$.
The third row shows patching with those of a run on an unrelated image.
(b) Rate at which the object of an older generated box was written again when that box was deleted from the context, and the object with the highest selection score when an older generated box was moved to the end.
(c) Rate at which $o_A$ was written again when only the image was mirrored horizontally and when the box coordinates were also mirrored to match.
(d) Rate at which $o_A$ was written again when the keys and values of the box text tokens of $b_2$ were rebuilt on a different image.}
\label{fig:region}
\end{figure*}

\subsection{The model reads the history from box text tokens, not from delimiter tokens}
\label{sec:where-history}

Patching the keys and values of the box text tokens with those of another object's box changes which object is treated as grounded, whereas patching the delimiter tokens that follow does not.
We apply the patching of \cref{sec:hh} with all heads reading the patched keys and values.
Seen from later positions, this is equivalent to rewriting the coordinates of $b_2$ to the location of $o_B$.
In almost every image, the model never writes $o_B$ in the rest of the output (\cref{fig:region}a).
When the same patching is applied only to the delimiter tokens after the box, or when the box text tokens are patched with the keys and values of a run on an unrelated image, $o_B$ is written.
The model thus reads the history from the box text tokens and not from the delimiter tokens, and the effect is specific to the patched content.

The history is held in all generated boxes, not only in the last one.
When we keep only the last generated box and delete the older ones from the context, the model writes the objects of the deleted boxes again but not the object of the kept box (\cref{fig:region}b).
When an older generated box is moved to the end, the object with the highest selection score is still the one that the model would have written next, not the one that originally followed the moved box (\cref{fig:region}b).
The model therefore does not simply continue from the last box but uses all generated boxes as the set of grounded objects.

\subsection{The history represents image regions}
\label{sec:regions}

Mirroring the image while keeping the box text fixed changes which object is treated as grounded.
When the image is mirrored horizontally, $o_A$ moves away from the region that the original coordinates point to (\cref{fig:region}c).
The model then writes $o_A$ again in 57\% of the images for Qwen3-VL-2B and 36\% for InternVL3.5-2B, whereas it never does when the box coordinates are mirrored as well.
The box text is identical with and without the mirroring, yet whether $o_A$ is treated as grounded changes.
The history is therefore tied to the region of the current image that the coordinates point to and does not refer only to the object that was there when the box was written.

\subsection{The history is built in the context of the image but does not require the object tokens}
\label{sec:context}

When the history is rebuilt on a blurred or an unrelated image, the model writes $o_A$ again in most images, but when it is rebuilt on the same image with only $o_A$ erased, the model rarely does.
If the coordinate digits alone determined the history, the same history would form regardless of the image the model sees while it reads the box text tokens.
We therefore feed the same text to the model together with a different image, take the keys and values at the box text token positions of $b_2$, and insert them at the same positions in the run on the original image (\cref{fig:region}d).
Only the image on which the history is built differs across conditions.
To erase an object, we replace its object tokens after the vision encoder with background tokens from the same image.
The results with the blurred and unrelated images show that the history is built in the context of the image rather than from the digits alone, which separates it from a mechanism that only compares coordinates as numbers.
With the mirrored image, the model writes $o_A$ again at an intermediate rate, in 32\% of the images for Qwen3-VL-2B and 19\% for InternVL3.5-2B.
On the same image, the model rarely writes $o_A$ again, both when $o_A$ is erased and when only $o_A$ is kept.
As long as the history is built on the same image, it matters little whether the object tokens of $o_A$ or of the other objects are present.

\addtolength{\abovecaptionskip}{4pt}\addtolength{\belowcaptionskip}{8pt}
\section{A training-free inference-time intervention with history heads nearly eliminates non-terminating outputs}
\label{sec:application}

\begin{table}[t]
\caption{Results of the training-free inference-time intervention with history heads.
The evaluation uses 1,000 image-category pairs from COCO val2017 and CrowdHuman~\cite{shao2018crowdhuman}, none of which were used to select the head sets.
Random heads is the mean over three sets of random heads knocked out in place of the history heads.
Details are given in Sec.~K of the supplementary material.}
\label{tab:application}
\centering
\small
\setlength{\tabcolsep}{5pt}
\begin{tabular}{@{}lcccc@{}}
\toprule
 & \multicolumn{2}{c}{Qwen3-VL-2B} & \multicolumn{2}{c@{}}{InternVL3.5-2B} \\
\cmidrule(lr){2-3}\cmidrule(l){4-5}
Method & F1 & Loop rate & F1 & Loop rate \\
\midrule
Baseline & 0.529 & 0.251 & 0.311 & 0.082 \\
Repetition penalty 1.05 & 0.577 & 0.147 & 0.326 & 0.036 \\
Repetition penalty 1.1 & 0.580 & 0.079 & 0.311 & 0.028 \\
Repetition penalty 1.2 & 0.556 & 0.012 & 0.247 & 0.008 \\
Random heads & 0.526 & 0.230 & 0.306 & 0.067 \\
Ours & 0.598 & 0.019 & 0.333 & 0.009 \\
\bottomrule
\end{tabular}
\end{table}

On images with many objects, the model sometimes keeps writing the same box, or boxes shifted by a fixed step, and fails to stop.
We call such a non-terminating output a loop.
As \cref{sec:history} shows, the model writes the same object again when the history heads cannot read the generated boxes.
At each step, we therefore compute the logits $z$ of the normal forward pass and the logits $z'$ of a forward pass in which the 16 history heads cannot read the box text tokens of the generated boxes, and we form
\begin{equation}
\hat{z}=(1+\alpha)z-\alpha z'
\label{eq:contrast}
\end{equation}
with $\alpha=2$.
As in contrastive decoding~\cite{li2023contrastive}, the next token is the one with the largest $\hat{z}_w$ among the candidates with high probability under the normal forward pass, $\mathcal{W}_{\mathrm{c}}=\{w\in\mathcal{W}:p_w\ge 0.1\max_{w'\in\mathcal{W}}p_{w'}\}$, where $p=\mathrm{softmax}(z)$.
We call this history-head contrastive decoding and denote it by Ours in \cref{tab:application}.
The difference between the logits of the two passes is the effect of the history heads reading the generated boxes, which the contrast amplifies.
We choose $\alpha$ on pairs separate from the 1,000 evaluation pairs.
The method requires two forward passes per token.

\Cref{tab:application} reports the loop rate, which is the fraction of outputs that reach the token limit, and F1, which is computed for each pair with the matching of \cref{sec:units} and then averaged.
Compared with the baseline, which is greedy decoding without intervention, the loop rate falls to about one tenth, and F1 rises for both models.
The gain in F1 comes from precision, and recall hardly changes.
The effect is specific to the history heads, as contrastive decoding against a forward pass with 16 random heads knocked out leaves both the loop rate and F1 close to the baseline.
A weak repetition penalty~\cite{keskar2019ctrl} leaves more loops than our method, and a strong one reaches a similar or lower loop rate at a lower F1.

\section{Discussion and limitations}
\label{sec:discussion}

When VLMs write boxes one at a time, generated boxes are both outputs and memory, and a few history heads that read them keep the model from repeating objects.
VLMs have no step designed to remove duplicates, but the history heads play the same role by lowering the localization heads' attention to the region that each box points to.
This suppression of attention to places already visited resembles inhibition of return in models of visual attention~\cite{itti1998saliency}.

The locations of the history heads and the localization heads may be determined by the base language model.
The two VLMs were trained separately from Qwen3 language models of the same configuration (\cref{sec:task}), yet half of each head set sits at the same layer and head index in the two VLMs (\cref{fig:maps} and Sec.~C of the supplementary material).
Heads that read locations from the image are known to be shared across VLMs built on the same language model~\cite{park2026retrievalvision}, and the history heads follow the same pattern.
Language models contain heads that suppress what has already appeared in the context (\cref{sec:related}), and training with images may reuse such heads.
Testing this in the base language model is left for future work.

Our head-level claims are limited to two VLMs and to the avoidance of grounded objects, and rest mostly on images that the models ground correctly.
Qwen3-VL-8B and InternVL3.5-8B also read the history from the box text tokens, and changing a generated box changes which object they treat as grounded (Sec.~J of the supplementary material).
Which heads carry the reading in these larger models, the choice of which pending object is written next, and the cause of outputs that stop while some objects remain unwritten are left for future work.

\section*{Acknowledgments}
This work was partially supported by JST Moonshot R\&D Grant Number JPMJPS2011 and by the New Energy and Industrial Technology Development Organization (NEDO) under project JPNP26007.

\section*{LLM Usage Statement}
We used large language models, namely Claude Opus 5.5 and Claude Fable 5.2 through Claude Code, and Astra through the Codex CLI, in four ways.
First, they assisted in implementing the code for the experiments and analyses and the scripts that draw the figures.
The authors designed the experiments, read and reviewed the generated code, verified it with reproduction checks and control experiments, and interpreted the results.
Second, they assisted in searching the literature and in checking bibliographic information and cited claims against primary sources, and the authors confirmed every citation against the original paper.
Third, they were used to draft and revise the text of this paper, including translation and wording, and the authors checked all content and numbers against the experimental records.
Fourth, they served as a discussion partner when candidate experiments were considered, while the authors decided the research question and which experiments and tests to adopt.

%%%%%%%%% REFERENCES (one list for the main paper and the supplementary material)
{
    \small
    \bibliographystyle{ieeenat_fullname}
    % Reference [32]: "Mohammad~Reza" was 1.5pt too long for the first line, so that the line was broken at
    % "Moham-" and its word spaces were stretched to four times their width. For this entry alone, the font
    % expansion of pdfTeX is turned on (the letters of a line may be set up to 2% narrower or wider, as the
    % microtype package does); the names then fit on the first line. \pdfadjustspacing is 0 for all other
    % entries and outside the reference list, so that nothing else is set differently.
    {\normalfont\pdffontexpand\font 20 20 5 autoexpand \itshape\pdffontexpand\font 20 20 5 autoexpand}%
    \let\arxivbibitem\bibitem
    \def\bibitem[#1]#2{\arxivbibitem[#1]{#2}%
        \pdfadjustspacing=\ifnum\pdfstrcmp{#2}{rahmanzadehgervi2024blind}=0 2\else 0\fi\relax}%
    \bibliography{main,supp}

\begin{thebibliography}{47}
\providecommand{\natexlab}[1]{#1}
\providecommand{\url}[1]{\texttt{#1}}
\expandafter\ifx\csname urlstyle\endcsname\relax
  \providecommand{\doi}[1]{doi: #1}\else
  \providecommand{\doi}{doi: \begingroup \urlstyle{rm}\Url}\fi

\bibitem[Assouel et~al.(2026)Assouel, Campbell, Bengio, and
  Webb]{assouel2026symbolic}
Rim Assouel, Declan Campbell, Yoshua Bengio, and Taylor Webb.
\newblock Visual symbolic mechanisms: Emergent symbol processing in vision
  language models.
\newblock In \emph{International Conference on Learning Representations
  (ICLR)}, 2026.

\bibitem[Bai et~al.(2023)Bai, Bai, Yang, Wang, Tan, Wang, Lin, Zhou, and
  Zhou]{bai2023qwenvl}
Jinze Bai, Shuai Bai, Shusheng Yang, Shijie Wang, Sinan Tan, Peng Wang, Junyang
  Lin, Chang Zhou, and Jingren Zhou.
\newblock {Qwen-VL}: A versatile vision-language model for understanding,
  localization, text reading, and beyond.
\newblock \emph{arXiv preprint arXiv:2308.12966}, 2023.

\bibitem[Bai et~al.(2025{\natexlab{a}})Bai, Cai, Chen, Chen, Chen, Cheng, Deng,
  Ding, Gao, Ge, Ge, Guo, Huang, Huang, Huang, Hui, Jiang, Li, Li, Li, Li, Lin,
  Lin, Liu, Liu, Liu, Liu, Liu, Liu, Lu, Luo, Lv, Men, Meng, Ren, Ren, Song,
  Sun, Tang, Tu, Wan, Wang, Wang, Wang, Wang, Xie, Xu, Xu, Xu, Yang, Yang,
  Yang, Yang, Yu, Zhang, Zhang, Zhang, Zheng, Zhong, Zhou, Zhou, Zhou, Zhu, and
  Zhu]{bai2025qwen3vl}
Shuai Bai, Yuxuan Cai, Ruizhe Chen, Keqin Chen, Xionghui Chen, Zesen Cheng,
  Lianghao Deng, Wei Ding, Chang Gao, Chunjiang Ge, Wenbin Ge, Zhifang Guo,
  Qidong Huang, Jie Huang, Fei Huang, Binyuan Hui, Shutong Jiang, Zhaohai Li,
  Mingsheng Li, Mei Li, Kaixin Li, Zicheng Lin, Junyang Lin, Xuejing Liu,
  Jiawei Liu, Chenglong Liu, Yang Liu, Dayiheng Liu, Shixuan Liu, Dunjie Lu,
  Ruilin Luo, Chenxu Lv, Rui Men, Lingchen Meng, Xuancheng Ren, Xingzhang Ren,
  Sibo Song, Yuchong Sun, Jun Tang, Jianhong Tu, Jianqiang Wan, Peng Wang,
  Pengfei Wang, Qiuyue Wang, Yuxuan Wang, Tianbao Xie, Yiheng Xu, Haiyang Xu,
  Jin Xu, Zhibo Yang, Mingkun Yang, Jianxin Yang, An Yang, Bowen Yu, Fei Zhang,
  Hang Zhang, Xi Zhang, Bo Zheng, Humen Zhong, Jingren Zhou, Fan Zhou, Jing
  Zhou, Yuanzhi Zhu, and Ke Zhu.
\newblock {Qwen3-VL} technical report.
\newblock \emph{arXiv preprint arXiv:2511.21631}, 2025{\natexlab{a}}.

\bibitem[Bai et~al.(2025{\natexlab{b}})Bai, Chen, Liu, Wang, Ge, Song, Dang,
  Wang, Wang, Tang, Zhong, Zhu, Yang, Li, Wan, Wang, Ding, Fu, Xu, Ye, Zhang,
  Xie, Cheng, Zhang, Yang, Xu, and Lin]{bai2025qwen25vl}
Shuai Bai, Keqin Chen, Xuejing Liu, Jialin Wang, Wenbin Ge, Sibo Song, Kai
  Dang, Peng Wang, Shijie Wang, Jun Tang, Humen Zhong, Yuanzhi Zhu, Mingkun
  Yang, Zhaohai Li, Jianqiang Wan, Pengfei Wang, Wei Ding, Zheren Fu, Yiheng
  Xu, Jiabo Ye, Xi Zhang, Tianbao Xie, Zesen Cheng, Hang Zhang, Zhibo Yang,
  Haiyang Xu, and Junyang Lin.
\newblock {Qwen2.5-VL} technical report.
\newblock \emph{arXiv preprint arXiv:2502.13923}, 2025{\natexlab{b}}.

\bibitem[Campbell et~al.(2024)Campbell, Rane, Giallanza, De~Sabbata, Ghods,
  Joshi, Ku, Frankland, Griffiths, Cohen, and Webb]{campbell2024binding}
Declan Campbell, Sunayana Rane, Tyler Giallanza, Nicol{\`o} De~Sabbata, Kia
  Ghods, Amogh Joshi, Alexander Ku, Steven~M. Frankland, Thomas~L. Griffiths,
  Jonathan~D. Cohen, and Taylor Webb.
\newblock Understanding the limits of vision language models through the lens
  of the binding problem.
\newblock In \emph{Advances in Neural Information Processing Systems
  (NeurIPS)}, pages 113436--113460, 2024.

\bibitem[Carion et~al.(2020)Carion, Massa, Synnaeve, Usunier, Kirillov, and
  Zagoruyko]{carion2020detr}
Nicolas Carion, Francisco Massa, Gabriel Synnaeve, Nicolas Usunier, Alexander
  Kirillov, and Sergey Zagoruyko.
\newblock End-to-end object detection with transformers.
\newblock In \emph{Proceedings of the European Conference on Computer Vision
  (ECCV)}, pages 213--229, 2020.

\bibitem[Chen et~al.(2023)Chen, Zhang, Zeng, Zhang, Zhu, and
  Zhao]{chen2023shikra}
Keqin Chen, Zhao Zhang, Weili Zeng, Richong Zhang, Feng Zhu, and Rui Zhao.
\newblock Shikra: Unleashing multimodal {LLM}'s referential dialogue magic.
\newblock \emph{arXiv preprint arXiv:2306.15195}, 2023.

\bibitem[Chen et~al.(2022)Chen, Saxena, Li, Fleet, and Hinton]{chen2022pix2seq}
Ting Chen, Saurabh Saxena, Lala Li, David~J. Fleet, and Geoffrey Hinton.
\newblock {Pix2seq}: A language modeling framework for object detection.
\newblock In \emph{International Conference on Learning Representations
  (ICLR)}, 2022.

\bibitem[Chen et~al.(2024)Chen, Ma, Zhang, Xu, Qian, Yang, Fouhey, and
  Chai]{chen2024rope}
Xuweiyi Chen, Ziqiao Ma, Xuejun Zhang, Sihan Xu, Shengyi Qian, Jianing Yang,
  David~F. Fouhey, and Joyce Chai.
\newblock Multi-object hallucination in vision language models.
\newblock In \emph{Advances in Neural Information Processing Systems
  (NeurIPS)}, pages 44393--44418, 2024.

\bibitem[Deng and Yang(2025)]{deng2025maskcd}
Jingyuan Deng and Yujiu Yang.
\newblock {MaskCD}: Mitigating {LVLM} hallucinations by image head masked
  contrastive decoding.
\newblock In \emph{Findings of the Association for Computational Linguistics:
  EMNLP 2025}, pages 18854--18866, 2025.

\bibitem[Gandikota and Bau(2026)]{gandikota2026gaze}
Rohit Gandikota and David Bau.
\newblock Gaze heads: How {VLMs} look at what they describe.
\newblock \emph{arXiv preprint arXiv:2606.14703}, 2026.

\bibitem[Gema et~al.(2025)Gema, Jin, Abdulaal, Diethe, Teare, Alex, Minervini,
  and Saseendran]{gema2025decore}
Aryo~Pradipta Gema, Chen Jin, Ahmed Abdulaal, Tom Diethe, Philip~Alexander
  Teare, Beatrice Alex, Pasquale Minervini, and Amrutha Saseendran.
\newblock {DeCoRe}: Decoding by contrasting retrieval heads to mitigate
  hallucinations.
\newblock In \emph{Findings of the Association for Computational Linguistics:
  EMNLP 2025}, pages 10003--10039, 2025.

\bibitem[Geva et~al.(2023)Geva, Bastings, Filippova, and
  Globerson]{geva2023dissecting}
Mor Geva, Jasmijn Bastings, Katja Filippova, and Amir Globerson.
\newblock Dissecting recall of factual associations in auto-regressive language
  models.
\newblock In \emph{Proceedings of the 2023 Conference on Empirical Methods in
  Natural Language Processing (EMNLP)}, pages 12216--12235, 2023.

\bibitem[Goldowsky-Dill et~al.(2023)Goldowsky-Dill, MacLeod, Sato, and
  Arora]{goldowskydill2023pathpatching}
Nicholas Goldowsky-Dill, Chris MacLeod, Lucas Sato, and Aryaman Arora.
\newblock Localizing model behavior with path patching.
\newblock \emph{arXiv preprint arXiv:2304.05969}, 2023.

\bibitem[Haputhanthri et~al.(2026)Haputhanthri, Campbell, Assouel, Cohen, and
  Webb]{haputhanthri2026binding}
Udith Haputhanthri, Declan Campbell, Rim Assouel, Jonathan~D. Cohen, and
  Taylor~W. Webb.
\newblock Binding visual features point by point.
\newblock In \emph{Advances in Neural Information Processing Systems
  (NeurIPS)}, 2026.

\bibitem[Hasani et~al.(2026)Hasani, Izadi, Askari, Bagherian, Mohammadian,
  Izadi, and Baghshah]{hasani2026counting}
Hosein Hasani, Amirmohammad Izadi, Fatemeh Askari, Mobin Bagherian, Sadegh
  Mohammadian, Mohammad Izadi, and Mahdieh~Soleymani Baghshah.
\newblock Understanding counting mechanisms in large language and
  vision-language models.
\newblock In \emph{Proceedings of the IEEE/CVF Conference on Computer Vision
  and Pattern Recognition (CVPR)}, pages 5125--5133, 2026.

\bibitem[Hiraoka and Inui(2025)]{hiraoka2025repetition}
Tatsuya Hiraoka and Kentaro Inui.
\newblock Repetition neurons: How do language models produce repetitions?
\newblock In \emph{Proceedings of the 2025 Conference of the Nations of the
  Americas Chapter of the Association for Computational Linguistics: Human
  Language Technologies (NAACL), Volume 2: Short Papers}, pages 483--495, 2025.

\bibitem[Itti et~al.(1998)Itti, Koch, and Niebur]{itti1998saliency}
Laurent Itti, Christof Koch, and Ernst Niebur.
\newblock A model of saliency-based visual attention for rapid scene analysis.
\newblock \emph{IEEE Transactions on Pattern Analysis and Machine
  Intelligence}, 20\penalty0 (11):\penalty0 1254--1259, 1998.

\bibitem[Jiang et~al.(2026)Jiang, Huo, Chen, Xiong, Zeng, Chen, Ren, Yu, and
  Zhang]{jiang2026rexomni}
Qing Jiang, Junan Huo, Xingyu Chen, Yuda Xiong, Zhaoyang Zeng, Yihao Chen,
  Tianhe Ren, Junzhi Yu, and Lei Zhang.
\newblock Detect anything via next point prediction.
\newblock In \emph{Proceedings of the IEEE/CVF Conference on Computer Vision
  and Pattern Recognition (CVPR)}, pages 25472--25483, 2026.

\bibitem[Kaduri et~al.(2025)Kaduri, Bagon, and Dekel]{kaduri2025whats}
Omri Kaduri, Shai Bagon, and Tali Dekel.
\newblock What's in the image? {A} deep-dive into the vision of vision language
  models.
\newblock In \emph{Proceedings of the IEEE/CVF Conference on Computer Vision
  and Pattern Recognition (CVPR)}, pages 14549--14558, 2025.

\bibitem[Kang et~al.(2025)Kang, Kim, Kim, and Hwang]{kang2025fewheads}
Seil Kang, Jinyeong Kim, Junhyeok Kim, and Seong~Jae Hwang.
\newblock Your large vision-language model only needs a few attention heads for
  visual grounding.
\newblock In \emph{Proceedings of the IEEE/CVF Conference on Computer Vision
  and Pattern Recognition (CVPR)}, pages 9339--9350, 2025.

\bibitem[Keskar et~al.(2019)Keskar, McCann, Varshney, Xiong, and
  Socher]{keskar2019ctrl}
Nitish~Shirish Keskar, Bryan McCann, Lav~R. Varshney, Caiming Xiong, and
  Richard Socher.
\newblock {CTRL}: A conditional transformer language model for controllable
  generation.
\newblock \emph{arXiv preprint arXiv:1909.05858}, 2019.

\bibitem[Leng et~al.(2024)Leng, Zhang, Chen, Li, Lu, Miao, and
  Bing]{leng2024vcd}
Sicong Leng, Hang Zhang, Guanzheng Chen, Xin Li, Shijian Lu, Chunyan Miao, and
  Lidong Bing.
\newblock Mitigating object hallucinations in large vision-language models
  through visual contrastive decoding.
\newblock In \emph{Proceedings of the IEEE/CVF Conference on Computer Vision
  and Pattern Recognition (CVPR)}, pages 13872--13882, 2024.

\bibitem[Li et~al.(2023)Li, Holtzman, Fried, Liang, Eisner, Hashimoto,
  Zettlemoyer, and Lewis]{li2023contrastive}
Xiang~Lisa Li, Ari Holtzman, Daniel Fried, Percy Liang, Jason Eisner,
  Tatsunori~B. Hashimoto, Luke Zettlemoyer, and Mike Lewis.
\newblock Contrastive decoding: Open-ended text generation as optimization.
\newblock In \emph{Proceedings of the 61st Annual Meeting of the Association
  for Computational Linguistics (ACL), Volume 1: Long Papers}, pages
  12286--12312, 2023.

\bibitem[Lin et~al.(2014)Lin, Maire, Belongie, Hays, Perona, Ramanan,
  Doll{\'a}r, and Zitnick]{lin2014coco}
Tsung-Yi Lin, Michael Maire, Serge Belongie, James Hays, Pietro Perona, Deva
  Ramanan, Piotr Doll{\'a}r, and C.~Lawrence Zitnick.
\newblock {Microsoft COCO}: Common objects in context.
\newblock In \emph{Proceedings of the European Conference on Computer Vision
  (ECCV)}, pages 740--755, 2014.

\bibitem[McDougall et~al.(2024)McDougall, Conmy, Rushing, McGrath, and
  Nanda]{mcdougall2024copy}
Callum~Stuart McDougall, Arthur Conmy, Cody Rushing, Thomas McGrath, and Neel
  Nanda.
\newblock Copy suppression: Comprehensively understanding a motif in language
  model attention heads.
\newblock In \emph{Proceedings of the 7th BlackboxNLP Workshop: Analyzing and
  Interpreting Neural Networks for NLP}, pages 337--363, 2024.

\bibitem[McGrath et~al.(2023)McGrath, Rahtz, Kram{\'a}r, Mikulik, and
  Legg]{mcgrath2023hydraeffect}
Thomas McGrath, Matthew Rahtz, J{\'a}nos Kram{\'a}r, Vladimir Mikulik, and
  Shane Legg.
\newblock The {Hydra} effect: Emergent self-repair in language model
  computations.
\newblock \emph{arXiv preprint arXiv:2307.15771}, 2023.

\bibitem[Meng et~al.(2022)Meng, Bau, Andonian, and Belinkov]{meng2022rome}
Kevin Meng, David Bau, Alex Andonian, and Yonatan Belinkov.
\newblock Locating and editing factual associations in {GPT}.
\newblock In \emph{Advances in Neural Information Processing Systems
  (NeurIPS)}, pages 17359--17372, 2022.

\bibitem[Neo et~al.(2025)Neo, Ong, Torr, Geva, Krueger, and
  Barez]{neo2025interpreting}
Clement Neo, Luke Ong, Philip Torr, Mor Geva, David Krueger, and Fazl Barez.
\newblock Towards interpreting visual information processing in vision-language
  models.
\newblock In \emph{International Conference on Learning Representations
  (ICLR)}, pages 57172--57189, 2025.

\bibitem[Park et~al.(2026)Park, Choi, Lee, and Sung]{park2026retrievalvision}
Chanho Park, Daehyeon Choi, Jihyun Lee, and Minhyuk Sung.
\newblock Retrieval heads meet vision: Uncovering how {VLMs} locate and extract
  visual information.
\newblock In \emph{Advances in Neural Information Processing Systems
  (NeurIPS)}, 2026.

\bibitem[Peng et~al.(2024)Peng, Wang, Dong, Hao, Huang, Ma, Ye, and
  Wei]{peng2024kosmos2}
Zhiliang Peng, Wenhui Wang, Li Dong, Yaru Hao, Shaohan Huang, Shuming Ma,
  Qixiang Ye, and Furu Wei.
\newblock Grounding multimodal large language models to the world.
\newblock In \emph{International Conference on Learning Representations
  (ICLR)}, pages 51575--51598, 2024.

\bibitem[Rahmanzadehgervi et~al.(2024)Rahmanzadehgervi, Bolton, Taesiri, and
  Nguyen]{rahmanzadehgervi2024blind}
Pooyan Rahmanzadehgervi, Logan Bolton, Mohammad~Reza Taesiri, and Anh~Totti
  Nguyen.
\newblock Vision language models are blind.
\newblock In \emph{Proceedings of the Asian Conference on Computer Vision
  (ACCV)}, pages 18--34, 2024.

\bibitem[Ren et~al.(2015)Ren, He, Girshick, and Sun]{ren2015faster}
Shaoqing Ren, Kaiming He, Ross Girshick, and Jian Sun.
\newblock Faster {R-CNN}: Towards real-time object detection with region
  proposal networks.
\newblock In \emph{Advances in Neural Information Processing Systems
  (NeurIPS)}, pages 91--99, 2015.

\bibitem[Schauml{\"o}ffel et~al.(2026)Schauml{\"o}ffel, Vilas, and
  Roig]{schaumloffel2026localization}
Timothy Schauml{\"o}ffel, Martina~G. Vilas, and Gemma Roig.
\newblock Mechanisms of object localization in vision-language models.
\newblock In \emph{Proceedings of the IEEE/CVF Conference on Computer Vision
  and Pattern Recognition (CVPR)}, pages 31356--31365, 2026.

\bibitem[Shao et~al.(2018)Shao, Zhao, Li, Xiao, Yu, Zhang, and
  Sun]{shao2018crowdhuman}
Shuai Shao, Zijian Zhao, Boxun Li, Tete Xiao, Gang Yu, Xiangyu Zhang, and Jian
  Sun.
\newblock {CrowdHuman}: A benchmark for detecting human in a crowd.
\newblock \emph{arXiv preprint arXiv:1805.00123}, 2018.

\bibitem[Vig et~al.(2020)Vig, Gehrmann, Belinkov, Qian, Nevo, Singer, and
  Shieber]{vig2020causal}
Jesse Vig, Sebastian Gehrmann, Yonatan Belinkov, Sharon Qian, Daniel Nevo,
  Yaron Singer, and Stuart Shieber.
\newblock Investigating gender bias in language models using causal mediation
  analysis.
\newblock In \emph{Advances in Neural Information Processing Systems
  (NeurIPS)}, pages 12388--12401, 2020.

\bibitem[Wang et~al.(2026)Wang, Kuang, Yin, Li, Zeng, Zhang, Guo, Li, and
  Hou]{wang2026winardet}
Chenxu Wang, Hangyi Kuang, Bowen Yin, Yuxuan Li, Quansheng Zeng, Yang Zhang, Xu
  Guo, Xiang Li, and Qibin Hou.
\newblock {WinARDet}: Compressed window auto-regression for long-horizon
  vision-language grounding.
\newblock \emph{arXiv preprint arXiv:2610.19419}, 2026.

\bibitem[Wang et~al.(2023)Wang, Variengien, Conmy, Shlegeris, and
  Steinhardt]{wang2023ioi}
Kevin Wang, Alexandre Variengien, Arthur Conmy, Buck Shlegeris, and Jacob
  Steinhardt.
\newblock Interpretability in the wild: a circuit for indirect object
  identification in {GPT-2} small.
\newblock In \emph{International Conference on Learning Representations
  (ICLR)}, 2023.

\bibitem[Wang et~al.(2025)Wang, Gao, Gu, Pu, Cui, Wei, Liu, Jing, Ye, Shao,
  Wang, Chen, Zhang, Yang, Wang, Wei, Yin, Li, Cui, Chen, Ding, Tian, Wu, Xie,
  Li, Yang, Duan, Wang, Hou, Hao, Zhang, Li, Zhao, Duan, Deng, Fu, He, Wang,
  He, Shi, He, Xiong, Lv, Wu, Shao, Zhang, Deng, Qi, Ge, Guo, Zhang, Zhang,
  Cao, Lin, Tang, Gao, Huang, Gu, Lyu, Tang, Wang, Lv, Ouyang, Wang, Dou, Zhu,
  Lu, Lin, Dai, Su, Zhou, Chen, Qiao, Wang, and Luo]{wang2025internvl35}
Weiyun Wang, Zhangwei Gao, Lixin Gu, Hengjun Pu, Long Cui, Xingguang Wei,
  Zhaoyang Liu, Linglin Jing, Shenglong Ye, Jie Shao, Zhaokai Wang, Zhe Chen,
  Hongjie Zhang, Ganlin Yang, Haomin Wang, Qi Wei, Jinhui Yin, Wenhao Li, Erfei
  Cui, Guanzhou Chen, Zichen Ding, Changyao Tian, Zhenyu Wu, Jingjing Xie,
  Zehao Li, Bowen Yang, Yuchen Duan, Xuehui Wang, Zhi Hou, Haoran Hao, Tianyi
  Zhang, Songze Li, Xiangyu Zhao, Haodong Duan, Nianchen Deng, Bin Fu, Yinan
  He, Yi Wang, Conghui He, Botian Shi, Junjun He, Yingtong Xiong, Han Lv, Lijun
  Wu, Wenqi Shao, Kaipeng Zhang, Huipeng Deng, Biqing Qi, Jiaye Ge, Qipeng Guo,
  Wenwei Zhang, Songyang Zhang, Maosong Cao, Junyao Lin, Kexian Tang, Jianfei
  Gao, Haian Huang, Yuzhe Gu, Chengqi Lyu, Huanze Tang, Rui Wang, Haijun Lv,
  Wanli Ouyang, Limin Wang, Min Dou, Xizhou Zhu, Tong Lu, Dahua Lin, Jifeng
  Dai, Weijie Su, Bowen Zhou, Kai Chen, Yu Qiao, Wenhai Wang, and Gen Luo.
\newblock {InternVL3.5}: Advancing open-source multimodal models in
  versatility, reasoning, and efficiency.
\newblock \emph{arXiv preprint arXiv:2508.18265}, 2025.

\bibitem[Xiao et~al.(2024)Xiao, Wu, Xu, Dai, Hu, Lu, Zeng, Liu, and
  Yuan]{xiao2024florence2}
Bin Xiao, Haiping Wu, Weijian Xu, Xiyang Dai, Houdong Hu, Yumao Lu, Michael
  Zeng, Ce Liu, and Lu Yuan.
\newblock {Florence-2}: Advancing a unified representation for a variety of
  vision tasks.
\newblock In \emph{Proceedings of the IEEE/CVF Conference on Computer Vision
  and Pattern Recognition (CVPR)}, pages 4818--4829, 2024.

\bibitem[Xu et~al.(2022)Xu, Liu, Yan, Cai, Li, and Li]{xu2022breakloop}
Jin Xu, Xiaojiang Liu, Jianhao Yan, Deng Cai, Huayang Li, and Jian Li.
\newblock Learning to break the loop: Analyzing and mitigating repetitions for
  neural text generation.
\newblock In \emph{Advances in Neural Information Processing Systems
  (NeurIPS)}, pages 3082--3095, 2022.

\bibitem[Yan and Jia(2025)]{yan2025promote}
Tianyi~Lorena Yan and Robin Jia.
\newblock Promote, suppress, iterate: How language models answer one-to-many
  factual queries.
\newblock In \emph{Proceedings of the 2025 Conference on Empirical Methods in
  Natural Language Processing (EMNLP)}, pages 16111--16134, 2025.

\bibitem[Yang et~al.(2025)Yang, Li, Yang, Zhang, Hui, Zheng, Yu, Gao, Huang,
  Lv, Zheng, Liu, Zhou, Huang, Hu, Ge, Wei, Lin, Tang, Yang, Tu, Zhang, Yang,
  Yang, Zhou, Zhou, Lin, Dang, Bao, Yang, Yu, Deng, Li, Xue, Li, Zhang, Wang,
  Zhu, Men, Gao, Liu, Luo, Li, Tang, Yin, Ren, Wang, Zhang, Ren, Fan, Su,
  Zhang, Zhang, Wan, Liu, Wang, Cui, Zhang, Zhou, and Qiu]{yang2025qwen3}
An Yang, Anfeng Li, Baosong Yang, Beichen Zhang, Binyuan Hui, Bo Zheng, Bowen
  Yu, Chang Gao, Chengen Huang, Chenxu Lv, Chujie Zheng, Dayiheng Liu, Fan
  Zhou, Fei Huang, Feng Hu, Hao Ge, Haoran Wei, Huan Lin, Jialong Tang, Jian
  Yang, Jianhong Tu, Jianwei Zhang, Jianxin Yang, Jiaxi Yang, Jing Zhou,
  Jingren Zhou, Junyang Lin, Kai Dang, Keqin Bao, Kexin Yang, Le Yu, Lianghao
  Deng, Mei Li, Mingfeng Xue, Mingze Li, Pei Zhang, Peng Wang, Qin Zhu, Rui
  Men, Ruize Gao, Shixuan Liu, Shuang Luo, Tianhao Li, Tianyi Tang, Wenbiao
  Yin, Xingzhang Ren, Xinyu Wang, Xinyu Zhang, Xuancheng Ren, Yang Fan, Yang
  Su, Yichang Zhang, Yinger Zhang, Yu Wan, Yuqiong Liu, Zekun Wang, Zeyu Cui,
  Zhenru Zhang, Zhipeng Zhou, and Zihan Qiu.
\newblock {Qwen3} technical report.
\newblock \emph{arXiv preprint arXiv:2505.09388}, 2025.

\bibitem[Zhan et~al.(2024)Zhan, Zhu, Chen, Yang, Tang, and
  Wang]{zhan2024griffon}
Yufei Zhan, Yousong Zhu, Zhiyang Chen, Fan Yang, Ming Tang, and Jinqiao Wang.
\newblock Griffon: Spelling out all object locations at any granularity with
  large language models.
\newblock In \emph{Proceedings of the European Conference on Computer Vision
  (ECCV)}, pages 405--422, 2024.

\bibitem[Zhang and Nanda(2024)]{zhang2024patching}
Fred Zhang and Neel Nanda.
\newblock Towards best practices of activation patching in language models:
  Metrics and methods.
\newblock In \emph{International Conference on Learning Representations
  (ICLR)}, pages 1651--1678, 2024.

\bibitem[Zhang et~al.(2025)Zhang, Yadav, Han, and Shutova]{zhang2025crossmodal}
Zhi Zhang, Srishti Yadav, Fengze Han, and Ekaterina Shutova.
\newblock Cross-modal information flow in multimodal large language models.
\newblock In \emph{Proceedings of the IEEE/CVF Conference on Computer Vision
  and Pattern Recognition (CVPR)}, pages 19781--19791, 2025.

\bibitem[Zhu et~al.(2025)Zhu, Wang, Chen, Liu, Ye, Gu, Tian, Duan, Su, Shao,
  Gao, Cui, Wang, Cao, Liu, Wei, Zhang, Wang, Xu, Li, Wang, Deng, Li, He,
  Jiang, Luo, Wang, He, Shi, Zhang, Shao, He, Xiong, Qu, Sun, Jiao, Lv, Wu,
  Zhang, Deng, Ge, Chen, Wang, Dou, Lu, Zhu, Lu, Lin, Qiao, Dai, and
  Wang]{zhu2025internvl3}
Jinguo Zhu, Weiyun Wang, Zhe Chen, Zhaoyang Liu, Shenglong Ye, Lixin Gu, Hao
  Tian, Yuchen Duan, Weijie Su, Jie Shao, Zhangwei Gao, Erfei Cui, Xuehui Wang,
  Yue Cao, Yangzhou Liu, Xingguang Wei, Hongjie Zhang, Haomin Wang, Weiye Xu,
  Hao Li, Jiahao Wang, Nianchen Deng, Songze Li, Yinan He, Tan Jiang, Jiapeng
  Luo, Yi Wang, Conghui He, Botian Shi, Xingcheng Zhang, Wenqi Shao, Junjun He,
  Yingtong Xiong, Wenwen Qu, Peng Sun, Penglong Jiao, Han Lv, Lijun Wu, Kaipeng
  Zhang, Huipeng Deng, Jiaye Ge, Kai Chen, Limin Wang, Min Dou, Lewei Lu,
  Xizhou Zhu, Tong Lu, Dahua Lin, Yu Qiao, Jifeng Dai, and Wenhai Wang.
\newblock {InternVL3}: Exploring advanced training and test-time recipes for
  open-source multimodal models.
\newblock \emph{arXiv preprint arXiv:2504.10479}, 2025.

\end{thebibliography}
}

%%%%%%%%% SUPPLEMENTARY MATERIAL
\startsupplementary
%% The title is set in one-column mode, because the supplementary material consists mostly of tables.
\begingroup
\renewcommand{\twocolumn}[1][]{\onecolumn{#1\par}}
\maketitlesupplementary
\endgroup

\Crefrange{sec:supp-task}{sec:supp-digits} give the values behind the figures and tables of the main paper for each model, together with the numbers of images, the 95\% confidence intervals, the results of the tests, and the details of the procedures.
\Crefrange{sec:supp-models}{sec:supp-iv3} report further experiments. They cover larger models of the same families (\cref{sec:supp-models}), how the loop rate depends on the strength of the contrast, the choice of heads, and the decoding setting (\cref{sec:supp-intervention}), a second prompt (\cref{sec:supp-prompt}), and a model built on a different language model (\cref{sec:supp-iv3}).
\Cref{sec:supp-related} relates the results to prior and concurrent work.
\Cref{tab:guide-questions} lists questions that a reader may have, with a short answer to each and the place where the evidence is given.
\Cref{tab:guide-map} maps the figures, tables, and sections of the main paper to the tables of this document.
Throughout, ``the method'' refers to the method of the main paper, with the 16 history heads, $\alpha=2$, and all positions. Rows with other head sets, other numbers of heads, other values of $\alpha$, or a reselected setting are controls or sensitivity analyses and are labeled as such.

Unless stated otherwise, values are means over images, square brackets give 95\% intervals from a bootstrap over images, and $n$ is the number of images.
When two values are listed without model names, the first is for Qwen3-VL-2B and the second for InternVL3.5-2B.
A head is written as (layer, head), and both indices start from 0.
Citation numbers refer to the reference list that follows the main paper.
Figures, tables, and equations of this document are numbered with the prefix S, and its sections are lettered. Numbers without a prefix, such as Fig.~4d, Tab.~1, and Sec.~5.2, refer to the main paper.

% The style file writes each section title to the contents as "\hskip -1em.~Title", which assumes
% that the letter is followed by a space of 1em. The letter and its period are set together here, in a
% box of fixed width, so that the period follows the letter and the titles start in one column.
{\small\setcounter{tocdepth}{1}\def\numberline#1\hskip -1em.~{\makebox[1.6em][l]{#1.}}\tableofcontents}
\begin{table}[H]
\caption{Questions that a reader may have, short answers, and where the evidence is given.}
\label{tab:guide-questions}
\centering
\widetab
\begin{tabular}{@{}p{4.3cm}p{10.2cm}>{\raggedright\arraybackslash}p{2.3cm}@{}}
\toprule
Question & Answer & Where \\
\midrule
Do the findings extend beyond the two 2B models, which share one language-model configuration? & Qwen3-VL-8B and InternVL3.5-8B also read their generated boxes and keep the history in the box text tokens. When the second box cannot be read, its object is written again in 0.99 and 0.96 of the well-formed outputs. When the box text tokens are patched with those of another object's box, that object is left unwritten in 0.97 and 1.00 of the images. InternVL3-9B, whose language model is not from the Qwen family, has history heads as well. When its 16 history heads cannot read a box, the object of that box is written again in 0.54 of the well-formed outputs, against 0.00 for random heads. With the method, its loop rate goes from 0.021 to 0.000 and its F1 from 0.500 to 0.501. & \cref{sec:supp-models,sec:supp-iv3}, \cref{tab:positions-other,tab:kv-other,tab:iv3-positions,tab:iv3-table1} \\
\addlinespace[3pt]
Do the findings depend on the prompt? & With a prompt in the grounding format of InternVL3.5-2B, the same six localization heads are selected, 11 of the 16 history heads are the same, and every comparison that can be measured goes in the same direction. With the heads and the setting of the main paper unchanged, the method lowers the loop rate from 0.054 to 0.000 and raises F1 from 0.386 to 0.404. & \cref{sec:supp-prompt}, \cref{tab:prompt-tests,tab:prompt-table1} \\
\addlinespace[3pt]
Does the effect of \maintab{tab:application} come from the choice of heads, or would any second pass that cannot read the generated boxes do? & It comes from the choice of heads. With everything else unchanged, the loop rate is 0.019 and 0.009 with the history heads. It rises to 0.147 and 0.035 when all 448 heads are knocked out instead, to 0.190 and 0.046 with the 16 other heads that attend most to the generated boxes, and to 0.222 and 0.096 with 16 random heads (mean of ten draws, and 0.230 and 0.067 with the three draws of \maintab{tab:application}). Each of these three differences is significant in the loop rate and in F1. The 16 heads that follow in the history-head ranking come close (0.057 and 0.027), so the effect follows the ranking. & \cref{sec:supp-intervention}, \cref{tab:k-controls,tab:k-controls-tests} \\
\addlinespace[3pt]
Do the history heads prevent loops in ordinary generation, and does the loop rate follow the strength of the contrast? & Yes. In a single pass without any contrast, keeping the history heads from reading the generated boxes raises the loop rate from 0.251 to 0.724 and from 0.082 to 0.457, whereas the same knockout of 16 random heads changes it by less than 0.05. In the contrast, a negative $\alpha$ raises the loop rate above the baseline, and a positive $\alpha$ lowers it progressively. & \cref{sec:supp-intervention}, \cref{tab:k-alpha,tab:k-controls}, \cref{fig:alpha} \\
\addlinespace[3pt]
What does the method change in the output, and can post-processing or a repetition penalty achieve the same? & The outputs depart from the baseline in the second box, 13 and 19 boxes (median) before a loop starts, and at that point the method almost always writes another box, so it does not work by cutting a loop short. On the pairs whose baseline output loops, it writes 0.91 and 0.71 more correct boxes per pair. Post-processing cannot change the loop rate, and repetition penalties tuned on separate pairs leave several times as many loops as the method. & \cref{sec:supp-intervention}, \cref{tab:k-divergence,tab:k-loop-pairs,tab:k-extended} \\
\addlinespace[3pt]
How was the setting chosen, and does the result hold on other data and under sampling? & The setting was chosen on 300 separate tuning pairs by a rule fixed in advance, which selected $\alpha=2$ for both models, and F1 is nearly flat for $\alpha$ between 1 and 4. On 2,351 additional pairs, the loop rate falls from 0.209 to 0.019 and from 0.072 to 0.014. Under sampling, it falls from 0.169 to 0.017 and from 0.012 to 0.005. & \cref{sec:supp-intervention}, \cref{tab:tf-tuning,tab:k-alpha,tab:k-extended} \\
\addlinespace[3pt]
What does the method cost? & Two forward passes per token. Because its outputs are shorter, the estimated time per pair equals that of the baseline for Qwen3-VL-2B and is 1.42 times as long for InternVL3.5-2B. & \cref{sec:supp-intervention}, \cref{tab:k-cost} \\
\addlinespace[3pt]
Are the images used to select the heads separate from the evaluation images, and how are the effects tested? & The evaluation images are disjoint from the images used to select the heads, and the pairs of \maintab{tab:application} exclude every image used to select heads. Rates are reported with 95\% intervals from a bootstrap over images, and the tests use Holm correction. & \cref{sec:supp-data}, \cref{tab:sets,tab:images,tab:tests} \\
\addlinespace[3pt]
Why 16 history heads and six localization heads, and how stable is the selection? & Both numbers were fixed before the experiments and were not tuned. When the images used for the selection are resampled, 13.6 of the 16 history heads stay in the set on average, and two halves of the images share 11.1 and 11.3 heads, against 0.57 expected by chance. The loop rate is already well below the baseline with four heads and changes little from 16 to 64 heads. & \cref{sec:supp-heads,sec:supp-intervention}, \cref{fig:headset} \\
\addlinespace[3pt]
Why is the object written again in only 0.57 and 0.36 of the images after mirroring (\mainfig[c]{fig:region})? & In most of the other images, the unchanged box still overlaps the mirrored object. The object is written again in 0.82 and 0.60 of the images where the box does not overlap it at all, and in 0.09 and 0.00 where their IoU exceeds 0.5, as expected if the history is tied to image regions. & \cref{sec:supp-history}, \cref{tab:g-mirror,tab:g-mirror-overlap} \\
\addlinespace[3pt]
How are heads defined under grouped-query attention, and are the interventions specified exactly? & A head is a query head, and two query heads share the keys and values of one key-value head. \Cref{sec:supp-interventions} writes every intervention as a formula. For each experiment, a check confirms that an intervention that should change nothing leaves the output unchanged. & \cref{sec:supp-interventions}, \cref{tab:noop} \\
\addlinespace[3pt]
How does the method relate to contrastive decoding with masked heads and to concurrent work on loops? & Earlier methods~\cite{gema2025decore,deng2025maskcd} mask heads chosen by a general property, such as retrieval or attention to the image. Here the heads and the tokens come from a causal analysis of the behavior that the decoding targets, and other head sets leave many more loops. WinARDet~\cite{wang2026winardet} observes that the onset of loops coincides with growing attention to earlier answers and proposes a remedy that requires training. Our evidence is causal and concerns specific heads, and the method needs no training. & \cref{sec:supp-related} \\
\bottomrule
\end{tabular}
\end{table}

\begin{table}[H]
\caption{Where the values and details behind each figure, table, and section of the main paper are given.}
\label{tab:guide-map}
\centering
\widetab
\begin{tabular}{@{}p{6.4cm}p{10.0cm}@{}}
\toprule
Main paper & This document \\
\midrule
Fig.~1: example with every generated token & \cref{sec:supp-digits} (\cref{fig:token-attention,fig:tokens-loc,fig:tokens-all}) \\
Sec.~3.1: models, prompt, accuracy & \cref{sec:supp-task} (\cref{tab:accuracy}), and \cref{sec:supp-prompt} for a second prompt \\
Secs.~3.2 and 3.3: positions, head sets, interventions & \cref{sec:supp-heads} (\cref{tab:head-sets}) and \cref{sec:supp-interventions} \\
Image sets and tests of all experiments & \cref{tab:sets,tab:images,tab:tests} \\
Fig.~3a, b: attention to the object of each box & \cref{tab:attention-matrix}, and \cref{fig:attention-boxes} for examples \\
Fig.~3c to e: localization heads & \cref{tab:ablation,tab:tests-ablation,tab:box-knockout,tab:value-patching,tab:steering} \\
Fig.~4a, b: attention to objects and to generated boxes & \cref{tab:where,tab:box-text} \\
Fig.~4c: attention logits of the localization heads & \cref{tab:regions} \\
Fig.~4d: positions at which a box is read & \cref{tab:positions} \\
Fig.~5a: history heads & \cref{tab:positions,tab:history-patch}, and \cref{fig:rewrite} for examples \\
Fig.~5b: number of heads & \cref{tab:topk} \\
Fig.~5c and Sec.~5.5: knockout, restoration, injection & \cref{tab:chain,tab:f-behaviour,tab:injection,tab:f-path-shares,tab:f-layers} \\
Sec.~5.4: region of the drop & \cref{tab:rewrite} \\
Fig.~6: scores of all heads & \cref{fig:head-maps,fig:score-sorted} \\
Fig.~7a, b: where the history resides & \cref{tab:kv,tab:older} \\
Fig.~7c, d: what the history represents & \cref{tab:flip,tab:g-mirror,tab:g-mirror-overlap,tab:rebuild} \\
Sec.~6.3: coordinates are not compared as numbers & \cref{tab:shift,fig:shift} \\
Tab.~1 and Sec.~7: intervention & \cref{sec:supp-intervention} (\cref{tab:k-alpha,tab:k-controls,tab:k-extended,tab:k-diffs}), and \cref{fig:loop-examples} for examples of loops \\
Sec.~8: larger models, role of the base language model, heads shared by the two models & \cref{sec:supp-models} (\cref{tab:positions-other,tab:kv-other}), \cref{sec:supp-iv3} (\cref{tab:iv3-values}), and \cref{sec:supp-heads} \\
Sec.~2: related work & \cref{sec:supp-related} \\
\bottomrule
\end{tabular}
\end{table}

\section{Task and prompt}
\label{sec:supp-task}

This section supplements \mainsec{sec:setup}.
It describes the models, the prompt, an example output, the decoding, and how boxes are matched to objects.

The checkpoints are \texttt{Qwen/\allowbreak{}Qwen3-VL-2B-Instruct} and \texttt{OpenGVLab/\allowbreak{}InternVL3\char95 5-2B}, and those of the models of \cref{sec:supp-models,sec:supp-iv3} are \texttt{Qwen/\allowbreak{}Qwen3-VL-8B-Instruct}, \texttt{OpenGVLab/\allowbreak{}InternVL3\char95 5-8B}, and \texttt{OpenGVLab/\allowbreak{}InternVL3-9B}.
All models run in bfloat16 with eager attention and a batch size of 1.
Qwen3-VL-2B resizes the image to have between 4,096 and 1,048,576 pixels, so its number of image tokens depends on the image.
InternVL3.5-2B splits the image into at most six 448-pixel tiles, using the tile grid whose aspect ratio is closest to that of the image, adds a 448-pixel thumbnail when there are two or more tiles, and turns each tile and the thumbnail into 256 image tokens.

The prompt is the following text, with a COCO category name in place of \texttt{<category>}.
The two models receive the same prompt, and the image comes before the text of the prompt.
InternVL3.5-2B also has a grounding prompt format of its own, and \cref{sec:supp-prompt} reports the results with a prompt in that format.

\begin{Verbatim}[breaklines,breaksymbolleft={},fontsize=\footnotesize,frame=single]
Locate every visible <category> in the image. Return only a JSON array with one object per visible instance. Each object must be {"bbox_2d":[x1,y1,x2,y2],"label":"<category>"}. Use integer coordinates from 0 to 1000, where [0,0] is the top-left and [1000,1000] is the bottom-right. Do not merge multiple instances into one box. Return [] only if no instance is visible.
\end{Verbatim}

\begin{figure}[H]
\centering
\includegraphics[width=0.82\linewidth]{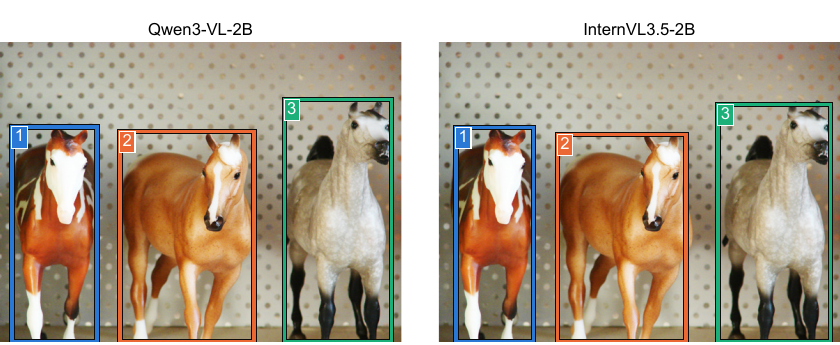}
\caption{An input image with the category horse, and the boxes that the two models output. The numbers give the order in which the boxes were written.}
\label{fig:task-example}
\end{figure}

\Cref{fig:task-example} shows the boxes that the two models output for the same image.
The output is a JSON array with one object per box, and the coordinates are integers from 0 to 1000.
The text of the two outputs is given below the figure.

\noindent Output of Qwen3-VL-2B for \cref{fig:task-example}:
\begin{Verbatim}[fontsize=\footnotesize,frame=single,obeytabs,tabsize=4]
```json
[
	{"bbox_2d": [29, 283, 241, 998], "label": "horse"},
	{"bbox_2d": [298, 298, 632, 998], "label": "horse"},
	{"bbox_2d": [708, 191, 975, 998], "label": "horse"}
]
```
\end{Verbatim}

\noindent Output of InternVL3.5-2B for \cref{fig:task-example}:
\begin{Verbatim}[fontsize=\footnotesize,frame=single]
```json
[
    {
        "bbox_2d": [42, 285, 235, 998],
        "label": "horse"
    },
    {
        "bbox_2d": [295, 307, 615, 998],
        "label": "horse"
    },
    {
        "bbox_2d": [695, 207, 975, 998],
        "label": "horse"
    }
]
```
\end{Verbatim}

Unless stated otherwise, outputs are generated with greedy decoding and without a repetition penalty.
The default generation settings released with Qwen3-VL-2B use sampling instead of greedy decoding, and \cref{sec:supp-intervention} repeats the comparison of \maintab{tab:application} with those settings.
The limit on newly generated tokens is 2,048 for the outputs of \mainsec{sec:task} and \maintab{tab:application}. The experiments that generate under an intervention use shorter limits, which \cref{sec:supp-interventions} and the captions of the tables give.

The output boxes are matched one to one with the ground-truth objects so that the number of pairs with an IoU of at least 0.5 is maximized, which gives the matching $\pi$ of \mainsec{sec:units}.
We say that the model grounds all objects of an image correctly when the output can be parsed as JSON, ends with the end-of-sequence (EOS) token, has as many boxes as there are objects, and every box is matched to an object.
As in \mainsec{sec:units}, the model writes an object again when it later writes another box that overlaps that object with an IoU of at least 0.5.
The same definition applies after a box is deleted or the image is mirrored (Figs.~\ref{M-fig:region}b and \ref{M-fig:region}c, \cref{sec:supp-history}).
\Cref{tab:accuracy} reports the accuracy of \mainsec{sec:task} together with the numbers of images.

\begin{table}[H]
\caption{Accuracy on the 600 evaluation images. The set contains 200 images with two objects of the category, 200 with three, and 200 with four. The four columns on the right count the incorrect images by reason. Wrong count means that the number of boxes differs from the number of objects.}
\label{tab:accuracy}
\centering
\small
\begin{tabular}{@{}lrrrrrrrr@{}}
\toprule
 & \multicolumn{4}{c}{All objects grounded correctly} & \multicolumn{4}{c}{Incorrect} \\
\cmidrule(lr){2-5} \cmidrule(lr){6-9}
Model & all & 2 objects & 3 objects & 4 objects & wrong count & unmatched box & not parsed & invalid box \\
\midrule
Qwen3-VL-2B & 317 (0.53) & 116 & 116 & 85 & 230 & 51 & 2 & 0 \\
InternVL3.5-2B & 195 (0.33) & 77 & 76 & 42 & 270 & 129 & 5 & 1 \\
\bottomrule
\end{tabular}
\end{table}

\section{Data and statistics}
\label{sec:supp-data}

This section describes the image sets and the test procedure used throughout the main paper, and it lists the values of Figs.~\ref{M-fig:premise}, \ref{M-fig:read}a, and \ref{M-fig:read}b.
The values of Figs.~\ref{M-fig:read}c, \ref{M-fig:read}d, \ref{M-fig:heads}, and \ref{M-fig:region} are in Secs.~\ref{sec:supp-positions}, \ref{sec:supp-chain}, and \ref{sec:supp-history}.

The images in the sets of \cref{tab:sets} come from COCO val2014~\cite{lin2014coco}, and the sets were fixed by a hash of the sample identifier before any output was generated.
\Cref{tab:images} lists the images used in each experiment.

\begin{table}[H]
\caption{Image sets of the analyses. The small selection set is used only to select and rank heads, and the two sets with more objects are also used for analysis (\cref{tab:images}).}
\label{tab:sets}
\centering
\small
\begin{tabular}{@{}llrl@{}}
\toprule
Set & Objects of the category & Images & Use \\
\midrule
evaluation & 2, 3, or 4 (200 images each) & 600 & accuracy and analysis \\
small selection set & 2 to 4 & 300 & selection pool \\
five or six objects & 5 or 6 & 200 & selection pool and analysis \\
many objects & 5 to 12 & 600 & selection pool (one half) and analysis \\
\bottomrule
\end{tabular}
\end{table}

\begin{table}[H]
\caption{Images used in each experiment. The two numbers are for Qwen3-VL-2B and InternVL3.5-2B. \emph{Correct} means that the model grounds all objects of the image correctly. The images of Figs.~\ref{M-fig:premise}a, \ref{M-fig:premise}b, \ref{M-fig:read}a, \ref{M-fig:read}b, and \ref{M-fig:region}b include some of the images used to select the heads. These figures show averages over all heads, or quantities that do not depend on the head sets. The last column gives the number of images on which each experiment was run. Some conditions use fewer images, for example those that need a later box with the same number of coordinate tokens as $b_2$ or that count only well-formed outputs, and the $n$ of each table gives the number used.}
\label{tab:images}
\centering
\widetab
\begin{tabular}{@{}p{3.6cm}p{9.6cm}l@{}}
\toprule
Experiment (main paper) & Images & Number \\
\midrule
Sec.~3.1 & evaluation images & 600 / 600 \\
Fig.~3a, b, 4a & images with five or six objects, taken from the set with five or six objects and the set with many objects, in which the first five boxes belong to five different objects & 150 / 79 \\
Fig.~3c & 64 images with two to four objects from COCO val2014, drawn separately from the sets of \cref{tab:sets} & 64 / 64 \\
Fig.~3d & correct evaluation images with at least two boxes, the first 150 in the order of a hash of the identifier & 150 / 150 \\
Fig.~4b & images from the set with many objects and from COCO train2017 with 6 to 20 objects, in which the first seven boxes belong to seven different objects & 150 / 81 \\
Tab.~\ref{tab:box-knockout}, Fig.~3e, 4c, 4d, 5a, 5c, 7a, 7c, 7d & correct evaluation images with at least three boxes, at most the first 150 in the order of a hash of the identifier & 150 / 118 \\
Fig.~5b & correct images from the evaluation images and from the half of the set with many objects that is not in the selection pool & 150 / 150 \\
Sec.~5.5, injection & the images with four boxes among the 150 / 118 images of Fig.~5c & 69 / 42 \\
Tab.~\ref{tab:injection}, more images & correct images with at least three boxes from the evaluation images and from the half of the set with many objects that is not in the selection pool & 283 / 150 \\
Fig.~6 & images on which the heads were selected & 48 and 100 \\
Fig.~7b & correct images with at least three objects from all sets of \cref{tab:sets} (at least four objects for the moved box) & 521 / 255 (357 / 149) \\
Fig.~\ref{fig:shift} & at most 150 pairs of an image and a box, taken from the 210 / 122 pairs of 110 / 80 evaluation images & at most 110 / 80 \\
Tab.~\ref{tab:rewrite} & evaluation images with three or four objects whose output is correct and has a box that can be rewritten without changing the number of tokens & 168 / 107 \\
Tab.~1, Sec.~\ref{sec:supp-intervention} & 1,000 image-category pairs from COCO val2017 and CrowdHuman (\cref{tab:k-data}) & 1,000 pairs on 886 images \\
\bottomrule
\end{tabular}
\end{table}

The head sets were selected on images of the selection pool, 48 images for the localization heads and 100 images for the history heads.
For both models, the evaluation images are disjoint from these images.

In all tests, the unit of analysis is the image.
Intervals are 95\% percentile intervals from a bootstrap over images with 2,000 resamples.
The $p$-values come from a two-sided sign-flip test over images with 200,000 sign assignments, and Holm correction is applied separately for each model.
The experiment of Fig.~\ref{M-fig:premise}c used 10,000 resamples and 100,000 sign assignments, and the experiment of Fig.~\ref{M-fig:read}b used 100,000 sign assignments.
Tests with fewer than 20 images are reported without $p$-values.

\Cref{tab:tests} lists the tests that support the statements of the main paper.
These tests were fixed before the experiments were run.
The tests of \mainfig[c]{fig:premise} are in \cref{tab:tests-ablation}, the values and intervals of \mainfig[b]{fig:region} are in \cref{tab:older} in \cref{sec:supp-history}, and the differences and intervals of \maintab{tab:application} are in \cref{tab:k-diffs} in \cref{sec:supp-intervention}.

\begin{table}[H]
\caption{Tests that support the statements of the main paper. The estimate is the difference between two conditions, and $p$ is the $p$-value after Holm correction. A difference is computed over the images in which both conditions are measured, so it can differ slightly from the difference between the two means when their $n$ differ.}
\label{tab:tests}
\centering
\widetab
\begin{tabular}{@{}>{\hangindent=1em\hangafter=1\relax}p{6.6cm}lrrlrr@{}}
\toprule
 & \multicolumn{3}{c}{Qwen3-VL-2B} & \multicolumn{3}{c}{InternVL3.5-2B} \\
\cmidrule(lr){2-4} \cmidrule(lr){5-7}
Contrast & estimate [95\% CI] & $n$ & $p$ & estimate [95\% CI] & $n$ & $p$ \\
\midrule
\multicolumn{7}{@{}l}{Fig.~4d} \\
\quad written again: inter-box and selection $-$ selection only & +0.61 [+0.52, +0.70] & 124 & $<$0.001 & +0.45 [+0.32, +0.57] & 75 & $<$0.001 \\
\addlinespace[2pt]
\multicolumn{7}{@{}l}{Fig.~5b} \\
\quad effect on the selection score of the top 16 heads & +0.69 [+0.65, +0.73] & 150 & $<$0.001 & +0.48 [+0.43, +0.53] & 150 & $<$0.001 \\
\addlinespace[2pt]
\multicolumn{7}{@{}l}{Fig.~5a} \\
\quad written again: history heads $-$ random heads knocked out & +0.95 [+0.90, +0.98] & 135 & $<$0.001 & +0.56 [+0.47, +0.65] & 117 & $<$0.001 \\
\bottomrule
\end{tabular}
\end{table}

\Crefrange{tab:attention-matrix}{tab:steering} give the values of Figs.~\ref{M-fig:premise}, \ref{M-fig:read}a, and \ref{M-fig:read}b.
\Cref{tab:box-text} also includes the values of the history heads cited in \mainsec{sec:hh}, and \cref{tab:box-knockout} reports the knockout of the localization heads for each box.

\begin{table}[H]
\caption{Values of Figs.~\ref{M-fig:premise}a and \ref{M-fig:premise}b. Attention from the coordinate positions of each of the first five boxes to the object tokens of each object, averaged over all layers and heads. Object $j$ is the object of the $j$-th box.}
\label{tab:attention-matrix}
\centering
\widetab
\begin{tabular}{@{}lrrrrrrrrrr@{}}
\toprule
 & \multicolumn{5}{c}{Qwen3-VL-2B (150 images)} & \multicolumn{5}{c}{InternVL3.5-2B (79 images)} \\
\cmidrule(lr){2-6} \cmidrule(lr){7-11}
Box being written & object 1 & object 2 & object 3 & object 4 & object 5 & object 1 & object 2 & object 3 & object 4 & object 5 \\
\midrule
box 1 & 0.0184 & 0.0032 & 0.0026 & 0.0025 & 0.0028 & 0.0297 & 0.0064 & 0.0038 & 0.0032 & 0.0038 \\
box 2 & 0.0044 & 0.0119 & 0.0028 & 0.0022 & 0.0023 & 0.0087 & 0.0211 & 0.0054 & 0.0037 & 0.0038 \\
box 3 & 0.0033 & 0.0023 & 0.0117 & 0.0030 & 0.0025 & 0.0056 & 0.0053 & 0.0192 & 0.0051 & 0.0041 \\
box 4 & 0.0030 & 0.0017 & 0.0023 & 0.0125 & 0.0032 & 0.0048 & 0.0036 & 0.0049 & 0.0194 & 0.0056 \\
box 5 & 0.0031 & 0.0017 & 0.0018 & 0.0026 & 0.0138 & 0.0047 & 0.0030 & 0.0034 & 0.0045 & 0.0221 \\
\bottomrule
\end{tabular}
\end{table}

\begin{table}[H]
\caption{Values of \mainfig[a]{fig:read}. Attention from the coordinate positions, averaged over all layers and heads.}
\label{tab:where}
\centering
\small
\begin{tabular}{@{}lrr@{}}
\toprule
Target of the attention & Qwen3-VL-2B & InternVL3.5-2B \\
\midrule
object of the box being written & 0.0125 & 0.0205 \\
one grounded object & 0.0026 & 0.0048 \\
one pending object & 0.0027 & 0.0046 \\
box text tokens of one generated box & 0.0410 & 0.0577 \\
\midrule
Images & 150 & 79 \\
\bottomrule
\end{tabular}

\end{table}

\begin{table}[H]
\caption{Attention to the box text tokens of the generated boxes before the seventh box (150 and 81 images). Figure~\ref{M-fig:read}b shows the rows for all heads at the coordinate positions, and \mainsec{sec:hh} cites the rows for the history heads and random heads. These images include some of the images used to select the heads. Averaged over the positions before boxes 2 to 7, the history heads attend more to the oldest box from the inter-box positions and the selection position than the random heads do (the difference is 0.037 and 0.037, with $p<0.001$ in both).}
\label{tab:box-text}
\centering
\widetab
\begin{tabular}{@{}llllll@{}}
\toprule
 & & \multicolumn{2}{c}{Qwen3-VL-2B} & \multicolumn{2}{c}{InternVL3.5-2B} \\
\cmidrule(lr){3-4} \cmidrule(lr){5-6}
Positions & Heads & total & share of each box, oldest first & total & share of each box, oldest first \\
\midrule
inter-box and selection & history heads & 0.461 & 0.146 0.111 0.101 0.118 0.157 0.367 & 0.414 & 0.145 0.090 0.077 0.086 0.148 0.453 \\
inter-box and selection & random heads (mean) & 0.279 & 0.144 0.102 0.102 0.118 0.162 0.373 & 0.230 & 0.235 0.112 0.079 0.087 0.133 0.354 \\
inter-box and selection & all heads & 0.270 & 0.142 0.100 0.096 0.110 0.158 0.393 & 0.259 & 0.186 0.114 0.094 0.103 0.146 0.358 \\
coordinate & history heads & 0.181 & 0.136 0.105 0.094 0.124 0.170 0.371 & 0.239 & 0.113 0.089 0.089 0.105 0.175 0.429 \\
coordinate & random heads (mean) & 0.167 & 0.130 0.111 0.106 0.132 0.173 0.349 & 0.167 & 0.169 0.104 0.097 0.109 0.168 0.354 \\
coordinate & all heads & 0.144 & 0.127 0.106 0.106 0.125 0.170 0.365 & 0.186 & 0.147 0.113 0.109 0.126 0.169 0.336 \\
\bottomrule
\end{tabular}
\end{table}

\begin{table}[H]
\caption{Values of \mainfig[c]{fig:premise}. Localization score (\%) when a head set is ablated. The row \emph{random six} uses heads chosen to match the number of heads per layer of the set it is compared with. The score is set to 0 for outputs that cannot be parsed and for outputs that reach the limit of 1,024 tokens. The column \emph{valid} is the fraction of outputs that can be parsed and end normally. For draw 2 of Qwen3-VL-2B, the score is low because the valid fraction is 0.44. Because outputs that are not valid score 0, the mean score over the valid outputs alone is the score divided by the valid fraction. This mean is about 4 for the six localization heads in both models and about 46 for draw 2 of Qwen3-VL-2B. For InternVL3.5-2B, the six heads selected on single-target images are the six localization heads, so the rows of the two sets coincide.}
\label{tab:ablation}
\centering
\widetab
\begin{tabular}{@{}llrrlrr@{}}
\toprule
 & \multicolumn{3}{c}{Qwen3-VL-2B} & \multicolumn{3}{c}{InternVL3.5-2B} \\
\cmidrule(lr){2-4} \cmidrule(lr){5-7}
Condition & score (\%) [95\% CI] & valid & $n$ & score (\%) [95\% CI] & valid & $n$ \\
\midrule
no intervention & 60.1 [52.8, 67.4] & 1.00 & 64 & 39.5 [32.5, 46.6] & 1.00 & 64 \\
six localization heads ablated & 2.9 [0.9, 5.2] & 0.69 & 64 & 4.0 [1.8, 6.7] & 0.95 & 64 \\
six heads selected on single-target images, ablated & 0.4 [0.0, 1.1] & 0.67 & 64 & 4.0 [1.8, 6.7] & 0.95 & 64 \\
\midrule
random six (layers of the localization heads), draw 1 & 56.4 [48.7, 64.0] & 1.00 & 64 & 30.7 [23.8, 38.2] & 0.97 & 64 \\
random six (layers of the localization heads), draw 2 & 20.2 [12.6, 28.6] & 0.44 & 64 & 37.9 [31.2, 44.7] & 1.00 & 64 \\
random six (layers of the localization heads), draw 3 & 56.9 [49.0, 64.5] & 0.98 & 64 & 35.4 [28.8, 42.1] & 1.00 & 64 \\
random six (layers of the localization heads), mean & 44.5 [38.0, 51.1] & 0.81 & 64 & 34.7 [28.3, 41.3] & 0.99 & 64 \\
\midrule
random six (layers of the single-target six), draw 1 & 58.2 [50.3, 65.8] & 1.00 & 64 & 30.7 [23.8, 38.2] & 0.97 & 64 \\
random six (layers of the single-target six), draw 2 & 58.2 [51.0, 65.4] & 0.98 & 64 & 37.9 [31.2, 44.7] & 1.00 & 64 \\
random six (layers of the single-target six), draw 3 & 58.5 [50.5, 66.2] & 0.95 & 64 & 35.4 [28.8, 42.1] & 1.00 & 64 \\
random six (layers of the single-target six), mean & 58.3 [50.6, 65.6] & 0.98 & 64 & 34.7 [28.3, 41.3] & 0.99 & 64 \\
\bottomrule
\end{tabular}
\end{table}

\begin{table}[H]
\caption{Tests for \mainfig[c]{fig:premise}. The row \emph{random six} is the mean over three sets.}
\label{tab:tests-ablation}
\centering
\widetab
\begin{tabular}{@{}llrrlrr@{}}
\toprule
 & \multicolumn{3}{c}{Qwen3-VL-2B} & \multicolumn{3}{c}{InternVL3.5-2B} \\
\cmidrule(lr){2-4} \cmidrule(lr){5-7}
Contrast (Localization score, \%) & estimate [95\% CI] & $n$ & $p$ & estimate [95\% CI] & $n$ & $p$ \\
\midrule
random six ablated $-$ six localization heads ablated & +41.6 [+35.3, +47.9] & 64 & $<$0.001 & +30.7 [+24.7, +36.9] & 64 & $<$0.001 \\
random six ablated $-$ six single-target heads ablated & +57.9 [+50.5, +65.1] & 64 & $<$0.001 & +30.7 [+24.7, +36.9] & 64 & $<$0.001 \\
\bottomrule
\end{tabular}
\end{table}

\begin{table}[H]
\caption{Per-box knockout. Increase in the negative log-likelihood of the coordinates when the attention from the given heads to the object tokens of the box's object is knocked out while the $k$-th box is written. With the localization heads, the increase is above 0 for each of the first, second, and third boxes.}
\label{tab:box-knockout}
\centering
\small
\begin{tabular}{@{}llrlr@{}}
\toprule
 & \multicolumn{2}{c}{Qwen3-VL-2B} & \multicolumn{2}{c}{InternVL3.5-2B} \\
\cmidrule(lr){2-3} \cmidrule(lr){4-5}
Condition & NLL increase [95\% CI] & $n$ & NLL increase [95\% CI] & $n$ \\
\midrule
box 1, localization heads & 0.51 [0.46, 0.56] & 150 & 0.37 [0.33, 0.40] & 118 \\
box 1, random heads (mean of three draws) & 0.00 [$-$0.00, 0.00] & 150 & 0.01 [0.01, 0.01] & 118 \\
\midrule
box 2, localization heads & 0.41 [0.35, 0.47] & 138 & 0.29 [0.24, 0.33] & 114 \\
box 2, random heads (mean of three draws) & 0.00 [0.00, 0.01] & 138 & 0.01 [0.00, 0.01] & 114 \\
\midrule
box 3, localization heads & 0.37 [0.33, 0.41] & 137 & 0.26 [0.22, 0.29] & 113 \\
box 3, random heads (mean of three draws) & 0.00 [$-$0.00, 0.00] & 137 & 0.01 [0.01, 0.01] & 113 \\
\bottomrule
\end{tabular}
\end{table}

\begin{table}[H]
\caption{Values of \mainfig[d]{fig:premise}. Increase in the IoU between the written box and another object under value patching.}
\label{tab:value-patching}
\centering
\small
\begin{tabular}{@{}llrlr@{}}
\toprule
 & \multicolumn{2}{c}{Qwen3-VL-2B} & \multicolumn{2}{c}{InternVL3.5-2B} \\
\cmidrule(lr){2-3} \cmidrule(lr){4-5}
Condition & value [95\% CI] & $n$ & value [95\% CI] & $n$ \\
\midrule
localization heads & 0.48 [0.41, 0.54] & 141 & 0.47 [0.41, 0.53] & 149 \\
random heads, draw 1 & 0.03 [0.01, 0.06] & 150 & 0.01 [$-$0.00, 0.03] & 150 \\
random heads, draw 2 & 0.08 [0.04, 0.12] & 150 & $-$0.00 [$-$0.00, 0.00] & 150 \\
random heads, draw 3 & 0.01 [$-$0.00, 0.02] & 150 & $-$0.00 [$-$0.00, $-$0.00] & 150 \\
\bottomrule
\end{tabular}
\end{table}

\begin{table}[H]
\caption{Values of \mainfig[e]{fig:premise}. Fraction of images in which the next box moved to the object targeted by attention steering.}
\label{tab:steering}
\centering
\small
\begin{tabular}{@{}llrlr@{}}
\toprule
 & \multicolumn{2}{c}{Qwen3-VL-2B} & \multicolumn{2}{c}{InternVL3.5-2B} \\
\cmidrule(lr){2-3} \cmidrule(lr){4-5}
Condition & moved [95\% CI] & $n$ & moved [95\% CI] & $n$ \\
\midrule
no steering & 0.00 [0.00, 0.00] & 147 & 0.00 [0.00, 0.00] & 118 \\
\midrule
strength 1, localization heads & 0.46 [0.37, 0.54] & 147 & 0.06 [0.02, 0.10] & 118 \\
strength 1, random heads (mean of three draws) & 0.05 [0.03, 0.08] & 147 & 0.00 [0.00, 0.01] & 118 \\
\midrule
strength 2, localization heads & 0.78 [0.71, 0.84] & 147 & 0.16 [0.09, 0.23] & 118 \\
strength 2, random heads (mean of three draws) & 0.10 [0.06, 0.13] & 147 & 0.00 [0.00, 0.01] & 118 \\
\midrule
strength 4, localization heads & 0.96 [0.93, 0.99] & 147 & 0.43 [0.35, 0.52] & 118 \\
strength 4, random heads (mean of three draws) & 0.18 [0.14, 0.23] & 147 & 0.01 [0.00, 0.03] & 118 \\
\midrule
strength 8, localization heads & 0.94 [0.90, 0.97] & 147 & 0.92 [0.86, 0.96] & 118 \\
strength 8, random heads (mean of three draws) & 0.22 [0.18, 0.27] & 147 & 0.03 [0.01, 0.05] & 118 \\
\bottomrule
\end{tabular}
\end{table}

\section{Head sets}
\label{sec:supp-heads}

This section supplements Secs.~\ref{M-sec:interventions}, \ref{M-sec:premise}, and \ref{M-sec:history}.
It lists the two head sets and describes how the numbers of heads were fixed, how stable the selection is, and how the random heads were drawn.

\Cref{tab:head-sets} lists the two head sets, and \cref{fig:head-maps} shows the two scores of all 448 heads.
The scores of all 448 heads were computed on 48 images for the localization heads, and on 100 images with up to four selection positions per image for the history heads.
No head belongs to both sets.

\begin{figure}[H]
\centering
\includegraphics[width=\linewidth]{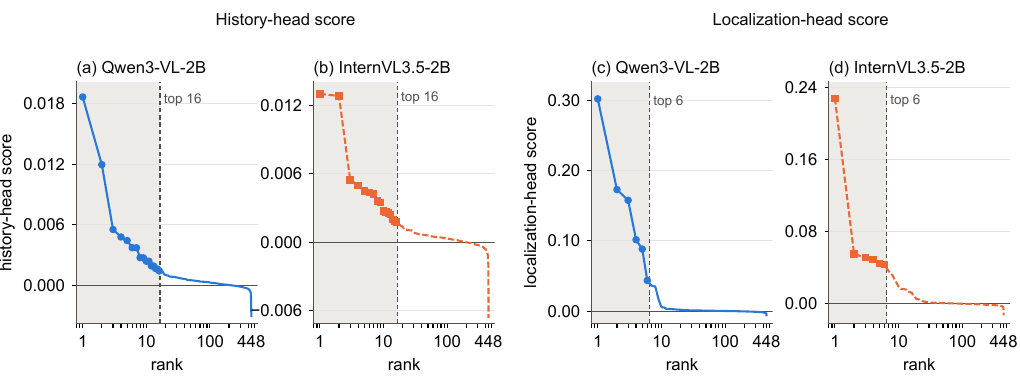}
\caption{Scores of all 448 heads in decreasing order. Panels (a) and (b) show the history-head score, and panels (c) and (d) show the localization-head score. The horizontal axis is the rank on a logarithmic scale. Shading and the dashed line mark the 16 and 6 selected heads.}
\label{fig:score-sorted}
\end{figure}

\begin{figure}[H]
\centering
\includegraphics[width=\linewidth]{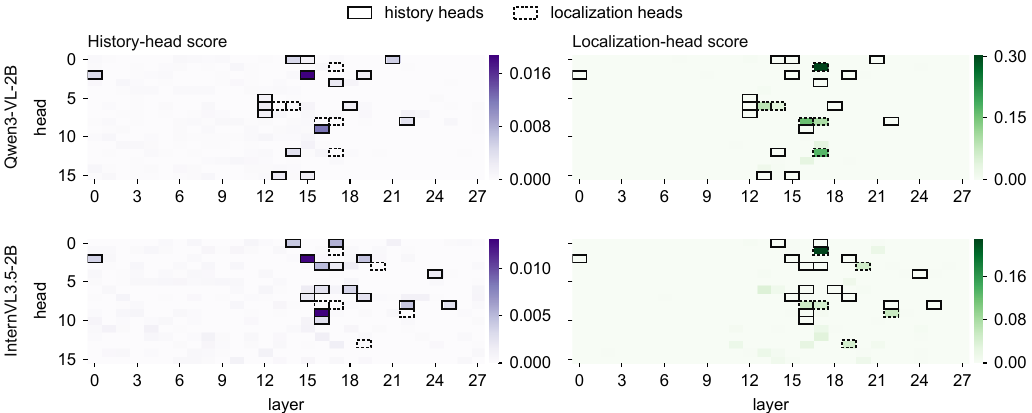}
\caption{History-head score and localization-head score of all 448 heads (28 layers $\times$ 16 heads). The left panels show the history-head score, and the right panels show the localization-head score. The top row is Qwen3-VL-2B, and the bottom row is InternVL3.5-2B. Solid boxes mark the 16 history heads, and dashed boxes mark the six localization heads. This is an enlarged version of \mainfig{fig:maps} that marks the selected heads. The Spearman rank correlation between the two scores over all 448 heads is $-0.10$ for Qwen3-VL-2B and $-0.11$ for InternVL3.5-2B.}
\label{fig:head-maps}
\end{figure}

\paragraph{Number of heads.}
We fixed the number of history heads at 16 before ranking the heads. The hypothesis, stated in advance, was that at most 16 heads carry at least half of the effect of reading the generated boxes, and the top 16 heads of the ranking meet it in both models (\cref{tab:topk} in \cref{sec:supp-chain}).
\Cref{fig:score-sorted} shows the scores of all 448 heads in decreasing order. The history-head score falls smoothly around rank 16, and the scores at ranks 16 and 17 are nearly equal (0.0014 and 0.0014, and 0.0018 and 0.0017), so the number 16 does not mark a gap in the scores.
Values for other numbers of heads are in \cref{tab:topk} for the knockout (1 to 256 heads) and in \cref{sec:supp-intervention} for the method (4 to 64 heads).
The number of localization heads, six, was also fixed before the experiments of the main paper and was not tuned. In Qwen3-VL-2B, the score drops from 0.088 at rank five to 0.043 at rank six, and in InternVL3.5-2B, the scores at ranks 2 to 8 decrease gradually with no gap at rank six.

\paragraph{Scores of single heads and the joint effect.}
The scores of the 16 history heads sum to 0.072 and 0.072, about one tenth and one seventh of the effect of knocking out the 16 heads together (\cref{tab:topk}), so the effects of the heads are not additive.
This is consistent with redundancy among the heads that read the same box, and compensation after ablation has been reported for the attention layers of language models~\cite{mcgrath2023hydraeffect}. The scores of single heads are therefore small, and the lower part of the ranking changes with the choice of images.
When the 100 images used to select the heads are resampled with replacement and the heads are re-ranked (2,000 times), on average 13.6 of the resampled top 16 heads are among the 16 heads of the main paper in each model (95\% range 11 to 15).
When the 100 images are split at random into two halves and the heads are selected on each half, the two top-16 sets share 11.1 and 11.3 heads on average (95\% range 9 to 13). The number expected by chance is 0.57.
The results of the main paper concern the 16 heads as a set and not each head individually. \Cref{sec:supp-prompt} reselects the heads of InternVL3.5-2B with another prompt, and \cref{sec:supp-intervention} reports the values when the method uses the 16 heads ranked 17 to 32 instead.

\begin{table}[H]
\caption{The two head sets of the two models, in descending order of score. A head in bold is in the same set, at the same layer and head index, in the other model.}
\label{tab:head-sets}
\centering
\small
\begin{tabular}{@{}llp{11.3cm}@{}}
\toprule
Model & Head set & Heads (layer, head), in the order of the score \\
\midrule
Qwen3-VL-2B & history heads (16) & \textbf{(15,\,2)}, \textbf{(16,\,9)}, (21,\,0), \textbf{(14,\,0)}, \textbf{(0,\,2)}, (14,\,12), \textbf{(22,\,8)}, \textbf{(17,\,3)}, (13,\,15), (12,\,6), (15,\,15), \textbf{(19,\,2)}, \textbf{(18,\,6)}, (15,\,0), (12,\,7), (12,\,5) \\
 & localization heads (6) & \textbf{(17,\,1)}, (17,\,12), \textbf{(16,\,8)}, \textbf{(17,\,8)}, (13,\,6), (14,\,6) \\
\midrule
InternVL3.5-2B & history heads (16) & \textbf{(16,\,9)}, \textbf{(15,\,2)}, (17,\,0), (16,\,3), \textbf{(19,\,2)}, \textbf{(22,\,8)}, \textbf{(14,\,0)}, \textbf{(0,\,2)}, \textbf{(18,\,6)}, (16,\,10), (25,\,8), (16,\,6), (19,\,7), (15,\,7), \textbf{(17,\,3)}, (24,\,4) \\
 & localization heads (6) & \textbf{(17,\,1)}, (22,\,9), \textbf{(16,\,8)}, (20,\,3), (19,\,13), \textbf{(17,\,8)} \\
\bottomrule
\end{tabular}
\end{table}

When we measured the localization-head score on images that contain only one object of the category and reselected six heads, five of them for Qwen3-VL-2B and all six for InternVL3.5-2B were localization heads.

\paragraph{Random heads.}
Every set of random heads is drawn without replacement so that it has the same number of heads per layer as the head set it is compared with, and it contains no localization head.
For InternVL3.5-2B, three sets of six heads were drawn once from the heads that are neither localization heads nor history heads, and the same sets are used in all experiments.
For Qwen3-VL-2B, each experiment drew its own sets.
The sets of 16 heads exclude both the history heads and the localization heads.
For the method, \cref{sec:supp-intervention} reports the values for ten sets drawn from the heads outside the top 64 by history-head score and the top 32 by localization-head score.

\paragraph{Heads common to the two models.}
Eight of the 16 history heads and three of the six localization heads have the same layer and head index in the two VLMs (bold in \cref{tab:head-sets}).
For heads chosen at random, the expected numbers of matching heads are 0.6 and 0.1, respectively.
The training of both VLMs updates the weights of the language model~\cite{bai2025qwen3vl,wang2025internvl35}.
The two models of the main paper are thus two VLMs that were trained separately, each starting from a language model of the same configuration. \Cref{sec:supp-iv3} reports the results for a model whose language model belongs to another family.

\section{Implementation of the interventions}
\label{sec:supp-interventions}

This section supplements Secs.~\ref{M-sec:interventions}, \ref{M-sec:premise}, \ref{M-sec:history}, \ref{M-sec:content}, and \ref{M-sec:application}.
It states the interventions of the main paper as equations and specifies the token positions and the scores used to select the heads.
Symbols that are not introduced here are those of \mainsec{sec:setup}.

\paragraph{Heads.}
Each layer of the language model has 16 query heads and eight key-value heads (grouped-query attention), and query heads $2g$ and $2g+1$ share the keys and values of key-value head $g$.
A head in the main paper and in this document is a query head, and $(\ell,h)$ denotes head $h$ of layer $\ell$.
We add these indices to the notation of \mainsec{sec:task}. Head $(\ell,h)$ has the queries $\mathbf{q}^{\ell,h}_{i}$, the attention logits $e^{\ell,h}_{i\to j}$, and the attention $a^{\ell,h}_{i\to j}$. It reads the keys $\mathbf{k}^{\ell,g}_{j}$ and the values $\mathbf{v}^{\ell,g}_{j}$ of key-value head $g=\lfloor h/2\rfloor$, and its output is
\begin{equation}\label{eq:head}
\mathbf{u}^{\ell,h}_{i}=\sum_{j\le i}a^{\ell,h}_{i\to j}\,\mathbf{v}^{\ell,\lfloor h/2\rfloor}_{j}.
\end{equation}
An intervention on the attention of a head rewrites $a^{\ell,h}_{i\to j}$ and recomputes $\mathbf{u}^{\ell,h}_{i}$ for that query head only, so the query head that shares its keys and values is not affected.
Below, $\mathcal{H}$ is the set of heads on which an intervention acts, $\mathcal{I}$ is the set of token positions at which it acts, and $\mathcal{J}$ is the set of token positions whose keys and values it concerns. A tilde marks a quantity under an intervention.

\paragraph{Teacher forcing and free generation.}
After an intervention, the model is run in one of two ways.
With teacher forcing, a given token sequence is fed to the model and we read the probabilities of its tokens, as for the selection score (Eq.~\ref{M-eq:selection}).
In free generation, the model continues a given prefix $y_{<t_0}$ by greedy decoding with the intervention in place,
\begin{equation}\label{eq:free}
y_t=\arg\max_{w\in\mathcal{W}}\tilde{p}_\theta(w\mid I,c,y_{<t}),\quad t\ge t_0,
\end{equation}
until it writes the EOS token or reaches the token limit. Here $\tilde{p}_\theta$ is the distribution of the model under the intervention.
All rates at which an object is written again or is never written are measured in free generation.

\paragraph{Token positions and token sets.}
The token positions of \mainfig{fig:positions} are determined from the generated tokens.
In Qwen3-VL-2B, the tokens from the one that closes a box to the first coordinate of the next box form the following sequence.

\begin{Verbatim}[fontsize=\footnotesize,frame=single,commandchars=\\\{\}]
"\},\textbackslash{}n | \textbackslash{}t | \{" | bbox | _ | 2 | d | ": |  [ | 6 | 2 | 0 | ,
\end{Verbatim}

The position that reads the ninth token and outputs the first coordinate digit is the selection position, and the seven positions that read the second to the eighth token are the inter-box positions. The position that reads the token that closes the box belongs to neither.
InternVL3.5-2B writes a box on one line or on several lines (\cref{fig:task-example}), which gives the following two sequences with 8 and 10 inter-box and selection positions.

\begin{Verbatim}[fontsize=\footnotesize,frame=single,commandchars=\\\{\}]
"\},\textbackslash{}n | <3 spaces> | \{" | bbox | _ | 2 | d | ": |  [ | 3
 \},\textbackslash{}n | <3 spaces> | \{\textbackslash{}n | <7 spaces> | " | bbox | _ | 2 | d | ": |  [ | 3
\end{Verbatim}

The box text tokens of a box are all tokens of its JSON object, from the token that opens the object to the token that closes it.
A delimiter token is the token between the JSON objects of two consecutive boxes, which is the second token of the sequences above.
The object tokens of an object are the image tokens that overlap its ground-truth box, excluding the tokens that overlap the boxes of two or more objects. For InternVL3.5-2B, they include the tokens of the tiles and of the thumbnail.
Attention steering uses a different set, the image tokens that overlap the segmentation mask of the object.

\paragraph{Attention knockout and head ablation.}
Attention knockout removes the attention of the heads in $\mathcal{H}$ from the positions in $\mathcal{I}$ to the positions in $\mathcal{J}$ and renormalizes the rest. For $(\ell,h)\in\mathcal{H}$ and $i\in\mathcal{I}$,
\begin{equation}\label{eq:knockout}
\tilde{a}^{\ell,h}_{i\to j}=
\begin{cases}
0, & j\in\mathcal{J},\\
a^{\ell,h}_{i\to j}\Big/\sum_{j'\notin\mathcal{J}}a^{\ell,h}_{i\to j'}, & j\notin\mathcal{J},
\end{cases}
\end{equation}
which is the same as setting the attention logits $e^{\ell,h}_{i\to j}$ of $j\in\mathcal{J}$ to negative infinity.
Head ablation (\mainfig[c]{fig:premise}) sets $\tilde{\mathbf{u}}^{\ell,h}_{i}=\mathbf{0}$ for $(\ell,h)\in\mathcal{H}$ at every token position $i$, including the positions of the prompt and the image.

\paragraph{Key-value patching and attention restoration.}
Key-value patching uses a second run on the same image in which the box of $o_B$ is written in place of $b_2$. With $\mathbf{k}'$ and $\mathbf{v}'$ denoting the keys and values of that run, it sets, for every layer $\ell$, every key-value head $g$, and every $j\in\mathcal{J}$,
\begin{equation}\label{eq:kv}
\tilde{\mathbf{k}}^{\ell,g}_{j}=\mathbf{k}'^{\,\ell,g}_{j},\quad\tilde{\mathbf{v}}^{\ell,g}_{j}=\mathbf{v}'^{\,\ell,g}_{j}.
\end{equation}
When only the heads in $\mathcal{H}$ should read the patched keys and values (\mainfig[a]{fig:heads}, bottom), the keys and values are copied for each query head and only the copies of the heads in $\mathcal{H}$ are replaced.
The second run is obtained by feeding the model the original output with the coordinate tokens of $b_2$ replaced by those of the box of $o_B$, where $o_B$ is the object of the first later box that has as many coordinate tokens as $b_2$.
The rest of the output is then written in free generation from the first token of the third box.
For the unrelated-image condition of \mainfig[a]{fig:region}, the second run processes another image of the same size, and $\mathcal{J}$ is the box text tokens of $b_2$.
Attention restoration starts from a run in which the history heads are knocked out (Eq.~\ref{eq:knockout}) and puts back the attention of the run without intervention for the heads in a set $\mathcal{R}$ at the selection position $i_{\mathrm{sel}}$ only. For $(\ell,h)\in\mathcal{R}$ and every $j$,
\begin{equation}\label{eq:restore}
\tilde{a}^{\ell,h}_{i_{\mathrm{sel}}\to j}=a^{\ell,h}_{i_{\mathrm{sel}}\to j}.
\end{equation}

\paragraph{Value patching and attention steering.}
Value patching (\mainfig[d]{fig:premise}) acts while the second box is written, from its first coordinate until it closes. Let $\mathcal{J}_2$ be the object tokens of the object of the second box, and let $\sigma(j)$ be the object token at the corresponding position in another object. For $j\in\mathcal{J}_2$, the heads in $\mathcal{H}$ read
\begin{equation}\label{eq:value}
\tilde{\mathbf{v}}^{\ell,\lfloor h/2\rfloor}_{j}=\mathbf{v}^{\ell,\lfloor h/2\rfloor}_{\sigma(j)}
\end{equation}
with their attention unchanged. The other object is that of the third box, or that of the first box when the output has only two.
Attention steering (\mainfig[e]{fig:premise}) acts from the point where the first box closes until the second box closes. Let $\mathcal{T}$ be the image tokens that overlap the segmentation mask of the object that the model would write third. The heads in $\mathcal{H}$ use
\begin{equation}\label{eq:steer}
\tilde{a}^{\ell,h}_{i\to j}=\frac{a^{\ell,h}_{i\to j}\exp(\beta\,\mathbf{1}[j\in\mathcal{T}])}{\sum_{j'\le i}a^{\ell,h}_{i\to j'}\exp(\beta\,\mathbf{1}[j'\in\mathcal{T}])},
\end{equation}
which adds $\beta$ to the attention logits of $j\in\mathcal{T}$. The strength $\beta$ is 1, 2, 4, or 8.

\paragraph{Injection into the queries.}
Let $\mathbf{r}^{\ell,h}_{i}$ be the output of history head $(\ell,h)$ at position $i$ in the form in which it is added to the residual stream, and let $\bar{\mathbf{r}}^{\ell,h}_{i}$ be this output when the attention of the head to the box text tokens of the generated boxes is knocked out. The component that the head reads from the generated boxes is
\begin{equation}\label{eq:component}
\mathbf{c}^{\ell,h}_{i}=\mathbf{r}^{\ell,h}_{i}-\bar{\mathbf{r}}^{\ell,h}_{i}.
\end{equation}
Let $X$ be the object that the model writes next at a selection position $i_1$, and let $i_2$ be the following selection position of the same output, where the box of $X$ has been written. For a localization head in layer $\ell$, with $\mathcal{H}$ denoting the set of history heads, we form
\begin{equation}\label{eq:delta}
\boldsymbol{\delta}^{\ell}=\sum_{(\ell',h')\in\mathcal{H},\ \ell'<\ell}\left(\mathbf{c}^{\ell',h'}_{i_2}-\mathbf{c}^{\ell',h'}_{i_1}\right),
\end{equation}
add it to the input of layer $\ell$ at position $i_1$, and recompute only the queries $\mathbf{q}^{\ell,h}_{i_1}$ of the localization heads from that input.
The sum runs over the history heads in layers below $\ell$, and the keys, the values, and the rest of the layer are unchanged.

\paragraph{Rebuilding the history, erasing an object, and mirroring.}
To rebuild the history (\mainsec{sec:context}), the same text is processed with a different image and Eq.~\ref{eq:kv} is applied with the keys and values of that run, where $\mathcal{J}$ is the box text tokens of $b_2$.
An object is erased by replacing its object tokens, among the image tokens that enter the language model, with background tokens of the same image. The background token for a given token is the nearest image token that overlaps no segmentation mask. The replacement also covers the visual features that Qwen3-VL-2B adds in the first layers of the language model and the thumbnail tokens of InternVL3.5-2B.
The blurred image is the image after a Gaussian blur with a radius of 5\% of its longer side and conversion to grayscale.
In the mirroring experiment (\mainsec{sec:regions}), the prompt is processed with the horizontally mirrored image, the first two boxes are fed to the model with their coordinates either unchanged or mirrored, and the rest of the output is written in free generation.

\paragraph{Scores used to select the heads.}
The history-head score is measured on 100 images at up to four selection positions per image (295 and 253 in total). For a head $(\ell,h)$, Eq.~\ref{eq:knockout} is applied with $\mathcal{H}=\{(\ell,h)\}$, with the inter-box positions and the selection position as $\mathcal{I}$, and with the box text tokens of all generated boxes as $\mathcal{J}$. With $\tilde{S}^{\ell,h}$ denoting the selection score (Eq.~\ref{M-eq:selection}) under this knockout and $\mathcal{G}_k$ the set of grounded objects at a selection position that follows $k$ boxes, the score of the head is the mean over the selection positions of
\begin{equation}\label{eq:hist-score}
\sum_{o\in\mathcal{G}_k}\left(\tilde{S}^{\ell,h}(o)-S(o)\right).
\end{equation}
The localization-head score is measured on 48 images. For one head, the attention from the coordinate positions of the second and third boxes to the object tokens of the box's object is knocked out, and the score is the increase in the negative log-likelihood of the coordinate tokens of these boxes, averaged over the boxes and the images.

\paragraph{Well-formed outputs.}
In the free-generation experiments with a knockout, the token limit is the length of the output without intervention plus the length of two boxes.
An output is well formed when all of it can be read as a list of boxes with valid coordinates. Outputs that reach the token limit and outputs that end in text that cannot be read as a list of boxes are not well formed.
The rates of \mainfig[d]{fig:read}, \mainfig[a]{fig:heads} (top), and \mainfig[d]{fig:region} are counted among well-formed outputs, and those of \mainfig[a]{fig:heads} (bottom), \mainfig[a]{fig:region}, and \mainfig[c]{fig:region} are counted over all outputs.
\Cref{tab:positions} in \cref{sec:supp-positions} also reports the first two over all outputs.

Before each experiment, we confirmed that an intervention that should change nothing leaves the output unchanged (\cref{tab:noop}).

\begin{table}[H]
\caption{Checks with interventions that should change nothing. The two numbers are for Qwen3-VL-2B and InternVL3.5-2B.}
\label{tab:noop}
\centering
\widetab
\begin{tabular}{@{}lp{7.6cm}p{5.6cm}@{}}
\toprule
Experiment (main paper) & Check & Result \\
\midrule
Selection of localization heads & knockout with strength zero & error below $5\times10^{-4}$ \\
Ranking of history heads & knockout with strength zero & difference 0.0 in all records \\
Fig.~3c & empty set of heads and a hook that does nothing & same tokens in 16 and 16 images \\
Fig.~3d & values patched with themselves & same output in 10 and 10 images \\
Fig.~3e & steering with strength zero & same tokens in 147 and 118 images \\
Tab.~\ref{tab:box-knockout} & knockout with strength zero & coordinate likelihood reproduced with error 0.0 \\
Fig.~4c & knockout with strength zero & passed in 10 and 10 images \\
Fig.~4d & knockout of an empty set of tokens & same output in 10 and 10 images \\
Fig.~5a & patching with strength zero & error 0 in the log probabilities \\
Fig.~5c & attention restored in the run without intervention & largest difference 0.0 \\
Fig.~7a & keys and values patched with themselves & same output in all 4 and 5 images tested \\
Fig.~7b & text left unchanged & all objects are written (recall 1.000) \\
Fig.~7d & history rebuilt with the same image & $o_A$ written again in 0 of 138 and 114 images \\
Sec.~7 & $\alpha=0$ & same tokens in 10 pairs tested \\
\bottomrule
\end{tabular}
\end{table}

\section{Positions at which the history is read}
\label{sec:supp-positions}

\Cref{tab:positions} gives the values of \mainfig[d]{fig:read} and of \mainfig[a]{fig:heads} (top), which Secs.~\ref{M-sec:read} and \ref{M-sec:hh} discuss. Each rate is counted among well-formed outputs, as in the main paper, and over all outputs (\cref{sec:supp-interventions}).

\paragraph{Conditions.}
Every condition knocks out the attention to the box text tokens of $b_2$ during free generation after $b_2$, and no condition applies the knockout at positions that read tokens inside $b_2$.
The inter-box condition and the coordinate condition both include the selection position.
The all-later-positions condition also covers about 20 positions per image that belong to none of the three types. These positions read the bracket that closes the coordinates, the label tokens of later boxes, and the token that closes the list.
The \emph{positions} column of \cref{tab:positions} is the mean number of positions knocked out per image. It is counted in the continuation that each condition generates, so the values of the conditions do not add up to that of all later positions.

\paragraph{Rates over all outputs.}
Over all outputs, the same definition (\cref{sec:supp-task}) is applied to every box whose four coordinates are complete, so the two columns differ only in the outputs that are counted. An output with no such box after $b_2$ counts as not writing the object again.
These rates differ from the rates among well-formed outputs by at most 0.04, except for the inter-box condition of InternVL3.5-2B, where the rate goes from 0.56 to 0.47.
For Qwen3-VL-2B, most outputs that are not well formed reached the token limit. For InternVL3.5-2B, most of them ended in text that cannot be read as a list of boxes.
\Cref{tab:positions-other} in \cref{sec:supp-models} and \cref{tab:iv3-positions} in \cref{sec:supp-iv3} give the corresponding results for the other models.

\begin{table}[H]
\caption{Values of \mainfig[d]{fig:read} (all heads) and of \mainfig[a]{fig:heads}, top (16 heads). Fraction of images in which the object of the second box was written again when the attention from the given heads to the box text tokens of that box was knocked out at the given token positions. The fraction is counted among well-formed outputs, as in the main paper, and over all outputs with the same definition. \emph{Positions} is the mean number of knocked-out token positions per image. The last two columns give the number of outputs that are not well formed, split into those that reached the token limit and those that ended in text that cannot be read as a list of boxes. For the random heads, the fractions are means over three draws and the two counts are sums over the draws.}
\label{tab:positions}
\centering
\widetab
\begin{tabular}{@{}lrlrlrrr@{}}
\toprule
 & & \multicolumn{2}{c}{Well-formed outputs} & \multicolumn{2}{c}{All outputs} & \multicolumn{2}{c}{Not well formed} \\
\cmidrule(lr){3-4} \cmidrule(lr){5-6} \cmidrule(lr){7-8}
Condition & positions & written again [95\% CI] & $n$ & written again [95\% CI] & $n$ & token limit & other \\
\midrule
\multicolumn{8}{@{}l}{Qwen3-VL-2B} \\
\quad no intervention & -- & 0.00 [0.00, 0.00] & 150 & 0.00 [0.00, 0.00] & 150 & 0 & 0 \\
\quad all heads, all later positions & 81.9 & 0.99 [0.96, 1.00] & 141 & 0.98 [0.95, 1.00] & 150 & 1 & 8 \\
\quad all heads, inter-box and selection positions & 21.0 & 0.65 [0.56, 0.73] & 124 & 0.69 [0.61, 0.76] & 150 & 19 & 7 \\
\quad all heads, coordinate and selection positions & 31.2 & 0.23 [0.16, 0.29] & 150 & 0.23 [0.16, 0.29] & 150 & 0 & 0 \\
\quad all heads, selection position only & 1.56 & 0.04 [0.01, 0.07] & 148 & 0.05 [0.02, 0.09] & 150 & 2 & 0 \\
\bottomrule
\end{tabular}
\end{table}

\section{The chain from history heads to localization heads}
\label{sec:supp-chain}

This section supplements Secs.~\ref{M-sec:read}, \ref{M-sec:hh}, \ref{M-sec:lower}, and \ref{M-sec:chain}.
It gives the values of Figs.~\ref{M-fig:read}c and \ref{M-fig:heads}, the shift of the drop under coordinate rewriting, and the injection into the queries.
It then examines how large the share of the history heads is when it is measured in free generation, by which path their output reaches the localization heads, and what the history heads above the localization heads do.

\paragraph{Values of the figures.}
The values of \mainfig[a]{fig:heads} are in \cref{tab:positions} (\cref{sec:supp-positions}) and \cref{tab:history-patch}, those of \mainfig[b]{fig:heads} in \cref{tab:topk}, and those of \mainfig[c]{fig:heads} in \cref{tab:chain}. \Cref{tab:regions} gives the attention logits behind \mainfig[c]{fig:read}.
In \cref{tab:chain}, the history heads are knocked out at the inter-box positions and the selection position, as in the ranking of the heads, and the last two rows apply the knockout at only one of the two.
The effect of knocking out all heads, which is the denominator of necessity, sufficiency, and the shares of \cref{tab:topk}, is not an upper bound. Knocking out a subset of the heads can raise the selection score more, so these fractions compare conditions and are not parts of a fixed total.

\paragraph{Coordinate rewriting.}
For \cref{tab:rewrite}, which \mainsec{sec:lower} cites, the coordinates of a generated box $b_k$ are rewritten to those of the pending object $o_C$ that the model writes next, without changing the number of tokens.
At the next selection position, the drop is the attention logit of the localization heads when $b_k$ can be read minus that when no head can read $b_k$.
For each version of $b_k$, we take the mean drop over the object tokens of $o_C$ minus the mean drop over the object tokens of the object of $b_k$. The shift is the change in this difference from the original to the rewritten $b_k$.

\paragraph{Share of the history heads in free generation.}
Necessity and sufficiency in \mainsec{sec:chain} are computed from selection scores.
The lower part of \cref{tab:chain} lets the model write the next box freely in the same runs, and \cref{tab:f-behaviour} gives the same fractions computed from the rate at which that box is on the object of $b_2$.
Sufficiency and the fraction canceled by attention restoration are close under the two measures, and so is necessity for Qwen3-VL-2B.
For InternVL3.5-2B, necessity is lower when measured in free generation than when computed from the selection score. The selection score is normalized over the objects of the category, so a higher score changes the next box only when it becomes the largest.
The rates of \mainfig[a]{fig:heads} (top) are higher than those of \cref{tab:chain} because they count the object when it is written anywhere in the rest of the output, with the knockout kept in place.
In InternVL3.5-2B, the 16 history heads alone are sufficient for the suppression under both measures, while other heads read the same box and act in the same direction.

\paragraph{Pending objects.}
When a box cannot be read, the attention logits of the localization heads rise on the object of that box and fall on the pending objects (\cref{tab:regions}).
When only the history heads cannot read it, the rise on the object of the box is close to the rise when no head can read it. The fall on the pending objects is also close for Qwen3-VL-2B ($-2.26$ against $-2.55$) but not for InternVL3.5-2B ($-0.38$ against $-1.67$).
In InternVL3.5-2B, the rise in the logits of the pending objects after a box is read therefore comes mostly from heads other than the history heads. This concerns the choice of which pending object is written next, which \mainsec{sec:discussion} leaves for future work.

\paragraph{Injection into the queries.}
\Cref{tab:injection} reports the injection of Eq.~\ref{eq:delta}, which \mainsec{sec:chain} cites.
Adding the component read from the box of $X$ keeps $X$ from being the next box more often than adding the component read from the box of another object $Y$ or a random direction. This holds on the images of \mainsec{sec:chain} and on a larger set with up to three selection positions per image.

\begin{figure}[H]
\centering
\includegraphics[width=\linewidth]{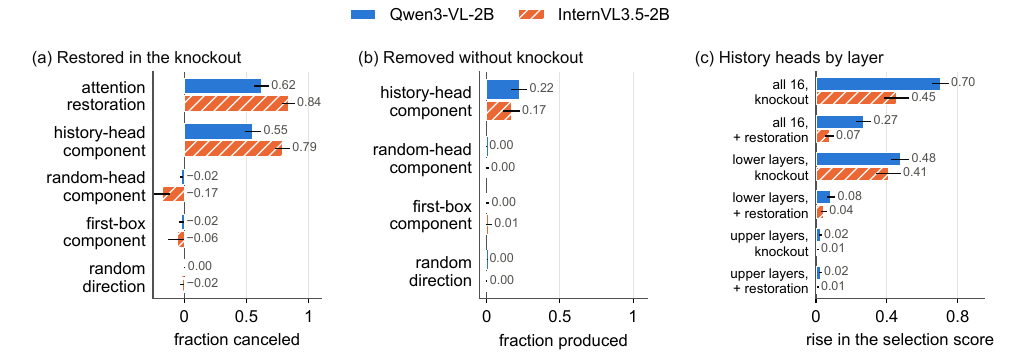}
\caption{The path from the history heads to the localization heads. Horizontal lines are 95\% intervals.}
\label{fig:path}
\end{figure}

\paragraph{The direct path into the queries.}
The component that a history head reads from $b_2$ is its output minus its output when its attention to the box text tokens of $b_2$ is knocked out (Eq.~\ref{eq:component}).
This component enters the input of the localization-head queries directly at the selection position, and only history heads in layers below a localization head contribute to this path.
\Cref{tab:f-path-shares,fig:path} give the effect of this path as a fraction of the rise in the selection score caused by knocking out the history heads.
In the run with the history heads knocked out, restoring only this component in the input of the localization-head queries removes 0.55 and 0.79 of the rise, close to the fraction removed by restoring the attention of the localization heads.
The controls do not remove the rise. A random direction with the same norm and the same inner product with the input leaves the selection score unchanged. The component of random heads and the component read from the first box are still present in the knocked-out run, and adding them again raises the selection score further.
Conversely, subtracting the component from the run without intervention produces 0.22 and 0.17 of the rise.
The path is therefore enough to restore the suppression, but it is not the only path, because most of the suppression remains when it is removed.

\paragraph{History heads above the localization heads.}
The highest layer that contains a localization head is layer 17 in Qwen3-VL-2B and layer 22 in InternVL3.5-2B.
Of the history heads, 11 and 13 lie below this layer, and 5 and 3 lie in it or above (\cref{tab:head-sets} in \cref{sec:supp-heads}). The latter cannot influence the queries of the localization heads.
\Cref{tab:f-layers} gives the values when the two groups are knocked out separately.
The heads in the lower layers carry the effect that passes through the attention of the localization heads. Knocking them out raises the selection score by 0.475 and 0.408, and attention restoration cancels 0.82 and 0.89 of this rise.
The heads in the upper layers add a small rise on their own (0.023 and 0.010, against zero for random heads of the same layers), which attention restoration cannot cancel by construction.
The statements of \mainsec{sec:lower} and \mainsec{sec:chain} therefore hold for the 11 and 13 heads in the lower layers.
The rises of the two groups add up to less than the rise when all 16 heads are knocked out together (0.498 against 0.704 for Qwen3-VL-2B, and 0.418 against 0.453 for InternVL3.5-2B). In Qwen3-VL-2B, the five heads in the upper layers thus matter mainly when the heads in the lower layers are knocked out as well.

\begin{table}[H]
\caption{Values of \mainfig[a]{fig:heads} (key-value patching). Fraction of images in which $o_B$ was never written.}
\label{tab:history-patch}
\centering
\small
\begin{tabular}{@{}llrlr@{}}
\toprule
 & \multicolumn{2}{c}{Qwen3-VL-2B} & \multicolumn{2}{c}{InternVL3.5-2B} \\
\cmidrule(lr){2-3} \cmidrule(lr){4-5}
Condition & value [95\% CI] & $n$ & value [95\% CI] & $n$ \\
\midrule
no intervention & 0.00 [0.00, 0.00] & 80 & 0.00 [0.00, 0.00] & 85 \\
patched keys and values read by the history heads only & 1.00 [1.00, 1.00] & 80 & 0.94 [0.88, 0.99] & 85 \\
patched keys and values read by random heads only, draw 1 & 0.00 [0.00, 0.00] & 80 & 0.00 [0.00, 0.00] & 85 \\
patched keys and values read by random heads only, draw 2 & 0.01 [0.00, 0.04] & 80 & 0.00 [0.00, 0.00] & 85 \\
patched keys and values read by random heads only, draw 3 & 0.00 [0.00, 0.00] & 80 & 0.00 [0.00, 0.00] & 85 \\
patched keys and values read by all heads & 1.00 [1.00, 1.00] & 80 & 0.99 [0.96, 1.00] & 85 \\
\bottomrule
\end{tabular}
\end{table}

\begin{table}[H]
\caption{Values of \mainfig[b]{fig:heads}. The top $k$ heads in the history-head ranking were knocked out at the inter-box positions and the selection position. The column \emph{effect} is the increase in the sum of the selection scores of the grounded objects, and \emph{share} is this increase divided by the effect of knocking out all 448 heads. Knocking out all 448 heads does not give an upper bound on the effect, and the share exceeds 1 for some values of $k$.}
\label{tab:topk}
\centering
\small
\begin{tabular}{@{}llrrlrr@{}}
\toprule
 & \multicolumn{3}{c}{Qwen3-VL-2B} & \multicolumn{3}{c}{InternVL3.5-2B} \\
\cmidrule(lr){2-4} \cmidrule(lr){5-7}
Condition & effect [95\% CI] & share & $n$ & effect [95\% CI] & share & $n$ \\
\midrule
top 1 & 0.014 [0.008, 0.022] & 0.02 & 150 & 0.011 [0.005, 0.018] & 0.01 & 150 \\
top 2 & 0.066 [0.048, 0.085] & 0.09 & 150 & 0.042 [0.028, 0.058] & 0.05 & 150 \\
top 4 & 0.143 [0.117, 0.172] & 0.19 & 150 & 0.067 [0.050, 0.086] & 0.09 & 150 \\
top 8 & 0.313 [0.275, 0.350] & 0.42 & 150 & 0.212 [0.180, 0.245] & 0.28 & 150 \\
top 16 & 0.690 [0.653, 0.727] & 0.92 & 150 & 0.477 [0.427, 0.527] & 0.62 & 150 \\
top 32 & 0.713 [0.679, 0.747] & 0.95 & 150 & 0.587 [0.538, 0.635] & 0.76 & 150 \\
top 64 & 0.778 [0.748, 0.806] & 1.04 & 150 & 0.672 [0.630, 0.713] & 0.87 & 150 \\
top 128 & 0.776 [0.747, 0.802] & 1.03 & 150 & 0.845 [0.816, 0.873] & 1.10 & 150 \\
top 256 & 0.820 [0.793, 0.846] & 1.09 & 150 & 0.830 [0.799, 0.860] & 1.08 & 150 \\
all heads & 0.751 [0.715, 0.786] & 1.00 & 150 & 0.771 [0.734, 0.806] & 1.00 & 150 \\
\midrule
16 random heads, draw 1 & 0.001 [0.000, 0.003] & 0.00 & 150 & $-$0.001 [$-$0.002, 0.000] & $-$0.00 & 150 \\
16 random heads, draw 2 & $-$0.001 [$-$0.003, 0.000] & $-$0.00 & 150 & $-$0.000 [$-$0.003, 0.003] & $-$0.00 & 150 \\
16 random heads, draw 3 & 0.000 [$-$0.001, 0.002] & 0.00 & 150 & 0.000 [$-$0.002, 0.002] & 0.00 & 150 \\
\bottomrule
\end{tabular}
\end{table}

\begin{table}[H]
\caption{Values of \mainfig[c]{fig:heads}. The top part gives the selection score of the object of the second generated box. The bottom part gives the fraction of images in which the next box in free generation was on that object.}
\label{tab:chain}
\centering
\small
\begin{tabular}{@{}llrlr@{}}
\toprule
 & \multicolumn{2}{c}{Qwen3-VL-2B} & \multicolumn{2}{c}{InternVL3.5-2B} \\
\cmidrule(lr){2-3} \cmidrule(lr){4-5}
Condition & value [95\% CI] & $n$ & value [95\% CI] & $n$ \\
\midrule
no intervention & 0.017 [0.010, 0.026] & 150 & 0.028 [0.016, 0.042] & 118 \\
history heads knocked out & 0.721 [0.674, 0.767] & 150 & 0.481 [0.410, 0.554] & 118 \\
\quad + restoration, localization heads & 0.283 [0.238, 0.328] & 150 & 0.101 [0.070, 0.137] & 118 \\
\quad + restoration, random heads, draw 1 & 0.692 [0.644, 0.737] & 150 & 0.465 [0.394, 0.537] & 118 \\
\quad + restoration, random heads, draw 2 & 0.698 [0.646, 0.745] & 150 & 0.477 [0.406, 0.551] & 118 \\
\quad + restoration, random heads, draw 3 & 0.692 [0.644, 0.737] & 150 & 0.512 [0.440, 0.588] & 118 \\
all heads knocked out & 0.748 [0.700, 0.794] & 150 & 0.795 [0.741, 0.848] & 118 \\
only history heads read & 0.019 [0.011, 0.028] & 150 & 0.051 [0.035, 0.068] & 118 \\
history heads knocked out, inter-box positions only & 0.257 [0.215, 0.301] & 150 & 0.043 [0.027, 0.062] & 118 \\
history heads knocked out, selection position only & 0.243 [0.198, 0.291] & 150 & 0.320 [0.251, 0.386] & 118 \\
\bottomrule
\end{tabular}

\vspace{6pt}
\begin{tabular}{@{}llrlr@{}}
\toprule
 & \multicolumn{2}{c}{Qwen3-VL-2B} & \multicolumn{2}{c}{InternVL3.5-2B} \\
\cmidrule(lr){2-3} \cmidrule(lr){4-5}
Condition & value [95\% CI] & $n$ & value [95\% CI] & $n$ \\
\midrule
no intervention & 0.007 [0.000, 0.020] & 150 & 0.000 [0.000, 0.000] & 118 \\
history heads knocked out & 0.580 [0.500, 0.653] & 150 & 0.178 [0.110, 0.246] & 118 \\
\quad + restoration, localization heads & 0.180 [0.120, 0.240] & 150 & 0.008 [0.000, 0.025] & 118 \\
\quad + restoration, random heads, draw 1 & 0.553 [0.480, 0.633] & 150 & 0.186 [0.119, 0.263] & 118 \\
\quad + restoration, random heads, draw 2 & 0.493 [0.413, 0.567] & 150 & 0.169 [0.102, 0.237] & 118 \\
\quad + restoration, random heads, draw 3 & 0.567 [0.487, 0.640] & 150 & 0.212 [0.144, 0.288] & 118 \\
all heads knocked out & 0.620 [0.547, 0.700] & 150 & 0.492 [0.398, 0.585] & 118 \\
only history heads read & 0.000 [0.000, 0.000] & 150 & 0.017 [0.000, 0.042] & 118 \\
history heads knocked out, inter-box positions only & 0.140 [0.087, 0.193] & 150 & 0.000 [0.000, 0.000] & 118 \\
history heads knocked out, selection position only & 0.087 [0.047, 0.133] & 150 & 0.051 [0.017, 0.093] & 118 \\
\bottomrule
\end{tabular}
\end{table}

\begin{table}[H]
\caption{Necessity, sufficiency, and the fraction canceled by attention restoration. The values computed from the selection scores of \cref{tab:chain}, which \mainsec{sec:chain} cites, are listed next to the values computed from the next box in free generation.}
\label{tab:f-behaviour}
\centering
\small
\begin{tabular}{@{}lll@{}}
\toprule
Fraction & from the selection score & from the next box \\
\midrule
\multicolumn{3}{@{}l}{Qwen3-VL-2B (150 images)} \\
\quad necessity & 0.96 [0.91, 1.02] & 0.93 [0.83, 1.05] \\
\quad sufficiency & 1.00 [0.99, 1.00] & 1.01 [1.00, 1.04] \\
\quad canceled by attention restoration, localization heads & 0.62 [0.56, 0.68] & 0.70 [0.60, 0.79] \\
\quad canceled by attention restoration, random heads (mean) & 0.04 [0.03, 0.05] & 0.07 [0.03, 0.12] \\
\addlinespace[4pt]
\multicolumn{3}{@{}l}{InternVL3.5-2B (118 images)} \\
\quad necessity & 0.59 [0.50, 0.68] & 0.36 [0.23, 0.51] \\
\quad sufficiency & 0.97 [0.95, 0.99] & 0.97 [0.91, 1.00] \\
\quad canceled by attention restoration, localization heads & 0.84 [0.78, 0.89] & 0.95 [0.84, 1.00] \\
\quad canceled by attention restoration, random heads (mean) & $-$0.01 [$-$0.02, 0.01] & $-$0.06 [$-$0.25, 0.08] \\
\bottomrule
\end{tabular}
\end{table}

\begin{table}[H]
\caption{Values behind \mainfig[c]{fig:read}. Attention logits of the six localization heads at the selection position, averaged over the image tokens of each region. Figure~\ref{M-fig:read}c shows the differences from the run without intervention.}
\label{tab:regions}
\centering
\small
\begin{tabular}{@{}llrlr@{}}
\toprule
 & \multicolumn{2}{c}{Qwen3-VL-2B} & \multicolumn{2}{c}{InternVL3.5-2B} \\
\cmidrule(lr){2-3} \cmidrule(lr){4-5}
Condition & logit [95\% CI] & $n$ & logit [95\% CI] & $n$ \\
\midrule
object of the box, no intervention & 9.22 [8.80, 9.65] & 150 & 4.90 [4.59, 5.22] & 118 \\
object of the box, all heads knocked out & 12.22 [11.77, 12.68] & 150 & 7.17 [6.86, 7.48] & 118 \\
object of the box, history heads knocked out & 12.23 [11.81, 12.65] & 150 & 6.77 [6.40, 7.13] & 118 \\
\midrule
other grounded objects, no intervention & 7.34 [6.99, 7.69] & 150 & 3.50 [3.18, 3.82] & 118 \\
other grounded objects, all heads knocked out & 8.88 [8.52, 9.26] & 150 & 4.60 [4.27, 4.94] & 118 \\
other grounded objects, history heads knocked out & 8.17 [7.83, 8.51] & 150 & 3.77 [3.44, 4.13] & 118 \\
\midrule
pending objects, no intervention & 11.75 [11.37, 12.14] & 150 & 6.51 [6.23, 6.80] & 118 \\
pending objects, all heads knocked out & 9.20 [8.71, 9.67] & 150 & 4.84 [4.48, 5.18] & 118 \\
pending objects, history heads knocked out & 9.49 [9.04, 9.94] & 150 & 6.12 [5.82, 6.42] & 118 \\
\midrule
background, no intervention & 5.92 [5.74, 6.11] & 145 & 1.70 [1.44, 1.96] & 116 \\
background, all heads knocked out & 5.72 [5.55, 5.90] & 145 & 1.78 [1.55, 2.02] & 116 \\
background, history heads knocked out & 5.89 [5.72, 6.05] & 145 & 1.69 [1.45, 1.95] & 116 \\
\bottomrule
\end{tabular}
\end{table}

\begin{table}[H]
\caption{Shift of the drop when the coordinates of a generated box are rewritten to the location of another object. A negative value means that the region of the drop moves to that object. Random heads are three sets of six heads with the same number of heads per layer as the localization heads, and the value is their mean. The difference row gives the localization heads minus the random heads with the $p$-value of a two-sided sign-flip test. Values are averaged first over the rewritten boxes of each image.}
\label{tab:rewrite}
\centering
\small
\begin{tabular}{@{}llrrlrr@{}}
\toprule
 & \multicolumn{3}{c}{Qwen3-VL-2B} & \multicolumn{3}{c}{InternVL3.5-2B} \\
\cmidrule(lr){2-4} \cmidrule(lr){5-7}
Heads & shift [95\% CI] & $n$ & $p$ & shift [95\% CI] & $n$ & $p$ \\
\midrule
localization heads & $-$6.39 [$-$6.86, $-$5.91] & 168 &  & $-$4.02 [$-$4.39, $-$3.66] & 107 &  \\
random heads (mean of three draws) & $-$2.32 [$-$2.49, $-$2.15] & 168 &  & $-$1.79 [$-$1.96, $-$1.62] & 107 &  \\
localization heads $-$ random heads & $-$4.07 [$-$4.36, $-$3.76] & 168 & $<$0.001 & $-$2.23 [$-$2.44, $-$2.04] & 107 & $<$0.001 \\
\bottomrule
\end{tabular}
\end{table}

\begin{table}[H]
\caption{Injection into the queries of the localization heads (Eq.~\ref{eq:delta}). The component is taken from the 16 history heads. The top block gives the values that \mainsec{sec:chain} cites, and the bottom block repeats the injection on more images, at up to three selection positions per image. \emph{$X$ not next} is the fraction of images in which the next box was not $X$, and $\Delta\log P(X)$ is the change in the log probability that the model assigns to writing $X$ next.}
\label{tab:injection}
\centering
\widetab
\begin{tabular}{@{}lllll@{}}
\toprule
Added component & \multicolumn{2}{c}{Qwen3-VL-2B} & \multicolumn{2}{c}{InternVL3.5-2B} \\
\cmidrule(lr){2-3} \cmidrule(lr){4-5}
 & $X$ not next [95\% CI] & $\Delta\log P(X)$ [95\% CI] & $X$ not next [95\% CI] & $\Delta\log P(X)$ [95\% CI] \\
\midrule
\multicolumn{5}{@{}l}{Images of Sec.~5.5 (69 and 42 images, one selection position per image)} \\
\quad nothing added & 0.00 [0.00, 0.00] & -- & 0.00 [0.00, 0.00] & -- \\
\quad component of $X$ & 0.26 [0.16, 0.36] & $-$0.56 [$-$0.76, $-$0.37] & 0.33 [0.19, 0.48] & $-$0.78 [$-$1.13, $-$0.49] \\
\quad component of another object $Y$ & 0.06 [0.01, 0.12] & $-$0.07 [$-$0.17, +0.00] & 0.07 [0.00, 0.17] & $-$0.12 [$-$0.25, $-$0.02] \\
\quad random direction, draw 1 & 0.00 [0.00, 0.00] & +0.00 [$-$0.01, +0.01] & 0.00 [0.00, 0.00] & +0.00 [$-$0.01, +0.01] \\
\quad random direction, draw 2 & 0.00 [0.00, 0.00] & +0.01 [+0.00, +0.02] & 0.00 [0.00, 0.00] & +0.00 [$-$0.01, +0.01] \\
\quad random direction, draw 3 & 0.00 [0.00, 0.00] & +0.00 [$-$0.01, +0.02] & 0.00 [0.00, 0.00] & +0.00 [$-$0.01, +0.01] \\
\midrule
\multicolumn{5}{@{}l}{More images (283 and 150 images, 529 and 256 selection positions)} \\
\quad nothing added & 0.01 [0.00, 0.02] & -- & 0.00 [0.00, 0.01] & -- \\
\quad component of $X$ & 0.41 [0.37, 0.46] & $-$0.98 [$-$1.13, $-$0.85] & 0.41 [0.34, 0.48] & $-$1.13 [$-$1.37, $-$0.91] \\
\quad component of another object $Y$ & 0.13 [0.10, 0.16] & $-$0.22 [$-$0.29, $-$0.16] & 0.09 [0.06, 0.12] & $-$0.14 [$-$0.21, $-$0.08] \\
\quad random direction, mean of 3 draws & 0.03 [0.02, 0.05] & $-$0.01 [$-$0.02, +0.00] & 0.01 [0.00, 0.02] & +0.00 [$-$0.01, +0.00] \\
\quad difference, $X$ $-$ $Y$ & +0.29 [+0.24, +0.34] & $-$0.76 [$-$0.92, $-$0.63] & +0.32 [+0.25, +0.40] & $-$0.99 [$-$1.23, $-$0.76] \\
\quad difference, $X$ $-$ random direction & +0.38 [+0.34, +0.43] & $-$0.97 [$-$1.12, $-$0.84] & +0.40 [+0.33, +0.47] & $-$1.13 [$-$1.37, $-$0.91] \\
\bottomrule
\end{tabular}
\end{table}

\begin{table}[H]
\caption{The direct path from the history heads into the queries of the localization heads. The first row of each block is the rise in the selection score of the object of $b_2$ caused by knocking out the history heads, and the other rows are fractions of this rise. \emph{Restored} means that the component is added to the input of the localization-head queries in the run with the knockout, and \emph{removed} means that it is subtracted in the run without intervention.}
\label{tab:f-path-shares}
\centering
\widetab
\begin{tabular}{@{}lll@{}}
\toprule
 & \multicolumn{2}{c}{History heads knocked out at} \\
\cmidrule(lr){2-3}
 & selection position only & inter-box and selection positions \\
\midrule
\multicolumn{3}{@{}l}{Qwen3-VL-2B (150 images)} \\
\quad rise in the selection score caused by the knockout (denominator) & 0.226 [0.183, 0.272] & 0.704 [0.656, 0.748] \\
\quad canceled by attention restoration, localization heads & 0.989 [0.978, 0.999] & 0.622 [0.563, 0.680] \\
\quad canceled by restoring the history-head component & 0.964 [0.921, 0.994] & 0.551 [0.486, 0.617] \\
\quad produced by removing the history-head component & 0.685 [0.561, 0.807] & 0.220 [0.168, 0.276] \\
\quad control, restored: random-head component & $-$0.090 [$-$0.135, $-$0.056] & $-$0.024 [$-$0.036, $-$0.013] \\
\quad control, restored: component read from the first box & $-$0.174 [$-$0.252, $-$0.113] & $-$0.022 [$-$0.044, 0.000] \\
\quad control, restored: random direction & 0.015 [$-$0.003, 0.040] & 0.002 [$-$0.004, 0.009] \\
\quad control, removed: random-head component & $-$0.002 [$-$0.005, 0.000] & $-$0.001 [$-$0.002, 0.000] \\
\quad control, removed: component read from the first box & 0.012 [$-$0.016, 0.050] & 0.004 [$-$0.005, 0.016] \\
\quad control, removed: random direction & 0.001 [$-$0.002, 0.006] & 0.000 [$-$0.001, 0.002] \\
\addlinespace[4pt]
\multicolumn{3}{@{}l}{InternVL3.5-2B (118 images)} \\
\quad rise in the selection score caused by the knockout (denominator) & 0.292 [0.227, 0.360] & 0.453 [0.386, 0.525] \\
\quad canceled by attention restoration, localization heads & 0.856 [0.790, 0.909] & 0.838 [0.783, 0.886] \\
\quad canceled by restoring the history-head component & 0.851 [0.774, 0.910] & 0.790 [0.725, 0.848] \\
\quad produced by removing the history-head component & 0.258 [0.179, 0.341] & 0.166 [0.111, 0.224] \\
\quad control, restored: random-head component & $-$0.245 [$-$0.355, $-$0.161] & $-$0.172 [$-$0.244, $-$0.118] \\
\quad control, restored: component read from the first box & $-$0.121 [$-$0.231, $-$0.036] & $-$0.057 [$-$0.126, $-$0.004] \\
\quad control, restored: random direction & 0.010 [$-$0.018, 0.038] & $-$0.015 [$-$0.033, 0.001] \\
\quad control, removed: random-head component & 0.002 [$-$0.011, 0.019] & 0.001 [$-$0.007, 0.012] \\
\quad control, removed: component read from the first box & 0.020 [$-$0.007, 0.057] & 0.013 [$-$0.005, 0.036] \\
\quad control, removed: random direction & 0.002 [$-$0.003, 0.007] & 0.001 [$-$0.002, 0.004] \\
\bottomrule
\end{tabular}
\end{table}

\begin{table}[H]
\caption{Rise in the selection score of the object of the second generated box when the history heads are knocked out in groups split by layer, the rise that remains after the attention restoration of the localization heads, and the fraction canceled by attention restoration. The knockout is applied at the positions of \mainfig[c]{fig:heads}.}
\label{tab:f-layers}
\centering
\widetab
\begin{tabular}{@{}llll@{}}
\toprule
Heads knocked out & rise in the selection score & left after restoration & fraction canceled \\
\midrule
\multicolumn{4}{@{}l}{Qwen3-VL-2B (150 images; highest layer with a localization head: 17)} \\
\quad all 16 history heads & +0.704 [+0.656, +0.748] & +0.266 [+0.224, +0.311] & 0.622 [0.563, 0.680] \\
\quad 11 history heads in the lower layers (layer $<$ 17) & +0.475 [+0.425, +0.526] & +0.084 [+0.062, +0.108] & 0.823 [0.768, 0.872] \\
\quad 5 history heads in the upper layers (layer $\geq$ 17) & +0.023 [+0.015, +0.032] & +0.023 [+0.015, +0.032] & 0.000 [0.000, 0.000] \\
\quad random heads in the lower layers & +0.000 [$-$0.001, +0.001] & +0.000 [$-$0.001, +0.000] & -- \\
\quad random heads in the upper layers & $-$0.001 [$-$0.001, +0.000] & $-$0.001 [$-$0.001, +0.000] & -- \\
\addlinespace[4pt]
\multicolumn{4}{@{}l}{InternVL3.5-2B (118 images; highest layer with a localization head: 22)} \\
\quad all 16 history heads & +0.453 [+0.386, +0.525] & +0.073 [+0.050, +0.100] & 0.838 [0.783, 0.886] \\
\quad 13 history heads in the lower layers (layer $<$ 22) & +0.408 [+0.341, +0.477] & +0.043 [+0.028, +0.061] & 0.894 [0.852, 0.929] \\
\quad 3 history heads in the upper layers (layer $\geq$ 22) & +0.010 [+0.006, +0.014] & +0.010 [+0.006, +0.014] & 0.000 [0.000, 0.000] \\
\quad random heads in the lower layers & +0.001 [$-$0.002, +0.005] & +0.002 [+0.000, +0.003] & -- \\
\quad random heads in the upper layers & +0.000 [+0.000, +0.001] & +0.000 [+0.000, +0.001] & -- \\
\bottomrule
\end{tabular}
\end{table}

\section{What the history represents}
\label{sec:supp-history}

This section gives the values of \mainfig{fig:region} (\mainsec{sec:content}), a breakdown of the images in which the object is not written again after the image is mirrored, and an analysis of shifted generated boxes.

Tables~\ref{tab:kv}, \ref{tab:older}, \ref{tab:flip}, and \ref{tab:rebuild} give the values of \mainfig{fig:region}.
In the top block of \cref{tab:older}, we kept only the $k$-th of the first $k$ boxes, deleted the earlier boxes, and counted the objects of the deleted boxes that were written in the continuation.
In the bottom block, we moved an old box to the end and checked which object had the highest selection score at the next selection position.

\paragraph{Images in which the object is not written again after mirroring.}
When only the image is mirrored, $o_A$ is not written again in 64 and 75 of the 150 and 118 images (\cref{tab:g-mirror}).
In most of them (48 and 53), $b_2$ with its original coordinates still overlaps $o_A$ after the mirroring, which happens for objects near the center of the image and for wide objects.
\Cref{tab:g-mirror-overlap} divides the images by the IoU between $b_2$ and $o_A$ in the mirrored image. The larger the overlap, the less often $o_A$ is written again, from 0.82 and 0.60 where $b_2$ does not overlap $o_A$ at all to 0.09 and 0.00 where the IoU exceeds 0.5.
In the images in which $b_2$ falls on another object $D$ after the mirroring, $D$ is almost never written in the rest of the output. The box thus makes the model treat the object that now lies in its region as already written.
Both results agree with the statement of \mainsec{sec:regions} that the history is tied to the region of the current image that the coordinates point to.
The region alone does not explain the 16 and 22 images in which $o_A$ is not written again although $b_2$ does not overlap it at all.
None of the outputs in which $o_A$ is not written again ends right after the first two boxes, and all but one per model are well formed.

\begin{figure}[H]
\centering
\includegraphics[width=3.25in]{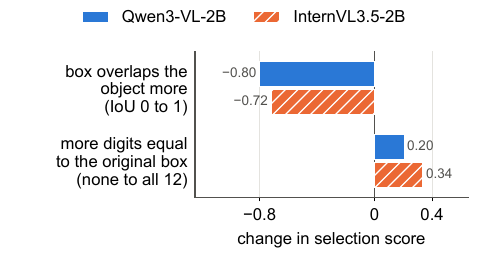}
\caption{Change in the selection score of the object at the next selection position when a generated box is shifted, split into two effects. One is the effect of the IoU between the box and the object as it goes from 0 to 1. The other is the effect of the number of digits equal to those of the original box as it goes from none to all 12 digits of the four three-digit coordinates, which is 12 times the coefficient per digit.}
\label{fig:shift}
\end{figure}

\paragraph{Shifted generated boxes.}
We moved a generated box $b$ to the right by $f$ times its width ($f\in\{0, 0.25, 0.5, 0.75, 1\}$) and measured the selection score $S$ of the object $o$ of the box at the next selection position.
With $b'$ denoting the shifted box and $m(b', b)$ the number of digits of $b'$ that equal the digit at the same place in $b$, we fitted
\begin{equation}
S=\beta_0+\beta_{\mathrm{IoU}}\,\IoU(b', o)+\beta_{\mathrm{digit}}\,m(b', b)
\end{equation}
by weighted least squares.
The IoU coefficient is negative in both models, so the selection score of the object falls as the box overlaps it more (\cref{tab:shift,fig:shift}).
The digit coefficient cannot be distinguished from zero for Qwen3-VL-2B and is positive for InternVL3.5-2B, which is opposite to the direction expected from a mechanism that compares digits.

\begin{table}[H]
\caption{Values of \mainfig[a]{fig:region}. Fraction of images in which $o_B$ was never written when the keys and values at the given positions of $b_2$ were patched with those of a run that wrote the box of $o_B$ in that place. The last row uses a run on an unrelated image and patches the box text tokens.}
\label{tab:kv}
\centering
\small
\begin{tabular}{@{}llrlr@{}}
\toprule
 & \multicolumn{2}{c}{Qwen3-VL-2B} & \multicolumn{2}{c}{InternVL3.5-2B} \\
\cmidrule(lr){2-3} \cmidrule(lr){4-5}
Condition & value [95\% CI] & $n$ & value [95\% CI] & $n$ \\
\midrule
no intervention & 0.00 [0.00, 0.00] & 80 & 0.00 [0.00, 0.00] & 85 \\
patched with the same run & 0.00 [0.00, 0.00] & 4 & 0.00 [0.00, 0.00] & 5 \\
\midrule
box text tokens & 1.00 [1.00, 1.00] & 80 & 0.99 [0.96, 1.00] & 85 \\
box text tokens and delimiter tokens & 1.00 [1.00, 1.00] & 80 & 0.99 [0.96, 1.00] & 85 \\
delimiter tokens only & 0.00 [0.00, 0.00] & 80 & 0.01 [0.00, 0.04] & 85 \\
unrelated image, box text tokens & 0.07 [0.02, 0.14] & 56 & 0.10 [0.03, 0.18] & 62 \\
\bottomrule
\end{tabular}
\end{table}

\begin{table}[H]
\caption{Values of \mainfig[b]{fig:region}. Fractions over the deleted boxes or over the moved boxes, averaged first within each image. In the bottom block, the score is the selection score at the next selection position.}
\label{tab:older}
\centering
\small
\begin{tabular}{@{}>{\hangindent=1em\hangafter=1\relax}p{7.2cm}lrlr@{}}
\toprule
 & \multicolumn{2}{c}{Qwen3-VL-2B} & \multicolumn{2}{c}{InternVL3.5-2B} \\
\cmidrule(lr){2-3} \cmidrule(lr){4-5}
Condition & value [95\% CI] & $n$ & value [95\% CI] & $n$ \\
\midrule
older boxes deleted: the object of a deleted box is written again & 0.987 [0.981, 0.992] & 521 & 0.910 [0.890, 0.928] & 255 \\
older boxes deleted: the object of the box that was kept is written again & 0.001 [0.000, 0.003] & 521 & 0.030 [0.017, 0.046] & 255 \\
only the last box deleted: its object is written again & 0.999 [0.998, 1.000] & 521 & 1.000 [1.000, 1.000] & 255 \\
all boxes deleted: the object of a deleted box is written again & 0.999 [0.996, 1.000] & 521 & 1.000 [1.000, 1.000] & 255 \\
\midrule
an older box moved to the end: highest score on the original next object & 0.890 [0.870, 0.909] & 357 & 0.876 [0.842, 0.907] & 149 \\
an older box moved to the end: highest score on the object after that box & 0.010 [0.005, 0.016] & 357 & 0.040 [0.024, 0.058] & 149 \\
difference of the two rows above (follows the moved box minus original next) & $-$0.881 [$-$0.903, $-$0.856] & 357 & $-$0.836 [$-$0.879, $-$0.788] & 149 \\
\bottomrule
\end{tabular}
\end{table}

\begin{table}[H]
\caption{Coefficients of the regression of \cref{fig:shift}. The response variable is the selection score of the object of the shifted box.}
\label{tab:shift}
\centering
\small
\begin{tabular}{@{}lll@{}}
\toprule
Regressor & Qwen3-VL-2B & InternVL3.5-2B \\
\midrule
IoU between the shifted box and the object & $-$0.80 [$-$1.02, $-$0.58] & $-$0.72 [$-$0.92, $-$0.52] \\
number of digits equal to the original box, per digit & +0.017 [$-$0.011, +0.046] & +0.028 [+0.008, +0.046] \\
\bottomrule
\end{tabular}

\end{table}

\begin{table}[H]
\caption{Values of \mainfig[c]{fig:region}. Fraction of images in which $o_A$ was written again after the image was mirrored horizontally. A later box that overlaps the mirrored $o_A$ with an IoU of at least 0.5 counts as writing $o_A$ again, and the fraction is over all outputs.}
\label{tab:flip}
\centering
\small
\begin{tabular}{@{}llrlr@{}}
\toprule
 & \multicolumn{2}{c}{Qwen3-VL-2B} & \multicolumn{2}{c}{InternVL3.5-2B} \\
\cmidrule(lr){2-3} \cmidrule(lr){4-5}
Condition & value [95\% CI] & $n$ & value [95\% CI] & $n$ \\
\midrule
image mirrored, box text unchanged & 0.57 [0.49, 0.65] & 150 & 0.36 [0.28, 0.45] & 118 \\
image and box text both mirrored & 0.00 [0.00, 0.00] & 150 & 0.00 [0.00, 0.00] & 118 \\
\bottomrule
\end{tabular}
\end{table}

\begin{table}[H]
\caption{Breakdown of the images of the condition in which only the image is mirrored (\mainfig[c]{fig:region}). $A$ is $o_A$, box 2 is $b_2$ with its original coordinates, and $D$ is another object that box 2 overlaps with an IoU of at least 0.5 after the mirroring.}
\label{tab:g-mirror}
\centering
\small
\begin{tabular}{@{}lrr@{}}
\toprule
Images & Qwen3-VL-2B & InternVL3.5-2B \\
\midrule
All images & 150 & 118 \\
\quad $A$ written again & 86 & 43 \\
\quad $A$ not written again & 64 & 75 \\
\quad \quad output not well formed & 1 & 1 \\
\quad \quad well-formed, as many boxes as the output without intervention & 48 & 60 \\
\quad \quad well-formed, more boxes than the output without intervention & 14 & 12 \\
\quad \quad well-formed, fewer boxes than the output without intervention & 1 & 2 \\
\quad \quad stopped right after the two given boxes & 0 & 0 \\
\midrule
Box 2 lies on another object $D$ (IoU $\geq$ 0.5) & 16 & 11 \\
\quad $D$ not written in the rest of the output & 15 & 11 \\
\quad $A$ written again & 10 & 7 \\
\bottomrule
\end{tabular}
\end{table}

\begin{table}[H]
\caption{Fraction of images in which $o_A$ was written again, by the IoU between $b_2$ with its original coordinates and $o_A$ in the mirrored image.}
\label{tab:g-mirror-overlap}
\centering
\small
\begin{tabular}{@{}llrlr@{}}
\toprule
 & \multicolumn{2}{c}{Qwen3-VL-2B} & \multicolumn{2}{c}{InternVL3.5-2B} \\
\cmidrule(lr){2-3} \cmidrule(lr){4-5}
IoU of box 2 with $A$ in the mirrored image & written again [95\% CI] & $n$ & written again [95\% CI] & $n$ \\
\midrule
0 & 0.82 [0.73, 0.89] & 90 & 0.60 [0.47, 0.73] & 55 \\
(0, 0.25] & 0.41 [0.23, 0.64] & 22 & 0.38 [0.19, 0.57] & 21 \\
(0.25, 0.5] & 0.07 [0.00, 0.20] & 15 & 0.10 [0.00, 0.25] & 20 \\
$>$ 0.5 & 0.09 [0.00, 0.22] & 23 & 0.00 [0.00, 0.00] & 22 \\
\midrule
Spearman correlation between the IoU and whether $A$ is written again & $-$0.65 [$-$0.75, $-$0.53] & 150 & $-$0.53 [$-$0.64, $-$0.40] & 118 \\
\bottomrule
\end{tabular}
\end{table}

\begin{table}[H]
\caption{Values of \mainfig[d]{fig:region}. Fraction of images in which $o_A$ was written again when the keys and values of the box text tokens of $b_2$ were rebuilt from the same text with the given input image.}
\label{tab:rebuild}
\centering
\small
\begin{tabular}{@{}llrlr@{}}
\toprule
 & \multicolumn{2}{c}{Qwen3-VL-2B} & \multicolumn{2}{c}{InternVL3.5-2B} \\
\cmidrule(lr){2-3} \cmidrule(lr){4-5}
Condition & value [95\% CI] & $n$ & value [95\% CI] & $n$ \\
\midrule
no intervention & 0.00 [0.00, 0.00] & 138 & 0.00 [0.00, 0.00] & 114 \\
rebuilt with the same image & 0.00 [0.00, 0.00] & 138 & 0.00 [0.00, 0.00] & 114 \\
\midrule
same image with $o_A$ erased & 0.11 [0.06, 0.17] & 126 & 0.03 [0.00, 0.07] & 104 \\
same image with only $o_A$ kept & 0.01 [0.00, 0.02] & 133 & 0.01 [0.00, 0.03] & 97 \\
mirrored image & 0.32 [0.24, 0.41] & 118 & 0.19 [0.12, 0.27] & 113 \\
blurred image & 0.90 [0.84, 0.95] & 119 & 0.65 [0.56, 0.73] & 113 \\
unrelated image & 0.81 [0.73, 0.90] & 86 & 0.59 [0.49, 0.70] & 86 \\
\bottomrule
\end{tabular}
\end{table}

\section{Qualitative examples}
\label{sec:supp-examples}

This section shows examples for Secs.~\ref{M-sec:premise}, \ref{M-sec:history}, and \ref{M-sec:application}. They cover the attention over the image for each box, outputs when the history heads are knocked out, and outputs that loop.

\begin{figure}[H]
\centering
\includegraphics[width=\linewidth]{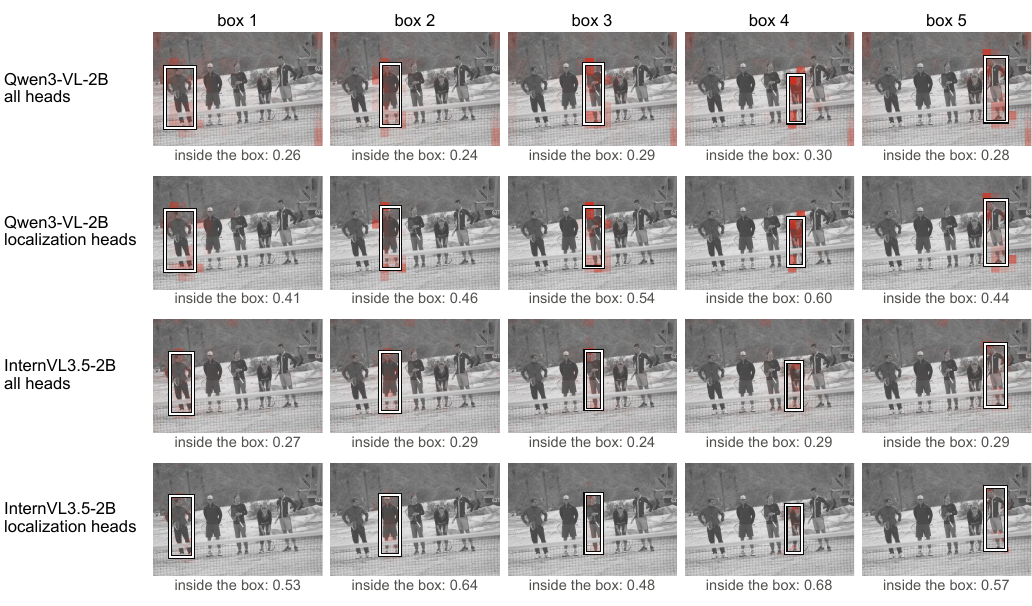}
\caption{Attention over the image while each of five boxes is written. The white frame is the box being written. Darker red means higher attention, and the color scale of each row is set to the maximum of that row. The number below each panel is the fraction of the attention to the image that falls inside the box. In both models, attention moves to the object of the box being written.}
\label{fig:attention-boxes}
\end{figure}

\begin{figure}[H]
\centering
\includegraphics[width=\linewidth]{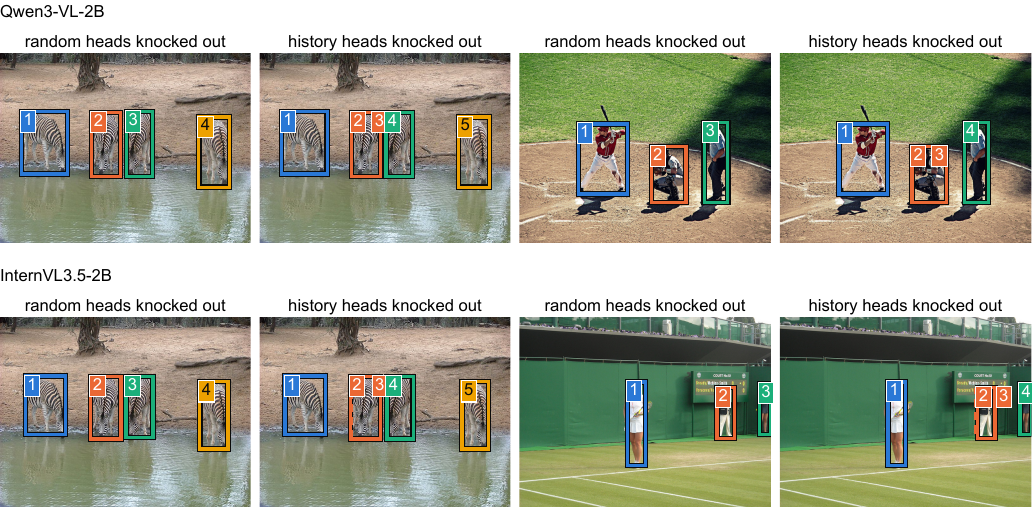}
\caption{Outputs when 16 random heads or the 16 history heads cannot read the second box. The numbers give the order in which the boxes were written. Colors indicate objects. A dashed box is a second box on an object that already has a box. When the history heads cannot read the second box, the model writes the object of that box again with nearly the same coordinates.}
\label{fig:rewrite}
\end{figure}

\Cref{fig:attention-boxes} shows where in the image the two models direct their attention while writing each of five boxes.
\Cref{fig:rewrite} shows outputs from the experiment of \mainfig[a]{fig:heads}.

\begin{figure}[H]
\centering
\includegraphics[width=0.9\linewidth]{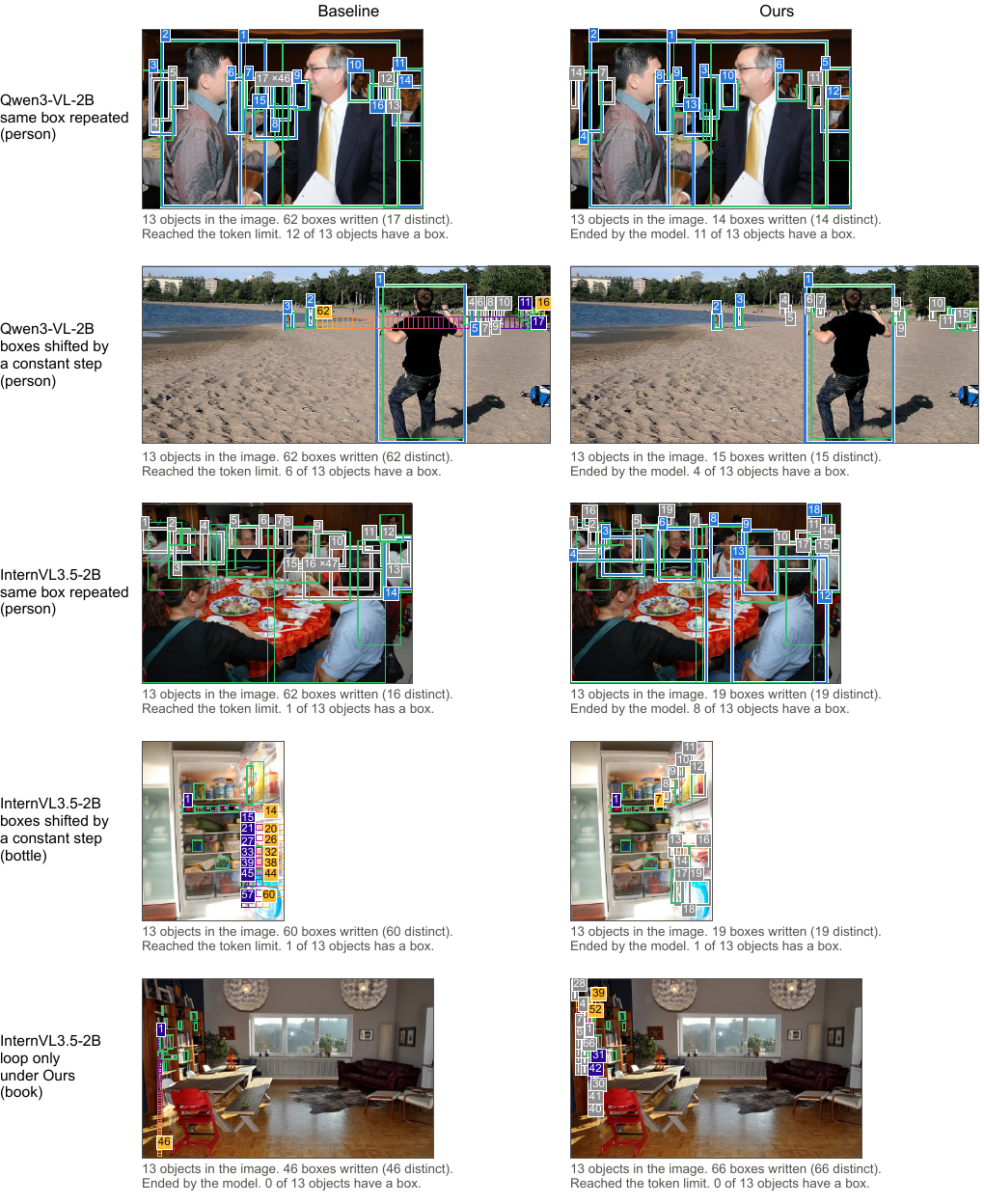}
\caption{Baseline outputs that reach the limit of 2,048 new tokens (left), and the output of the method for the same pair (right). The last row is a pair whose output reaches the limit only under the method. Boxes are numbered in the order written. A box written again with the same coordinates is drawn once with its count ($\times k$). A run of boxes shifted by a constant step is drawn with a color ramp and numbered at its two ends. Blue marks a box matched to a ground-truth object with an IoU of at least 0.5, dashed blue a second box on the same object, and gray a box that matches no object. Thin green lines are the ground-truth boxes. Each image is cropped to the region of the boxes, and numbers that would overlap other numbers are left out.}
\label{fig:loop-examples}
\end{figure}

\Cref{fig:loop-examples} shows baseline outputs of \maintab{tab:application} that reach the token limit, next to the output of the method for the same pair.
There is one example per model for each of two loop types, a box that is repeated and boxes that are shifted by a constant step. Each is the COCO pair for which the output of the method has the number of boxes closest to the median over the loops that the method removes (14 and 19 boxes). The last row is a COCO pair whose output reaches the limit only under the method.

\section{Token-level attention and digit-wise analysis of the coordinates}
\label{sec:supp-digits}

This section supplements Secs.~\ref{M-sec:intro} and \ref{M-sec:premise}.
It presents the example of \mainfig{fig:example} token by token and shows that, when the third digit of a coordinate is written, the attention to the object is small and the probability of the digit is low.

\begin{figure}[H]
\centering
\includegraphics[width=\linewidth]{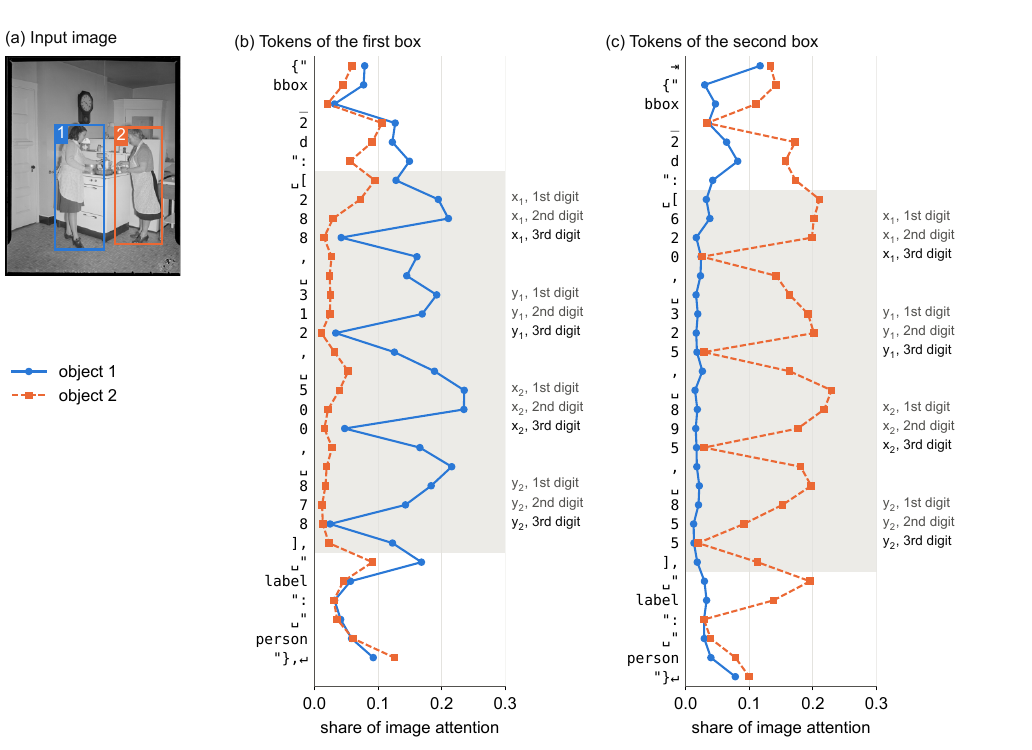}
\caption{The example of \mainfig{fig:example}, enlarged. The text of every generated token is listed along the vertical axis, with the share of image attention that goes to each of the two objects when that token is written. Values are averaged over all layers and heads of Qwen3-VL-2B. Shaded spans cover the coordinates of each box. The labels on the right give, for each digit token, the coordinate and the digit place.}
\label{fig:token-attention}
\end{figure}

\begin{figure}[H]
\centering
\includegraphics[width=\linewidth]{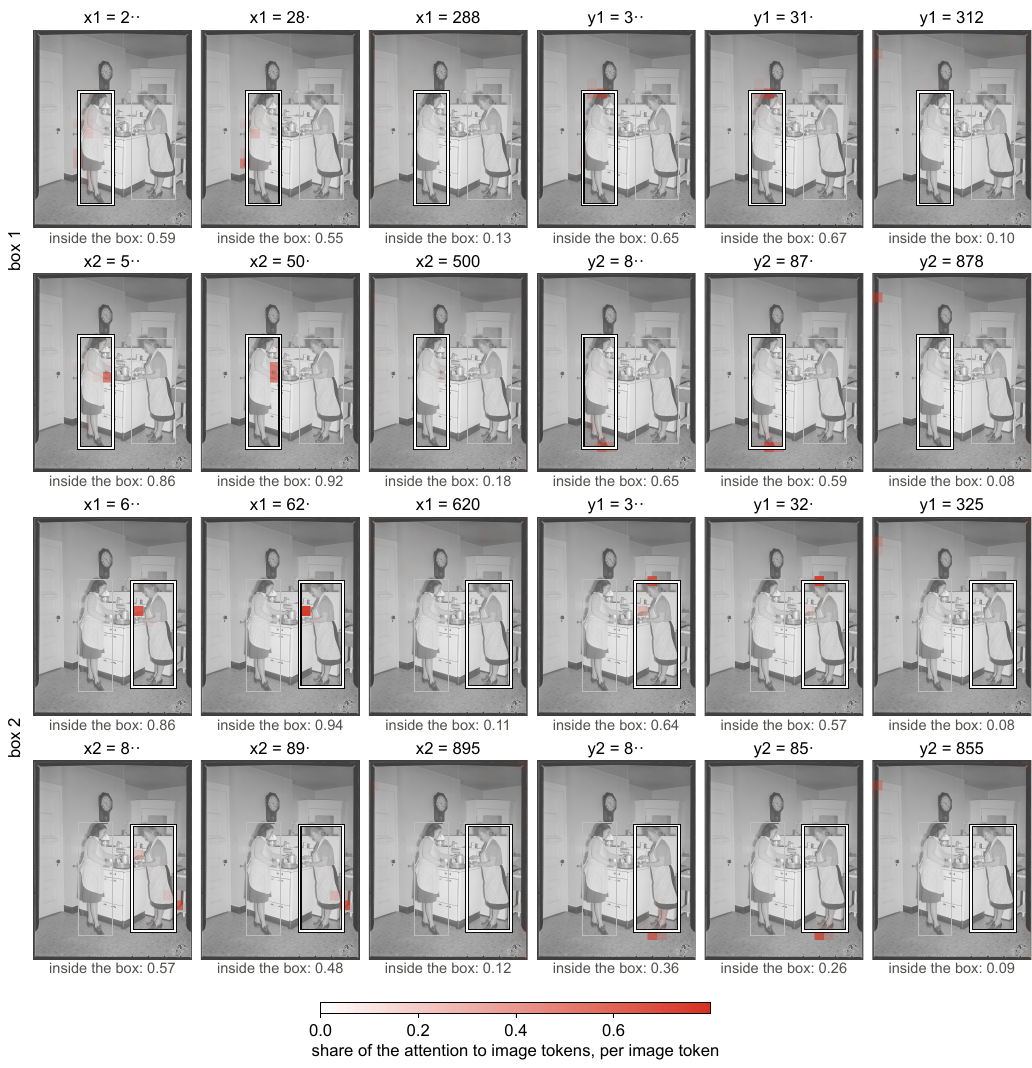}
\caption{Attention over the image of the six localization heads of Qwen3-VL-2B at every digit of the coordinates of the two boxes of \mainfig{fig:example}. The white frame is the box being written, and the gray frame is the other box. The color scale is shared by all panels. The number below each panel is the fraction of the attention to the image that falls inside the box.}
\label{fig:tokens-loc}
\end{figure}

\begin{figure}[H]
\centering
\includegraphics[width=\linewidth]{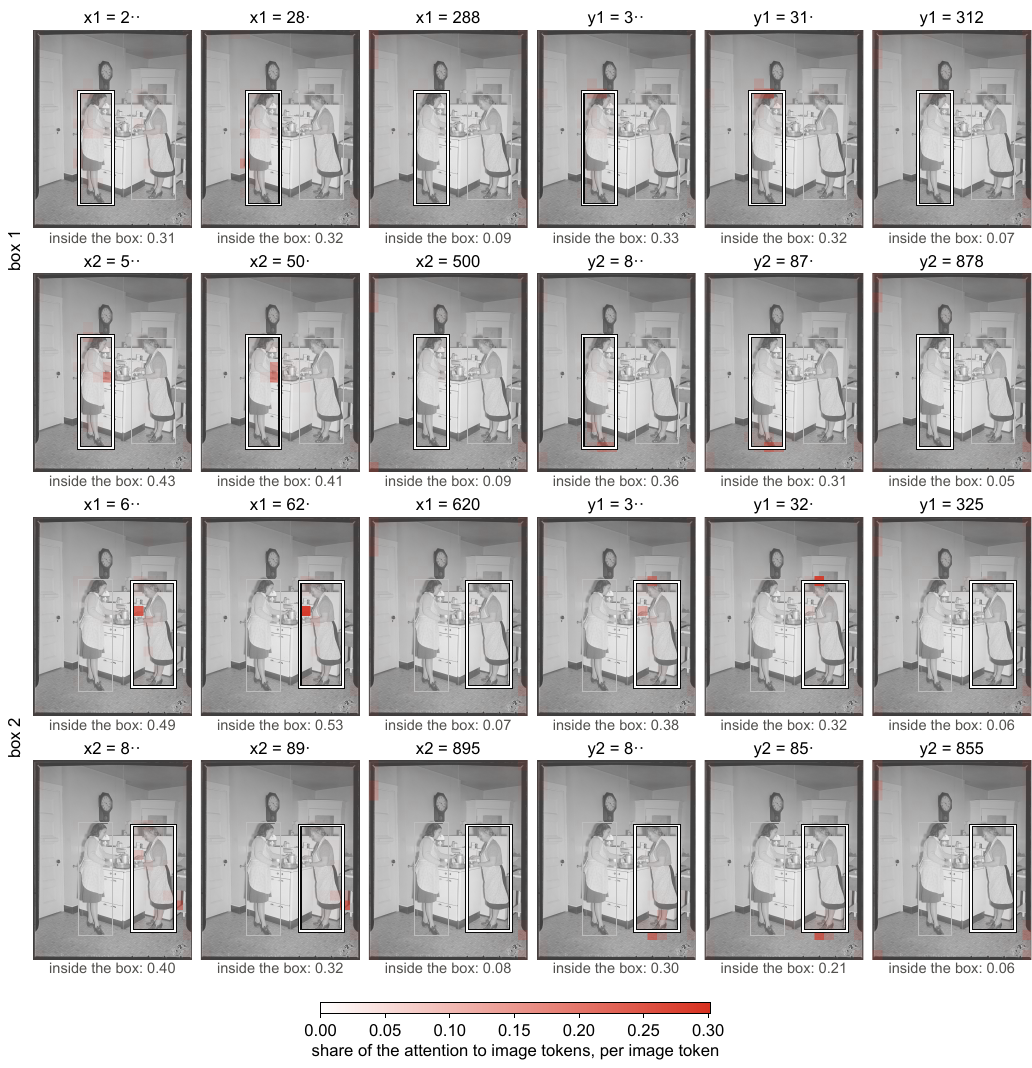}
\caption{The same figure as \cref{fig:tokens-loc}, drawn for the mean over all layers and heads of Qwen3-VL-2B.}
\label{fig:tokens-all}
\end{figure}

\Cref{fig:token-attention} shows the example of \mainfig{fig:example} with every token listed along the vertical axis.
Attention to the object of the box is high when the first two digits of a coordinate are written and low when the third digit is written.
Figures~\ref{fig:tokens-loc} and \ref{fig:tokens-all} show the attention over the image for every digit of the coordinates of the same example, for the six localization heads and for the mean over all heads.
For the localization heads, the fraction of the attention to the image that falls inside the box is 0.26 to 0.94 at the first two digits and only 0.08 to 0.18 at the third digit. For the mean over all heads, it is 0.21 to 0.53 and 0.05 to 0.09.

We split the coordinate digits into hundreds, tens, and ones digits and examined them on 150 images per model.
Without intervention, the hundreds digit is predicted with high probability and the ones digit with low probability (\cref{tab:digits-control}).

\begin{table}[H]
\caption{Negative log-likelihood (NLL, in nats) of the coordinate digits without intervention. Values are given for each digit place. The quantity $\exp(-\mathrm{NLL})$ is the geometric mean of the probabilities.}
\label{tab:digits-control}
\centering
\small
\begin{tabular}{@{}lllrllr@{}}
\toprule
 & \multicolumn{3}{c}{Qwen3-VL-2B} & \multicolumn{3}{c}{InternVL3.5-2B} \\
\cmidrule(lr){2-4} \cmidrule(lr){5-7}
Digit & NLL [95\% CI] & $\exp(-\mathrm{NLL})$ & $n$ & NLL [95\% CI] & $\exp(-\mathrm{NLL})$ & $n$ \\
\midrule
hundreds & 0.10 [0.09, 0.11] & 0.91 & 150 & 0.20 [0.18, 0.22] & 0.82 & 150 \\
tens & 0.40 [0.37, 0.43] & 0.67 & 150 & 0.87 [0.83, 0.91] & 0.42 & 150 \\
ones & 1.41 [1.37, 1.44] & 0.24 & 150 & 1.34 [1.27, 1.40] & 0.26 & 150 \\
\bottomrule
\end{tabular}
\end{table}

\section{Larger models of the same families: Qwen3-VL-8B and InternVL3.5-8B}
\label{sec:supp-models}

This section repeats two experiments of the main paper on Qwen3-VL-8B and InternVL3.5-8B, the larger models discussed in \mainsec{sec:discussion}. The knockout of the attention to a generated box (\mainfig[d]{fig:read}) tests whether the generated boxes are read, and key-value patching (\mainfig[a]{fig:region}) tests where the history resides.
This section gives the values behind both results that \mainsec{sec:discussion} reports for these models. As in \mainsec{sec:discussion}, the heads responsible for this reading are not identified.

\paragraph{Models and procedure.}
Both models use a language model with the configuration of Qwen3-8B, with 36 layers of 32 heads each (1,152 heads).
The prompt, the decoding, and the procedures of the two experiments are those of the main paper.
The two models ground all objects correctly in 0.56 and 0.51 of the 600 evaluation images, and the experiments use 150 of these images per model, selected as in the main paper.

\paragraph{The models read their generated boxes.}
When the second box cannot be read from any later position, its object is written again in 0.99 and 0.96 of the well-formed outputs (\cref{tab:positions-other}).
As in the models of the main paper, knocking out the attention to the box at the selection position alone has almost no effect, and knocking it out at the inter-box positions and the selection position makes the model write the object again in most images.
For InternVL3.5-8B, only about half of the outputs stay well formed when the knockout covers all later positions or the inter-box positions and the selection position. Counted over all outputs, the rates change by at most 0.07.

\paragraph{The history is in the box text tokens.}
When the keys and values of the box text tokens of $b_2$ are patched with those of a run that wrote the box of $o_B$ in that place, the fraction of images in which $o_B$ is never written is 0.97 and 1.00 (\cref{tab:kv-other}).
Patching the delimiter tokens alone has no effect, and patching the box text tokens with the keys and values of a run on an unrelated image has almost none, so the effect is specific to the content of the patched box.

\begin{table}[H]
\caption{The experiment of \mainfig[d]{fig:read} for Qwen3-VL-8B and InternVL3.5-8B, in the format of \cref{tab:positions}.}
\label{tab:positions-other}
\centering
\widetab
\begin{tabular}{@{}lrlrlrrr@{}}
\toprule
 & & \multicolumn{2}{c}{Well-formed outputs} & \multicolumn{2}{c}{All outputs} & \multicolumn{2}{c}{Not well formed} \\
\cmidrule(lr){3-4} \cmidrule(lr){5-6} \cmidrule(lr){7-8}
Condition & positions & written again [95\% CI] & $n$ & written again [95\% CI] & $n$ & token limit & other \\
\midrule
\multicolumn{8}{@{}l}{Qwen3-VL-8B} \\
\quad no intervention & -- & 0.00 [0.00, 0.00] & 150 & 0.00 [0.00, 0.00] & 150 & 0 & 0 \\
\quad all heads, all later positions & 75.5 & 0.99 [0.97, 1.00] & 146 & 0.96 [0.93, 0.99] & 150 & 0 & 4 \\
\quad all heads, inter-box and selection positions & 21.7 & 0.84 [0.77, 0.90] & 112 & 0.85 [0.79, 0.90] & 150 & 34 & 4 \\
\quad all heads, coordinate and selection positions & 27.8 & 0.07 [0.03, 0.11] & 150 & 0.07 [0.03, 0.11] & 150 & 0 & 0 \\
\quad all heads, selection position only & 1.45 & 0.02 [0.00, 0.05] & 150 & 0.02 [0.00, 0.05] & 150 & 0 & 0 \\
\midrule
\multicolumn{8}{@{}l}{InternVL3.5-8B} \\
\quad no intervention & -- & 0.00 [0.00, 0.00] & 150 & 0.00 [0.00, 0.00] & 150 & 0 & 0 \\
\quad all heads, all later positions & 61.6 & 0.96 [0.93, 1.00] & 82 & 0.89 [0.84, 0.94] & 150 & 0 & 68 \\
\quad all heads, inter-box and selection positions & 14.1 & 0.60 [0.48, 0.71] & 73 & 0.56 [0.48, 0.64] & 150 & 12 & 65 \\
\quad all heads, coordinate and selection positions & 27.2 & 0.27 [0.20, 0.35] & 150 & 0.27 [0.20, 0.35] & 150 & 0 & 0 \\
\quad all heads, selection position only & 1.51 & 0.07 [0.03, 0.11] & 150 & 0.07 [0.03, 0.11] & 150 & 0 & 0 \\
\bottomrule
\end{tabular}
\end{table}

\begin{table}[H]
\caption{The experiment of \mainfig[a]{fig:region} for Qwen3-VL-8B and InternVL3.5-8B. Fraction of images in which $o_B$ was never written.}
\label{tab:kv-other}
\centering
\small
\begin{tabular}{@{}llrlr@{}}
\toprule
 & \multicolumn{2}{c}{Qwen3-VL-8B} & \multicolumn{2}{c}{InternVL3.5-8B} \\
\cmidrule(lr){2-3} \cmidrule(lr){4-5}
Condition & value [95\% CI] & $n$ & value [95\% CI] & $n$ \\
\midrule
no intervention & 0.00 [0.00, 0.00] & 76 & 0.00 [0.00, 0.00] & 78 \\
patched with the same run & 0.00 [0.00, 0.00] & 3 & 0.00 [0.00, 0.00] & 3 \\
\midrule
box text tokens & 0.97 [0.93, 1.00] & 76 & 1.00 [1.00, 1.00] & 78 \\
box text tokens and delimiter tokens & 0.97 [0.93, 1.00] & 76 & 1.00 [1.00, 1.00] & 78 \\
delimiter tokens only & 0.00 [0.00, 0.00] & 76 & 0.00 [0.00, 0.00] & 78 \\
unrelated image, box text tokens & 0.00 [0.00, 0.00] & 50 & 0.02 [0.00, 0.06] & 54 \\
\bottomrule
\end{tabular}
\end{table}

\section{Details of the training-free intervention}
\label{sec:supp-intervention}

The method of \mainsec{sec:application} applies the result of the analysis to decoding. It uses the history heads and the tokens that they read, and it prevents most loops, that is, outputs that run to the token limit.
This section first describes the data and the choice of the setting. It then varies the strength of the contrast and the heads that are knocked out in the second pass, examines how the outputs change, and reports other decoding settings and the cost.

\paragraph{Data.}
The evaluation uses image-category pairs in which the category appears in the image, taken from COCO val2017~\cite{lin2014coco} and from 1,000 validation images of CrowdHuman~\cite{shao2018crowdhuman}.
We excluded 244 COCO images. These are the 194 images used to select the head sets of either model and 50 images used in preliminary experiments.
The remaining images were split by a hash of the image identifier into a tuning split (30\%) and an evaluation split (70\%).
The tuning set has 300 pairs, the evaluation set of \maintab{tab:application} has 1,000 pairs on 886 images, and the additional set consists of the 2,351 pairs left in the evaluation split (\cref{tab:k-data}).
The COCO pairs of the evaluation set were drawn in fixed numbers from three groups by the number of objects of the category, in the order of a hash of the identifier.
For CrowdHuman, the ground truth is the box of the visible part of each person.
Crowd annotations of COCO and ignore regions of CrowdHuman are not treated as ground truth, and an output box that matches no object is not counted as an error when more than half of its area lies in such a region.
The evaluation images of the analyses (\cref{sec:supp-data}) were not excluded from these pairs. They were used neither to select heads nor to choose the setting.

A loop is an output that is cut off at the limit of 2,048 new tokens.
Such outputs contain a median of 62 boxes, and only 1 of the 1,000 evaluation pairs has more objects than this, so the number of objects does not explain why outputs reach the limit.
With a limit of 1,024 tokens, the loop rate would be 0.283 and 0.136 for the baseline and 0.050 and 0.048 for the method.
Precision, recall, and F1 are computed for each pair and then averaged, so the F1 in the tables is not the harmonic mean of the precision and recall in the same row.

\paragraph{Choice of the setting.}
The setting was chosen on the tuning pairs by a rule fixed in advance, among 18 settings that combine six values of $\alpha$ with three choices of the positions at which the token is selected with Eq.~\ref{M-eq:contrast} (\cref{tab:tf-tuning}). Under every choice, the knockout in the second pass is applied at all positions.
The rule treats the settings whose $\Delta$F1 is within 0.002 of the largest as tied and takes, among them, the one that computes the fewest tokens.
For both models, it selected $\alpha=2$ and all positions.
$\Delta$F1 is the difference in F1 from the baseline after the same post-processing is applied to both outputs, so that errors that post-processing alone can remove are not counted as an effect of the method.
This post-processing was fixed beforehand for each model as the one that maximizes the F1 of the baseline on the tuning pairs, and it is used only to choose the setting.
Applying the rule to the difference without post-processing selects the same setting.
In the other tables of this section, F1 is computed without post-processing unless stated otherwise.

\begin{figure}[H]
\centering
\includegraphics[width=\linewidth]{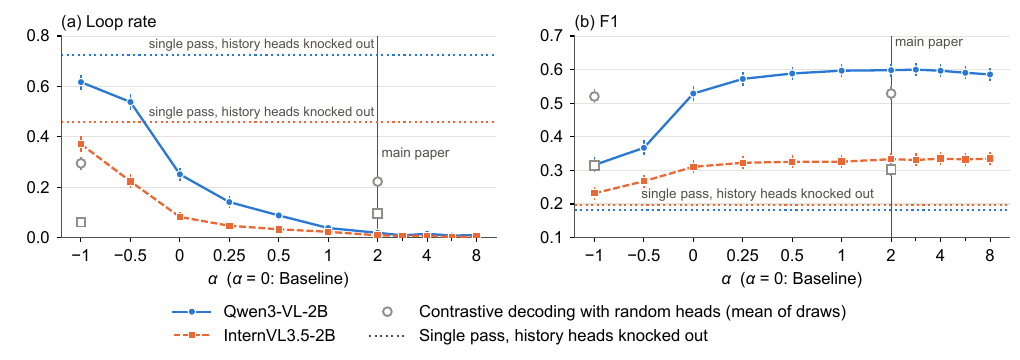}
\caption{Loop rate (a) and F1 (b) on the 1,000 evaluation pairs as $\alpha$ varies. The baseline is $\alpha=0$, and the vertical line marks the setting of the main paper ($\alpha=2$). Gray markers give the contrast with random heads in place of the history heads. Dotted lines give generation with a single pass and no contrast, in which the history heads cannot read the generated boxes. Vertical bars are 95\% intervals.}
\label{fig:alpha}
\end{figure}

\paragraph{The loop rate follows the strength and the direction of the contrast.}
Equation~\ref{M-eq:contrast} adds $\alpha$ times the difference $z-z'$ to the logits $z$ of the normal pass. This difference is the effect of the history heads reading the generated boxes, so a positive $\alpha$ amplifies that effect and a negative $\alpha$ weakens it.
\Cref{tab:k-alpha,fig:alpha} vary $\alpha$ with everything else as in the main paper.
A negative $\alpha$ raises the loop rate above the baseline. A positive $\alpha$ lowers it progressively as $\alpha$ grows up to the setting of the main paper, and the loop rate stays low beyond it.
F1 is nearly flat for $\alpha$ between 1 and 4.
With random heads in place of the history heads, the loop rate stays near the baseline for either sign of $\alpha$ (\cref{tab:k-controls}).

\paragraph{In ordinary generation, the history heads work against loops.}
The contrast compares two passes. To test the role of the history heads without it, we generated outputs with a single pass in which the history heads cannot read the generated boxes at any position.
The loop rate rises from 0.251 to 0.724 for Qwen3-VL-2B and from 0.082 to 0.457 for InternVL3.5-2B, whereas knocking out 16 random heads in the same way changes it by less than 0.05 (\cref{tab:k-controls,tab:k-controls-tests}).
The method thus amplifies an effect that the history heads already have in ordinary generation.

\paragraph{The effect requires the history heads.}
\Cref{tab:k-controls} reports the results when other head sets are knocked out in the second pass and everything else is unchanged.
Knocking out all 448 heads, or the 16 heads that attend most strongly to the generated boxes among the heads that are not history heads, lowers the loop rate much less than knocking out the history heads.
With 16 random heads, it stays near the baseline. These random sets match the number of history heads per layer and exclude the top 64 heads by the history-head score and the top 32 heads by the localization-head score. None of ten such sets comes close to the history heads, and neither do the three sets of \maintab{tab:application}. A contrast with random heads removes some baseline loops but creates new ones.
The differences between the method and these three controls are significant for both models, in the loop rate and in F1 (\cref{tab:k-controls-tests}). The comparisons were fixed before the outputs were generated, and Holm correction covers the 11 tests of each model. The tests use the image as the unit, so the differences are means over images and can differ slightly from the differences between the means over pairs in \cref{tab:k-controls}.

\begin{figure}[H]
\centering
\includegraphics[width=\linewidth]{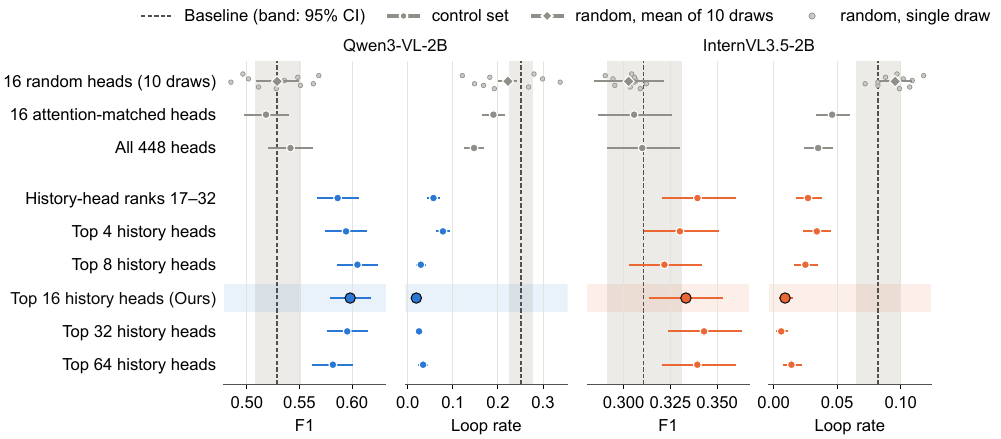}
\caption{F1 and loop rate for each head set knocked out in the second pass (1,000 evaluation pairs). The dashed line is the baseline, and the gray band is its 95\% interval. Horizontal bars are 95\% intervals. For random heads, small dots are the ten draws and the diamond is their mean. The colored band marks the method.}
\label{fig:headset}
\end{figure}

The heads that follow in the ranking have a similar effect. The 16 heads ranked 17 to 32 come close to the history heads, the loop rate is already well below the baseline with the top four heads, and it changes little from 16 up to 64 heads (\cref{fig:headset}).
The number 16 (\cref{sec:supp-heads}) is not a sharp boundary, which agrees with \mainfig[b]{fig:heads}, where the effect keeps growing as more heads are knocked out.

\paragraph{The outputs change from the second box on.}
The method and the baseline both use greedy decoding, so their outputs are identical up to the first token that the contrast changes.
For the median pair, this token lies in the second box (\cref{tab:k-divergence}). Before the first box is written, the two passes are identical, so the outputs diverge at the first opportunity that the contrast has.
For a loop, we trace the repetition at its end backward and call its first box the onset box. The outputs diverge 13 and 19 boxes (median) before the onset box.
At the token where the outputs diverge, the method almost always writes another box and rarely closes the list.
The method therefore does not work by detecting a loop and closing the list. It changes which boxes are written from the second box on, after which most outputs do not enter a loop.

\paragraph{What changes on the pairs that loop and on the other pairs.}
The method removes 232 of the 251 baseline loops of Qwen3-VL-2B and 75 of the 82 of InternVL3.5-2B, and 0 and 2 loops appear on pairs whose baseline output is not a loop.
In 0.97 and 1.00 of the loops that the method removes, the output stops with objects still unwritten.
\Cref{tab:k-loop-pairs} splits the evaluation pairs by whether the baseline output is a loop.
On the pairs whose baseline output is a loop, the method writes 0.91 and 0.71 more correct boxes per pair (95\% intervals $[0.56, 1.32]$ and $[0.27, 1.18]$), and recall rises by 0.054 $[0.031, 0.075]$ and 0.053 $[0.021, 0.085]$. It reaches some objects that the baseline never wrote inside its loop.
On the other pairs, recall falls by 0.028 $[0.019, 0.037]$ for Qwen3-VL-2B while precision rises, and recall does not change for InternVL3.5-2B.
\Cref{tab:tf-errors} counts the errors by type. Most boxes inside a loop lie on no ground-truth object, so they are counted under Extra and not under Duplicates, which counts only boxes that overlap an object that is already matched.
\Cref{tab:k-strata} gives the values by number of objects and by dataset. Loops are concentrated in the pairs with 11 or more objects and in the CrowdHuman pairs, and the method reduces them in every group.
InternVL3.5-2B has a low F1 on the CrowdHuman pairs under every method.

\paragraph{Other decoding settings and post-processing.}
\Cref{tab:k-extended} extends \maintab{tab:application}, and \cref{tab:k-diffs} gives the differences in F1 between the method and the baseline, the three repetition penalties of \maintab{tab:application}, and the two kinds of post-processing.
The repetition penalty divides the logit of a token that has already appeared by the given value if the logit is positive and multiplies it by that value if it is negative. The no-repeat $n$-gram constraint forbids writing the same sequence of $n$ tokens twice.
When the penalty and $n$ are tuned for F1 on the 300 tuning pairs, they still leave several times as many loops as the method. The tuned values are 1.1 and 1.03 for the penalty and 24 and 48 for $n$.
Against each of the penalties of \maintab{tab:application}, the method has a higher F1, and the interval of the difference includes zero only for the penalty 1.05 of InternVL3.5-2B on the evaluation pairs. The penalty tuned for InternVL3.5-2B comes close to the method in F1.

Post-processing is applied to the boxes of a finished output, and \cref{tab:k-extended} uses two kinds with the same rules for both models. Duplicate removal goes through the boxes in the order of the output and discards a box that overlaps a box kept so far with an IoU of at least 0.5. Truncation cuts the sequence at the first place where the same box occurs twice in a row or where the same offset between neighboring boxes occurs three times in a row.
Post-processing only removes boxes before scoring. The output still runs to the token limit, so the loop rate is that of the baseline.
The F1 of the method is higher than that of the baseline with either post-processing on both sets of pairs, and no interval includes zero.
Applying the same post-processing to the outputs of the method changes F1 by at most 0.002, because these outputs contain almost no boxes that it would remove.

The main paper uses greedy decoding. The sampling block of \cref{tab:k-extended} reports the results under sampling, as means over three random seeds.
For Qwen3-VL-2B we use the default settings released with the model (temperature 0.7, top-$k$ 20, top-$p$ 0.8). InternVL3.5-2B is released without sampling settings, and we use temperature 1.0 and top-$k$ 50.
The method lowers the loop rate from 0.169 to 0.017 and from 0.012 to 0.005.

\paragraph{Cost.}
The method runs two forward passes per token, and its time per token is 2.38 and 2.31 times that of the baseline (\cref{tab:k-cost}).
Its outputs are shorter, so the estimated time per pair on the 1,000 evaluation pairs equals that of the baseline for Qwen3-VL-2B and is 1.42 times as long for InternVL3.5-2B.

\begin{table}[H]
\caption{Composition of the three sets of pairs. \emph{Objects per pair} is the number of ground-truth objects per pair. One image can belong to several pairs with different categories, so the image counts of the groups add up to more than the count in the row All.}
\label{tab:k-data}
\centering
\small
\begin{tabular}{@{}llrrrrrr@{}}
\toprule
 & & & & \multicolumn{4}{c}{Objects per pair} \\
\cmidrule(lr){5-8}
Pair set & Subset & Pairs & Images & Mean & Median & Min & Max \\
\midrule
300 tuning pairs & 2 to 4 objects (COCO) & 90 & 89 & 2.5 & 2 & 2 & 4 \\
 & 5 to 10 objects (COCO) & 90 & 86 & 6.7 & 6 & 5 & 10 \\
 & 11 or more objects (COCO) & 60 & 59 & 12.5 & 13 & 11 & 14 \\
 & CrowdHuman & 60 & 60 & 21.2 & 16 & 1 & 127 \\
 & All & 300 & 283 & 9.5 & 6 & 1 & 127 \\
\midrule
1,000 evaluation pairs & 2 to 4 objects (COCO) & 300 & 285 & 2.6 & 2 & 2 & 4 \\
 & 5 to 10 objects (COCO) & 300 & 275 & 6.8 & 6 & 5 & 10 \\
 & 11 or more objects (COCO) & 200 & 195 & 12.8 & 13 & 11 & 25 \\
 & CrowdHuman & 200 & 200 & 16.0 & 12 & 2 & 64 \\
 & All & 1,000 & 886 & 8.6 & 6 & 2 & 64 \\
\midrule
2,351 additional pairs & 2 to 4 objects (COCO) & 1,000 & 839 & 2.6 & 2 & 2 & 4 \\
 & 5 to 10 objects (COCO) & 582 & 512 & 6.7 & 6 & 5 & 10 \\
 & 11 or more objects (COCO) & 262 & 242 & 12.6 & 13 & 11 & 19 \\
 & CrowdHuman & 507 & 507 & 18.2 & 13 & 1 & 200 \\
 & All & 2,351 & 1,846 & 8.1 & 5 & 1 & 200 \\
\bottomrule
\end{tabular}
\end{table}

\begin{table}[H]
\caption{The 18 settings of history-head contrastive decoding on the 300 tuning pairs. $\Delta$F1 is the difference in F1 from the baseline after the same post-processing is applied to both, and raw $\Delta$F1 is the difference on the outputs without post-processing. \emph{Tokens} is the number of computed tokens per pair, summed over the two forward passes. The baseline computes 654.9 and 460.3 tokens per pair and has loop rates of 0.230 (69 pairs) and 0.067 (20 pairs).}
\label{tab:tf-tuning}
\centering
\small
\begin{tabular}{@{}rlrrrrrrrr@{}}
\toprule
 & & \multicolumn{4}{c}{Qwen3-VL-2B} & \multicolumn{4}{c}{InternVL3.5-2B} \\
\cmidrule(lr){3-6} \cmidrule(lr){7-10}
$\alpha$ & Positions & $\Delta$F1 & raw $\Delta$F1 & Loop rate & Tokens & $\Delta$F1 & raw $\Delta$F1 & Loop rate & Tokens \\
\midrule
$-$0.5 & all & $-$0.0590 & $-$0.1674 & 0.550 & 2363.8 & $-$0.0337 & $-$0.0493 & 0.230 & 1437.8 \\
$-$0.5 & after a box closes & $-$0.0064 & $-$0.0819 & 0.437 & 2063.0 & $-$0.0002 & $-$0.0008 & 0.073 & 937.2 \\
$-$0.5 & selection & $-$0.0331 & $-$0.0570 & 0.343 & 1682.2 & $-$0.0084 & $-$0.0124 & 0.130 & 1103.3 \\
$-$0.25 & all & $-$0.0146 & $-$0.0836 & 0.413 & 1937.2 & $-$0.0182 & $-$0.0213 & 0.130 & 1093.6 \\
$-$0.25 & after a box closes & $-$0.0064 & $-$0.0376 & 0.310 & 1617.4 & +0.0001 & +0.0001 & 0.067 & 921.1 \\
$-$0.25 & selection & $-$0.0055 & $-$0.0233 & 0.283 & 1486.3 & $-$0.0028 & $-$0.0029 & 0.090 & 997.3 \\
\bottomrule
\end{tabular}
\end{table}

\begin{table}[H]
\caption{Loop rate and F1 on the 1,000 evaluation pairs as the strength $\alpha$ of the contrast varies. The row $\alpha=0$ is the baseline, and $\alpha=2$ is the setting of the main paper. Square brackets give 95\% intervals. \Cref{fig:alpha} shows the same values.}
\label{tab:k-alpha}
\centering
\small
\begin{tabular}{@{}lllll@{}}
\toprule
 & \multicolumn{2}{c}{Qwen3-VL-2B} & \multicolumn{2}{c}{InternVL3.5-2B} \\
\cmidrule(lr){2-3} \cmidrule(lr){4-5}
$\alpha$ & Loop rate [95\% CI] & F1 [95\% CI] & Loop rate [95\% CI] & F1 [95\% CI] \\
\midrule
$-$1 & 0.617 [0.586, 0.647] & 0.316 [0.294, 0.338] & 0.371 [0.340, 0.402] & 0.232 [0.213, 0.251] \\
$-$0.5 & 0.538 [0.507, 0.569] & 0.367 [0.345, 0.391] & 0.223 [0.195, 0.251] & 0.268 [0.249, 0.288] \\
0 (Baseline) & 0.251 [0.225, 0.278] & 0.529 [0.507, 0.551] & 0.082 [0.065, 0.100] & 0.311 [0.291, 0.331] \\
0.25 & 0.141 [0.119, 0.164] & 0.572 [0.552, 0.593] & 0.047 [0.035, 0.060] & 0.323 [0.304, 0.343] \\
0.5 & 0.088 [0.070, 0.107] & 0.588 [0.568, 0.609] & 0.033 [0.023, 0.045] & 0.325 [0.307, 0.346] \\
1 & 0.038 [0.026, 0.050] & 0.597 [0.577, 0.617] & 0.023 [0.014, 0.033] & 0.326 [0.307, 0.346] \\
2 (main paper) & 0.019 [0.011, 0.028] & 0.598 [0.579, 0.618] & 0.009 [0.004, 0.015] & 0.333 [0.314, 0.353] \\
3 & 0.009 [0.003, 0.015] & 0.600 [0.581, 0.619] & 0.007 [0.002, 0.013] & 0.331 [0.312, 0.351] \\
4 & 0.015 [0.008, 0.023] & 0.597 [0.578, 0.617] & 0.007 [0.002, 0.013] & 0.335 [0.316, 0.355] \\
6 & 0.008 [0.003, 0.014] & 0.591 [0.572, 0.610] & 0.003 [0.000, 0.007] & 0.333 [0.314, 0.353] \\
8 & 0.010 [0.004, 0.016] & 0.586 [0.567, 0.605] & 0.004 [0.001, 0.008] & 0.335 [0.316, 0.355] \\
\bottomrule
\end{tabular}
\end{table}

\begin{table}[H]
\caption{Values on the 1,000 evaluation pairs when other head sets are knocked out in the second pass. The top part is Qwen3-VL-2B and the bottom part is InternVL3.5-2B. Square brackets give 95\% intervals. The attention-matched heads are the 16 heads that attend most strongly to the generated boxes among the heads that are not history heads. \emph{Baseline loops removed} is the fraction of baseline loops that no longer reach the token limit, \emph{New loops} is the number of loops on pairs whose baseline output is not a loop, and \emph{Forward tokens} is the number of tokens per pair summed over the two passes. Rows with several draws give the mean over the draws. The last two rows use no contrast and generate with a single pass in which the given heads cannot read the generated boxes.}
\label{tab:k-controls}
\centering
\widetab
\begin{tabular}{@{}lllllrrr@{}}
\toprule
\shortstack[l]{Heads knocked out in\\the second pass} & F1 [95\% CI] & Precision & Recall & Loop rate [95\% CI] & \shortstack{Baseline\\loops\\removed} & \shortstack{New\\loops} & \shortstack{Forward\\tokens\\per pair} \\
\midrule
Baseline & 0.529 [0.507, 0.551] & 0.589 & 0.561 & 0.251 [0.225, 0.278] & -- & -- & 690 \\
Ours: 16 history heads & 0.598 [0.579, 0.618] & 0.716 & 0.554 & 0.019 [0.011, 0.028] & 0.92 & 0 & 578 \\
\midrule
\multicolumn{8}{@{}l}{\emph{Other head sets}} \\
All 448 heads & 0.541 [0.520, 0.563] & 0.620 & 0.537 & 0.147 [0.126, 0.169] & 0.53 & 28 & 1{,}068 \\
16 attention-matched heads & 0.518 [0.497, 0.540] & 0.573 & 0.555 & 0.190 [0.166, 0.216] & 0.44 & 49 & 1{,}346 \\
History-head ranks 17--32 & 0.586 [0.567, 0.606] & 0.686 & 0.558 & 0.057 [0.042, 0.071] & 0.79 & 5 & 753 \\
16 random heads (mean of 10 draws) & 0.529 [0.509, 0.550] & 0.598 & 0.550 & 0.222 [0.201, 0.242] & 0.33 & 55.0 & 1{,}303 \\
\bottomrule
\end{tabular}

\vspace{6pt}
\begin{tabular}{@{}lllllrrr@{}}
\toprule
\shortstack[l]{Heads knocked out in\\the second pass} & F1 [95\% CI] & Precision & Recall & Loop rate [95\% CI] & \shortstack{Baseline\\loops\\removed} & \shortstack{New\\loops} & \shortstack{Forward\\tokens\\per pair} \\
\midrule
Baseline & 0.311 [0.291, 0.331] & 0.378 & 0.294 & 0.082 [0.065, 0.100] & -- & -- & 454 \\
Ours: 16 history heads & 0.333 [0.314, 0.353] & 0.434 & 0.298 & 0.009 [0.004, 0.015] & 0.91 & 2 & 560 \\
\midrule
\multicolumn{8}{@{}l}{\emph{Other head sets}} \\
All 448 heads & 0.310 [0.291, 0.330] & 0.402 & 0.281 & 0.035 [0.024, 0.047] & 0.76 & 15 & 720 \\
16 attention-matched heads & 0.306 [0.286, 0.326] & 0.380 & 0.287 & 0.046 [0.034, 0.060] & 0.66 & 18 & 795 \\
History-head ranks 17--32 & 0.339 [0.320, 0.360] & 0.422 & 0.310 & 0.027 [0.018, 0.038] & 0.78 & 9 & 688 \\
16 random heads (mean of 10 draws) & 0.303 [0.284, 0.322] & 0.365 & 0.291 & 0.096 [0.083, 0.109] & 0.39 & 45.4 & 985 \\
\bottomrule
\end{tabular}
\end{table}

\begin{table}[H]
\caption{Tests of the method against the controls of \cref{tab:k-controls}. The top block gives the method minus the contrast with another head set. The bottom block compares single-pass generation with knocked-out heads against the baseline, and the two kinds of knocked-out heads with each other. $p$ is the $p$-value after Holm correction.}
\label{tab:k-controls-tests}
\centering
\small
\begin{tabular}{@{}llllll@{}}
\toprule
 & & \multicolumn{2}{c}{Qwen3-VL-2B} & \multicolumn{2}{c}{InternVL3.5-2B} \\
\cmidrule(lr){3-4} \cmidrule(lr){5-6}
Comparison & Metric & Difference [95\% CI] & $p$ (Holm) & Difference [95\% CI] & $p$ (Holm) \\
\midrule
\multicolumn{6}{@{}l}{\emph{Ours minus contrast with another head set}} \\
\quad all 448 heads & F1 & +0.058 [+0.046, +0.069] & $<$0.001 & +0.023 [+0.014, +0.033] & $<$0.001 \\
 & Loop rate & $-$0.129 [$-$0.150, $-$0.107] & $<$0.001 & $-$0.025 [$-$0.038, $-$0.013] & $<$0.001 \\
\quad 16 attention-matched heads & F1 & +0.080 [+0.068, +0.092] & $<$0.001 & +0.026 [+0.017, +0.036] & $<$0.001 \\
 & Loop rate & $-$0.172 [$-$0.197, $-$0.147] & $<$0.001 & $-$0.035 [$-$0.048, $-$0.023] & $<$0.001 \\
\quad history-head ranks 17--32 & F1 & +0.011 [+0.003, +0.020] & 0.01 & $-$0.005 [$-$0.014, +0.003] & 0.27 \\
 & Loop rate & $-$0.041 [$-$0.056, $-$0.026] & $<$0.001 & $-$0.019 [$-$0.030, $-$0.008] & 0.002 \\
\quad 16 random heads (mean of 10 draws) & F1 & +0.070 [+0.059, +0.080] & $<$0.001 & +0.030 [+0.022, +0.039] & $<$0.001 \\
 & Loop rate & $-$0.203 [$-$0.224, $-$0.183] & $<$0.001 & $-$0.088 [$-$0.102, $-$0.074] & $<$0.001 \\
\midrule
\multicolumn{6}{@{}l}{\emph{Generation with heads knocked out (single pass, no contrast)}} \\
\quad history heads $-$ Baseline & Loop rate & +0.463 [+0.431, +0.495] & $<$0.001 & +0.376 [+0.343, +0.408] & $<$0.001 \\
\quad random heads (3 draws) $-$ Baseline & Loop rate & +0.047 [+0.031, +0.064] & $<$0.001 & $-$0.020 [$-$0.033, $-$0.009] & 0.002 \\
\quad history heads $-$ random heads & Loop rate & +0.416 [+0.387, +0.446] & $<$0.001 & +0.396 [+0.367, +0.427] & $<$0.001 \\
\bottomrule
\end{tabular}
\end{table}

\begin{table}[H]
\caption{First position at which the output of the method departs from the baseline (1,000 evaluation pairs). Fractions are averaged first within each image. The onset box of a loop is the first box of the repetition at its end, and it exists when the loop ends in a repeated box or in boxes shifted by a constant step.}
\label{tab:k-divergence}
\centering
\small
\begin{tabular}{@{}lrr@{}}
\toprule
 & Qwen3-VL-2B & InternVL3.5-2B \\
\midrule
Pairs whose output changed & 833 of 1{,}000 & 874 of 1{,}000 \\
Images & 759 & 792 \\
\multicolumn{3}{@{}l}{\emph{Position of the first changed token}} \\
\quad inside the coordinates of a box & 0.67 & 0.67 \\
\quad first coordinate of the next box & 0.26 & 0.28 \\
\quad token that closes or continues the list & 0.06 & 0.04 \\
\quad other & 0.00 & 0.01 \\
\multicolumn{3}{@{}l}{\emph{What Ours writes there}} \\
\quad another box & 0.93 & 0.96 \\
\quad closes the list & 0.05 & 0.02 \\
\quad continues a list that the Baseline closes & 0.01 & 0.00 \\
\quad other token & 0.00 & 0.02 \\
Median box of the first change (first box = 1) & 2 & 2 \\
\multicolumn{3}{@{}l}{\emph{Baseline loops}} \\
\quad loops / loops whose output did not change & 251 / 0 & 82 / 0 \\
\quad loops with an onset box & 235 & 69 \\
\quad first change before the onset box & 0.97 & 0.83 \\
\quad first change at the onset box & 0.02 & 0.03 \\
\quad first change after the onset box & 0.01 & 0.14 \\
\quad median boxes from the first change to the onset & 13 & 19 \\
\quad first change closes the list & 0.03 & 0.00 \\
\bottomrule
\end{tabular}
\end{table}

\begin{table}[H]
\caption{Values for the pairs whose baseline output is a loop and for the other pairs (1,000 evaluation pairs, outputs of \maintab{tab:application}, without post-processing). The column \emph{Baseline output} indicates whether the output of the baseline is a loop. \emph{Boxes} is the number of output boxes per pair, and \emph{Correct boxes} is the number of boxes per pair that match a ground-truth object.}
\label{tab:k-loop-pairs}
\centering
\widetab
\begin{tabular}{@{}lllrrrrrrr@{}}
\toprule
Model & Baseline output & Method & Pairs & Boxes & Correct boxes & Precision & Recall & F1 & Loop rate \\
\midrule
Qwen3-VL-2B & loop & Baseline & 251 & 60.8 & 5.98 & 0.300 & 0.447 & 0.269 & 1.000 \\
 &  & History-head contrastive decoding (ours) &  & 19.8 & 6.89 & 0.646 & 0.501 & 0.529 & 0.076 \\
\addlinespace[3pt]
 & no loop & Baseline & 749 & 6.9 & 3.60 & 0.686 & 0.600 & 0.616 & 0.000 \\
 &  & History-head contrastive decoding (ours) &  & 4.8 & 3.39 & 0.739 & 0.572 & 0.622 & 0.000 \\
\midrule
InternVL3.5-2B & loop & Baseline & 82 & 60.7 & 1.27 & 0.108 & 0.093 & 0.066 & 1.000 \\
 &  & History-head contrastive decoding (ours) &  & 24.9 & 1.98 & 0.277 & 0.145 & 0.175 & 0.085 \\
\addlinespace[3pt]
 & no loop & Baseline & 918 & 9.2 & 1.80 & 0.402 & 0.312 & 0.332 & 0.000 \\
 &  & History-head contrastive decoding (ours) &  & 6.7 & 1.80 & 0.448 & 0.312 & 0.347 & 0.002 \\
\bottomrule
\end{tabular}
\end{table}

\begin{table}[H]
\caption{Error types on the 1,000 evaluation pairs. The outputs are scored as generated, without post-processing. \emph{Duplicates} is the fraction of output boxes that overlap an object that is already matched. \emph{Extra} is the number of other boxes per pair that match no object. \emph{Stops early} is the fraction of pairs whose output ended before the limit while objects remained. \emph{Boxes} is the number of output boxes per pair.}
\label{tab:tf-errors}
\centering
\small
\begin{tabular}{@{}lrrrrrrrr@{}}
\toprule
 & \multicolumn{4}{c}{Qwen3-VL-2B} & \multicolumn{4}{c}{InternVL3.5-2B} \\
\cmidrule(lr){2-5} \cmidrule(lr){6-9}
Method & Duplicates & Extra & Stops early & Boxes & Duplicates & Extra & Stops early & Boxes \\
\midrule
Baseline & 0.0327 & 9.30 & 0.562 & 20.4 & 0.0041 & 8.51 & 0.836 & 13.4 \\
Repetition penalty (1.05) & 0.0210 & 5.14 & 0.671 & 15.0 & 0.0030 & 5.91 & 0.889 & 10.0 \\
History-head contrastive decoding (ours) & 0.0024 & 2.10 & 0.803 & 8.6 & 0.0002 & 4.67 & 0.916 & 8.2 \\
\bottomrule
\end{tabular}
\end{table}

\begin{table}[H]
\caption{F1 and loop rate on the 1,000 evaluation pairs by number of objects and dataset, from the outputs of \maintab{tab:application}.}
\label{tab:k-strata}
\centering
\small
\begin{tabular}{@{}llrcccc@{}}
\toprule
 & & & \multicolumn{2}{c}{Baseline} & \multicolumn{2}{c}{Ours} \\
\cmidrule(lr){4-5} \cmidrule(lr){6-7}
Model & Subset & Pairs & F1 & Loop rate & F1 & Loop rate \\
\midrule
Qwen3-VL-2B & 2 to 4 objects (COCO) & 300 & 0.667 & 0.017 & 0.669 & 0.000 \\
 & 5 to 10 objects (COCO) & 300 & 0.470 & 0.157 & 0.533 & 0.000 \\
 & 11 or more objects (COCO) & 200 & 0.374 & 0.615 & 0.512 & 0.040 \\
 & CrowdHuman & 200 & 0.563 & 0.380 & 0.676 & 0.055 \\
 & All & 1,000 & 0.529 & 0.251 & 0.598 & 0.019 \\
\midrule
InternVL3.5-2B & 2 to 4 objects (COCO) & 300 & 0.481 & 0.003 & 0.492 & 0.000 \\
 & 5 to 10 objects (COCO) & 300 & 0.335 & 0.043 & 0.348 & 0.000 \\
 & 11 or more objects (COCO) & 200 & 0.263 & 0.210 & 0.323 & 0.015 \\
 & CrowdHuman & 200 & 0.066 & 0.130 & 0.085 & 0.030 \\
 & All & 1,000 & 0.311 & 0.082 & 0.333 & 0.009 \\
\bottomrule
\end{tabular}
\end{table}

\begin{table}[H]
\caption{Extended version of \maintab{tab:application}. Except for the post-processing rows, the outputs are scored as generated. Both kinds of post-processing are applied with the same rules to both models, and they are separate from the post-processing used to choose the setting. The tuned repetition penalty is 1.1 for Qwen3-VL-2B (already listed above) and 1.03 for InternVL3.5-2B. The $n$ of the no-repeat $n$-gram constraint was tuned on the same 300 pairs. The Random heads row of \maintab{tab:application} is the mean of the three random-head draws. The sampling block uses temperature 0.7, top-$k$ 20, and top-$p$ 0.8 for Qwen3-VL-2B and temperature 1.0 and top-$k$ 50 for InternVL3.5-2B.}
\label{tab:k-extended}
\centering
\widetab
\begin{tabular}{@{}lcccccccc@{}}
\toprule
 & \multicolumn{4}{c}{Qwen3-VL-2B} & \multicolumn{4}{c}{InternVL3.5-2B} \\
\cmidrule(lr){2-5} \cmidrule(lr){6-9}
Method & F1 & Precision & Recall & Loop rate & F1 & Precision & Recall & Loop rate \\
\midrule
\multicolumn{9}{@{}l}{1,000 evaluation pairs} \\
Baseline & 0.529 & 0.589 & 0.561 & 0.251 & 0.311 & 0.378 & 0.294 & 0.082 \\
Repetition penalty (1.05) & 0.577 & 0.675 & 0.558 & 0.147 & 0.326 & 0.409 & 0.296 & 0.036 \\
Repetition penalty (1.1) & 0.580 & 0.702 & 0.538 & 0.079 & 0.311 & 0.403 & 0.276 & 0.028 \\
Repetition penalty (1.2) & 0.556 & 0.722 & 0.491 & 0.012 & 0.247 & 0.341 & 0.212 & 0.008 \\
Repetition penalty (1.03) & -- & -- & -- & -- & 0.330 & 0.411 & 0.303 & 0.051 \\
\bottomrule
\end{tabular}
\end{table}

\begin{table}[H]
\caption{Differences in F1 between history-head contrastive decoding without post-processing and the baseline, the three repetition penalties of \maintab{tab:application}, and the baseline with each kind of post-processing.}
\label{tab:k-diffs}
\centering
\widetab
\begin{tabular}{@{}llll@{}}
\toprule
Model & Ours minus & 1,000 evaluation pairs & 2,351 additional pairs \\
\midrule
Qwen3-VL-2B & Baseline & +0.070 [+0.058, +0.082] & +0.058 [+0.051, +0.065] \\
 & Repetition penalty (1.05) & +0.021 [+0.009, +0.033] & +0.023 [+0.016, +0.030] \\
 & Repetition penalty (1.1) & +0.019 [+0.007, +0.030] & +0.019 [+0.011, +0.026] \\
 & Repetition penalty (1.2) & +0.043 [+0.029, +0.056] & +0.043 [+0.035, +0.051] \\
 & Baseline + duplicate removal & +0.029 [+0.020, +0.039] & +0.022 [+0.016, +0.028] \\
 & Baseline + truncation and duplicate removal & +0.019 [+0.010, +0.027] & +0.013 [+0.007, +0.018] \\
\midrule
InternVL3.5-2B & Baseline & +0.023 [+0.014, +0.031] & +0.022 [+0.017, +0.027] \\
 & Repetition penalty (1.05) & +0.007 [$-$0.005, +0.020] & +0.016 [+0.009, +0.024] \\
 & Repetition penalty (1.1) & +0.023 [+0.009, +0.037] & +0.032 [+0.023, +0.042] \\
 & Repetition penalty (1.2) & +0.086 [+0.071, +0.101] & +0.105 [+0.095, +0.118] \\
 & Baseline + duplicate removal & +0.020 [+0.011, +0.028] & +0.020 [+0.015, +0.025] \\
 & Baseline + truncation and duplicate removal & +0.020 [+0.011, +0.029] & +0.021 [+0.016, +0.026] \\
\bottomrule
\end{tabular}
\end{table}

\begin{table}[H]
\caption{Cost. The left part gives values measured on 40 pairs. The right part gives estimates for the 1,000 evaluation pairs, obtained by multiplying the time per token by the number of output tokens per pair. \emph{Ratio} is relative to the baseline. The tuned values of the repetition penalty and of $n$ are those of \cref{tab:k-extended}.}
\label{tab:k-cost}
\centering
\widetab
\begin{tabular}{@{}llrrrrrrr@{}}
\toprule
 & & \multicolumn{4}{c}{40 pairs, measured} & \multicolumn{3}{c}{1,000 pairs, estimated} \\
\cmidrule(lr){3-6} \cmidrule(lr){7-9}
Model & Method & ms/token & Ratio & Tokens & s/pair & Tokens & s/pair & Ratio \\
\midrule
Qwen3-VL-2B & Baseline & 32.8 & 1.00 & 885 & 29.05 & 690 & 22.6 & 1.00 \\
 & Repetition penalty, tuned & 32.9 & 1.00 & 537 & 17.65 & 385 & 12.7 & 0.56 \\
 & No-repeat n-gram, tuned & 32.9 & 1.00 & 542 & 17.82 & 482 & 15.9 & 0.70 \\
 & History-head contrastive decoding (ours) & 78.1 & 2.38 & 356 & 27.82 & 289 & 22.6 & 1.00 \\
\midrule
InternVL3.5-2B & Baseline & 32.5 & 1.00 & 501 & 16.30 & 454 & 14.8 & 1.00 \\
 & Repetition penalty, tuned & 32.6 & 1.00 & 469 & 15.33 & 387 & 12.6 & 0.86 \\
 & No-repeat n-gram, tuned & 32.6 & 1.00 & 483 & 15.73 & 414 & 13.5 & 0.91 \\
 & History-head contrastive decoding (ours) & 74.9 & 2.31 & 313 & 23.45 & 280 & 21.0 & 1.42 \\
\bottomrule
\end{tabular}
\end{table}

\section{InternVL3.5-2B with a prompt in its own grounding format}
\label{sec:supp-prompt}

The prompt of the main paper (\mainsec{sec:task}) asks for a JSON array of objects with \texttt{bbox\char95{}2d} and \texttt{label}, which follows the grounding format of Qwen3-VL.
Here InternVL3.5-2B receives a prompt in its own grounding format, which marks the target with \texttt{<ref>}, and the experiments of Figs.~\ref{M-fig:premise} to \ref{M-fig:region} and of \maintab{tab:application} are repeated with the same procedures.

\paragraph{Prompt.}
The public documentation of InternVL gives the following grounding prompt.

\begin{Verbatim}[breaklines,breaksymbolleft={},fontsize=\footnotesize,frame=single]
Please provide the bounding box coordinates of the region this sentence describes: <ref><category></ref>
\end{Verbatim}

With this prompt, InternVL3.5-2B outputs exactly one box for each of the 600 evaluation images.
We therefore wrote five prompts in the same format that ask for all objects. On 100 images of the small selection set (\cref{tab:sets}), we chose the one with which the model grounds all objects correctly in the most images (\cref{tab:prompt-candidates}).
The chosen prompt is the following text.

\begin{Verbatim}[breaklines,breaksymbolleft={},fontsize=\footnotesize,frame=single]
Please provide the bounding box coordinates of every separate object this sentence describes: <ref>all visible <category></ref>. Return one [x1,y1,x2,y2] box per object. Do not combine separate objects into one box. Return only the coordinates and no explanation. Use integer coordinates from 0 to 1000, relative to the original image width and height. Return [] if no target is visible.
\end{Verbatim}

The output for this prompt is an array of coordinates of the form \texttt{[[x1, y1, x2, y2], [x1, y1, x2, y2]]}, with no key and no label.
The box text tokens of a box are the tokens of its array, from the opening bracket to the closing bracket.
The token that closes a box also contains the separating comma, and the next token opens the next box, so this output has neither delimiter tokens nor inter-box positions.
Two conditions therefore cannot be measured, the condition of inter-box and selection positions in \mainfig[d]{fig:read} and the condition of delimiter tokens in \mainfig[a]{fig:region}. For the same reason, the knockout that ranks the history heads is applied at the selection position only.

\paragraph{Head sets.}
The two head sets were reselected on the outputs for this prompt with the procedures of the main paper.
The same six localization heads are selected, and 11 of the 16 history heads are the same (\cref{fig:prompt-maps}). Of the 16 history heads of the main paper, 15 rank within the top 24 with this prompt.
Unless stated otherwise, the values of this section use the reselected head sets.

\begin{figure}[H]
\centering
\includegraphics[width=\linewidth]{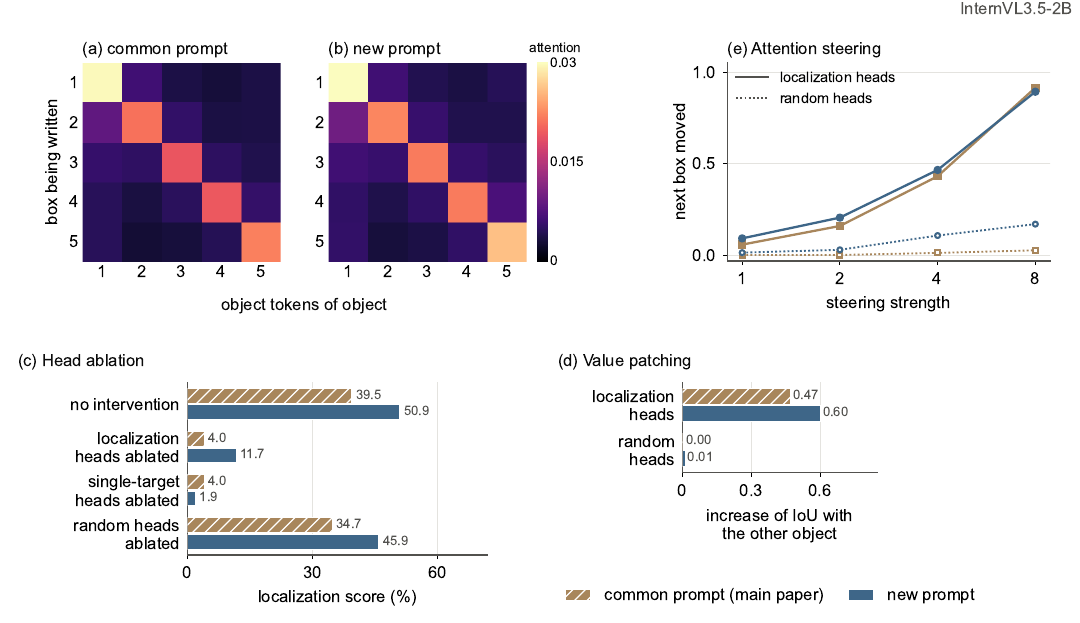}
\caption{Experiments on the localization heads of InternVL3.5-2B with the two prompts, in the layout of \mainfig{fig:premise}. In the figures of this section, common prompt is the prompt of \cref{sec:supp-task}, whose values are those of the main paper, and new prompt is the prompt of this section.}
\label{fig:prompt-premise}
\end{figure}

\begin{figure}[H]
\centering
\includegraphics[width=\linewidth]{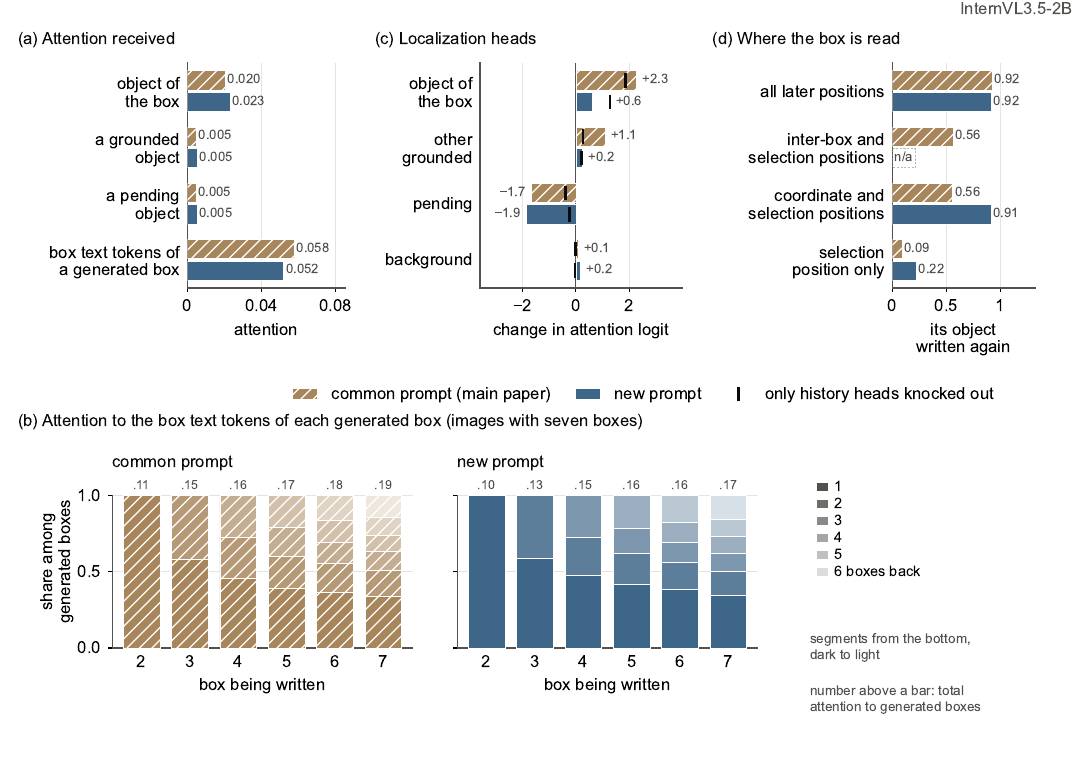}
\caption{Experiments on reading the generated boxes with the two prompts, in the layout of \mainfig{fig:read}. The entry n/a in (d) means that the output for the prompt of this section has no inter-box position.}
\label{fig:prompt-boxes}
\end{figure}

\begin{figure}[H]
\centering
\includegraphics[width=\linewidth]{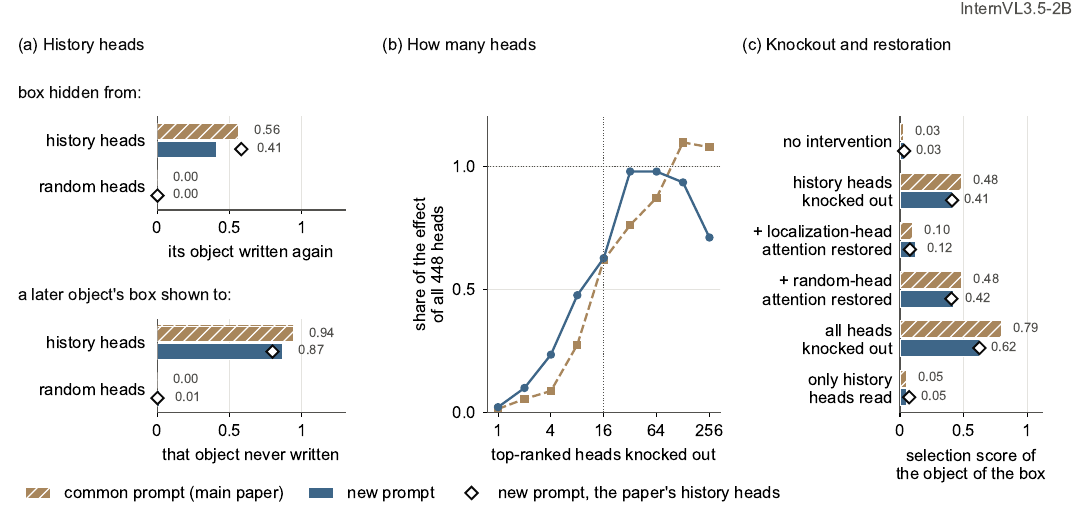}
\caption{Experiments on the history heads with the two prompts, in the layout of \mainfig{fig:heads}. The diamonds give the values obtained when the history heads of the main paper are used on the outputs for the prompt of this section.}
\label{fig:prompt-history}
\end{figure}

\begin{figure}[H]
\centering
\includegraphics[width=0.62\linewidth]{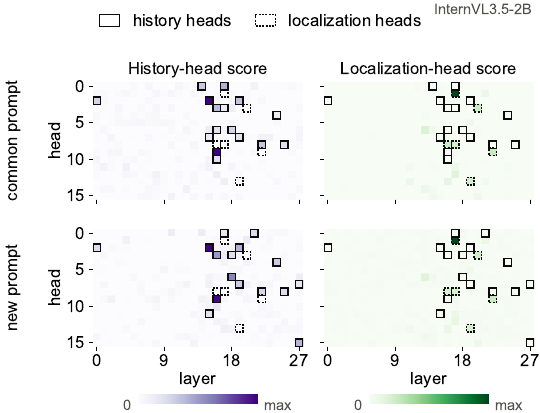}
\caption{The two scores of all 448 heads with the two prompts, in the layout of \mainfig{fig:maps}. The top row is the prompt of \cref{sec:supp-task}, and the bottom row is the prompt of this section. Solid outlines mark the history heads and dotted outlines the localization heads, both selected with the prompt of that row. Each panel is scaled to its own maximum.}
\label{fig:prompt-maps}
\end{figure}

\begin{figure}[H]
\centering
\includegraphics[width=\linewidth]{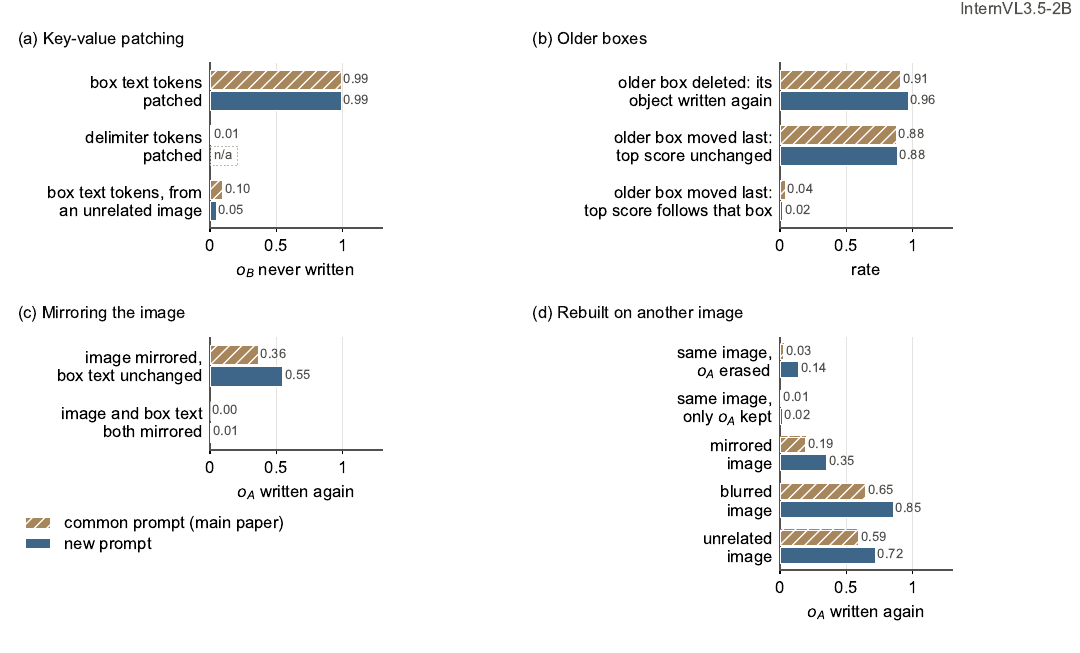}
\caption{Experiments on the location and content of the history with the two prompts, in the layout of \mainfig{fig:region}. The entry n/a in (a) means that the output for the prompt of this section has no delimiter token.}
\label{fig:prompt-content}
\end{figure}

\paragraph{Experiments of the figures.}
\Cref{fig:prompt-premise,fig:prompt-boxes,fig:prompt-history,fig:prompt-content} show the values for the two prompts side by side in the layouts of Figs.~\ref{M-fig:premise}, \ref{M-fig:read}, \ref{M-fig:heads}, and \ref{M-fig:region}. \Crefrange{tab:prompt-premise}{tab:prompt-content} give these values, and \cref{tab:prompt-tests} gives the tests, which were fixed before the runs.
Every comparison that can be measured goes in the same direction as with the prompt of \cref{sec:supp-task}. The comparisons on the history heads also hold when the history heads of the main paper are used on the outputs for this prompt without reselection (\cref{tab:prompt-history}).

The share of the effect carried by the top $k$ heads falls from 0.98 at 32 heads to 0.71 at 256 heads.
When no head can read the box, the attention logit on the object of the box rises less than when only the history heads cannot read it ($+0.64$ against $+1.28$).
Both can be explained if some of the heads that read the box act in the direction opposite to the history heads, and both show again that knocking out all heads does not give an upper bound on the effect.
As in \cref{sec:supp-chain}, the fall of the logits on the pending objects comes mostly from heads other than the history heads.

\paragraph{The comparison of \maintab{tab:application}.}
\Cref{tab:prompt-table1} gives the comparison of \maintab{tab:application} on the 1,000 evaluation pairs.
With the history heads and the setting of the main paper used unchanged, the loop rate falls from 0.054 to 0.000 and F1 rises from 0.386 to 0.404, whereas a contrast with random heads removes far fewer loops and leaves F1 near that of the baseline.
The result is nearly the same when the history heads are reselected with this prompt, and also when the setting is then reselected with the rule of \cref{sec:supp-intervention}, which gives $\alpha=1$ and all positions.

\begin{table}[H]
\caption{The five candidate prompts that ask for all objects, followed by the prompt of \cref{sec:supp-task} in the last row, with the number of images in which InternVL3.5-2B grounds all objects correctly. The 100 images were used to choose the prompt, and the 600 images are the evaluation images.}
\label{tab:prompt-candidates}
\centering
\widetab
\begin{tabular}{@{}l>{\raggedright\arraybackslash}p{9.9cm}rr@{}}
\toprule
 & Prompt & Correct of 100 & Correct of 600 \\
\midrule
Candidate 1 & \texttt{\frenchspacing Please provide the bounding box coordinates of all regions this sentence describes: \textless{}ref\textgreater{}\textless{}category\textgreater{}\textless{}/ref\textgreater{}} & 0 & 0 \\
Candidate 2 & \texttt{\frenchspacing Please detect and provide all bounding box coordinates of \textless{}ref\textgreater{}\textless{}category\textgreater{}\textless{}/ref\textgreater{} in the image.} & 0 & 0 \\
Candidate 3 & \texttt{\frenchspacing Please detect and provide all bounding box coordinates of \textless{}ref\textgreater{}\textless{}category\textgreater{}\textless{}/ref\textgreater{} in the image. Return only \textless{}category\textgreater{}[[x1,\allowbreak{}y1,\allowbreak{}x2,\allowbreak{}y2],\allowbreak{} ...] using integer coordinates from 0 to 1000. Include every visible instance exactly once.} & 1 & 10 \\
Candidate 4 & \texttt{\frenchspacing Please provide the bounding box coordinates of every separate object this sentence describes: \textless{}ref\textgreater{}all visible \textless{}category\textgreater{}\textless{}/ref\textgreater{}. Return one [x1,\allowbreak{}y1,\allowbreak{}x2,\allowbreak{}y2] box per object. Use integer coordinates from 0 to 1000,\allowbreak{} relative to the original image width and height. Return [] if no target is visible.} & 40 & 204 \\
Candidate 5 (selected) & \texttt{\frenchspacing Please provide the bounding box coordinates of every separate object this sentence describes: \textless{}ref\textgreater{}all visible \textless{}category\textgreater{}\textless{}/ref\textgreater{}. Return one [x1,\allowbreak{}y1,\allowbreak{}x2,\allowbreak{}y2] box per object. Do not combine separate objects into one box. Return only the coordinates and no explanation. Use integer coordinates from 0 to 1000,\allowbreak{} relative to the original image width and height. Return [] if no target is visible.} & 46 & 270 \\
\midrule
Prompt of Sec.~A & \texttt{\frenchspacing Locate every visible \textless{}category\textgreater{} in the image. Return only a JSON array with one object per visible instance. Each object must be \char123{}"bbox\char95{}2d":[x1,\allowbreak{}y1,\allowbreak{}x2,\allowbreak{}y2],\allowbreak{}"label":"\textless{}category\textgreater{}"\char125{}. Use integer coordinates from 0 to 1000,\allowbreak{} where [0,\allowbreak{}0] is the top-left and [1000,\allowbreak{}1000] is the bottom-right. Do not merge multiple instances into one box. Return [] only if no instance is visible.} & 34 & 195 \\
\bottomrule
\end{tabular}
\end{table}

\begin{table}[H]
\caption{Values of \cref{fig:prompt-premise}c, d, and e. The values for random heads are the mean of three draws.}
\label{tab:prompt-premise}
\centering
\widetab
\begin{tabular}{@{}llrlr@{}}
\toprule
 & \multicolumn{2}{c}{Prompt of Sec.~A} & \multicolumn{2}{c}{Prompt of this section} \\
\cmidrule(lr){2-3} \cmidrule(lr){4-5}
Condition & value [95\% CI] & $n$ & value [95\% CI] & $n$ \\
\midrule
\multicolumn{5}{@{}l}{(c) Localization score (\%)} \\
\quad no intervention & 39.5 [32.5, 46.6] & 64 & 50.9 [43.8, 57.9] & 64 \\
\quad six localization heads ablated & 4.0 [1.8, 6.7] & 64 & 11.7 [7.2, 16.5] & 64 \\
\quad six heads selected on single-target images ablated & 4.0 [1.8, 6.7] & 64 & 1.9 [0.5, 3.6] & 64 \\
\quad six random heads ablated & 34.7 [28.3, 41.3] & 64 & 45.9 [39.2, 53.3] & 64 \\
\addlinespace[2pt]
\multicolumn{5}{@{}l}{(d) increase in IoU with the other object} \\
\quad localization heads & 0.47 [0.41, 0.53] & 149 & 0.60 [0.53, 0.66] & 146 \\
\quad random heads & 0.00 [$-$0.00, 0.01] & 150 & 0.01 [0.00, 0.02] & 150 \\
\addlinespace[2pt]
\multicolumn{5}{@{}l}{(e) next box moved to the target object} \\
\quad $\beta=1$, localization heads & 0.06 [0.02, 0.10] & 118 & 0.09 [0.05, 0.14] & 150 \\
\quad $\beta=1$, random heads & 0.00 [0.00, 0.01] & 118 & 0.02 [0.00, 0.04] & 150 \\
\quad $\beta=2$, localization heads & 0.16 [0.09, 0.23] & 118 & 0.21 [0.14, 0.27] & 150 \\
\quad $\beta=2$, random heads & 0.00 [0.00, 0.01] & 118 & 0.03 [0.01, 0.06] & 150 \\
\quad $\beta=4$, localization heads & 0.43 [0.35, 0.52] & 118 & 0.47 [0.39, 0.54] & 150 \\
\quad $\beta=4$, random heads & 0.01 [0.00, 0.03] & 118 & 0.11 [0.07, 0.15] & 150 \\
\quad $\beta=8$, localization heads & 0.92 [0.86, 0.96] & 118 & 0.89 [0.84, 0.94] & 150 \\
\quad $\beta=8$, random heads & 0.03 [0.01, 0.05] & 118 & 0.17 [0.13, 0.22] & 150 \\
\bottomrule
\end{tabular}
\end{table}

\begin{table}[H]
\caption{Values of \cref{fig:prompt-boxes}. The last row of (b) is the sum of the mean attention to the six generated boxes and has no interval. The rates in (d) are counted among well-formed outputs. The entry n/a in (d) marks a condition that cannot be formed with the prompt of this section, whose output has no inter-box position.}
\label{tab:prompt-boxes}
\centering
\widetab
\input{supp_tables/prompt_boxes}
\end{table}

\begin{table}[H]
\caption{Values of \cref{fig:prompt-history}. The right columns give the values obtained when the history heads selected with the prompt of \cref{sec:supp-task} are used on the outputs for the prompt of this section. The values for random heads are the mean of three draws. The shares in (b) are ratios of two means and have no interval. In (b), the top $k$ heads of the ranking obtained with each prompt are knocked out. The right columns use the 16 heads of \cref{sec:supp-task} as a fixed set, so they have no entry in (b) (n/a).}
\label{tab:prompt-history}
\centering
\widetab
\input{supp_tables/prompt_history}
\end{table}

\begin{table}[H]
\caption{Values of \cref{fig:prompt-content}. The entry n/a in (a) marks a condition that cannot be formed with the prompt of this section, whose output has no delimiter token.}
\label{tab:prompt-content}
\centering
\widetab
\begin{tabular}{@{}llrlr@{}}
\toprule
 & \multicolumn{2}{c}{Prompt of Sec.~A} & \multicolumn{2}{c}{Prompt of this section} \\
\cmidrule(lr){2-3} \cmidrule(lr){4-5}
Condition & value [95\% CI] & $n$ & value [95\% CI] & $n$ \\
\midrule
\multicolumn{5}{@{}l}{(a) $o_B$ never written} \\
\quad box text tokens patched & 0.99 [0.96, 1.00] & 85 & 0.99 [0.96, 1.00] & 84 \\
\quad delimiter tokens patched & 0.01 [0.00, 0.04] & 85 & n/a & n/a \\
\quad box text tokens, from an unrelated image & 0.10 [0.03, 0.18] & 62 & 0.05 [0.00, 0.11] & 66 \\
\addlinespace[2pt]
\multicolumn{5}{@{}l}{(b) older boxes} \\
\quad older box deleted: its object written again & 0.91 [0.89, 0.93] & 255 & 0.96 [0.95, 0.97] & 364 \\
\quad older box moved last: top score unchanged & 0.88 [0.84, 0.91] & 149 & 0.88 [0.86, 0.91] & 222 \\
\quad older box moved last: top score follows that box & 0.04 [0.02, 0.06] & 149 & 0.02 [0.01, 0.03] & 222 \\
\addlinespace[2pt]
\multicolumn{5}{@{}l}{(c) $o_A$ written again} \\
\quad image mirrored, box text unchanged & 0.36 [0.28, 0.45] & 118 & 0.55 [0.47, 0.62] & 150 \\
\quad image and box text both mirrored & 0.00 [0.00, 0.00] & 118 & 0.01 [0.00, 0.02] & 150 \\
\addlinespace[2pt]
\multicolumn{5}{@{}l}{(d) $o_A$ written again, keys and values rebuilt on a modified or different image} \\
\quad same image, $o_A$ erased & 0.03 [0.00, 0.07] & 104 & 0.14 [0.09, 0.20] & 127 \\
\quad same image, only $o_A$ kept & 0.01 [0.00, 0.03] & 97 & 0.02 [0.00, 0.04] & 120 \\
\quad mirrored image & 0.19 [0.12, 0.27] & 113 & 0.35 [0.27, 0.44] & 139 \\
\quad blurred image & 0.65 [0.56, 0.73] & 113 & 0.85 [0.79, 0.91] & 144 \\
\quad unrelated image & 0.59 [0.49, 0.70] & 86 & 0.72 [0.64, 0.80] & 110 \\
\bottomrule
\end{tabular}
\end{table}

\begin{table}[H]
\caption{Tests with the prompt of this section. The estimate is the difference between two conditions, and $p$ is the $p$-value after Holm correction.}
\label{tab:prompt-tests}
\centering
\widetab
\input{supp_tables/prompt_tests}
\end{table}

\begin{table}[H]
\caption{Comparison on the 1,000 evaluation pairs with the prompt of this section (layout of \maintab{tab:application}). In the top table, contrastive decoding uses the history heads and the setting of the main paper, and the two left columns repeat the values of \maintab{tab:application}. The bottom table uses the history heads reselected with the prompt of this section, with the setting of the main paper ($\alpha=2$) and with the setting reselected with this prompt ($\alpha=1$). The values for random heads are the mean of three draws.}
\label{tab:prompt-table1}
\centering
\widetab
\input{supp_tables/prompt_table1}

\vspace{6pt}
\input{supp_tables/prompt_table1_reselected}
\end{table}

\section{A model built on a different language model: InternVL3-9B}
\label{sec:supp-iv3}

The two models of the main paper are built on language models of the same configuration (\mainsec{sec:discussion}), and so are the two models of \cref{sec:supp-models}.
This section repeats the experiments of Figs.~\ref{M-fig:premise}, \ref{M-fig:read}, \ref{M-fig:heads}, \ref{M-fig:maps}, and \ref{M-fig:region}a and of \maintab{tab:application}, with the procedures of the main paper, on InternVL3-9B~\cite{zhu2025internvl3}, whose language model is not from the Qwen family.
The comparisons that the main paper draws from these figures also hold for this model when the rates are counted as in the main paper.

\begin{figure}[H]
\centering
\includegraphics[width=\linewidth]{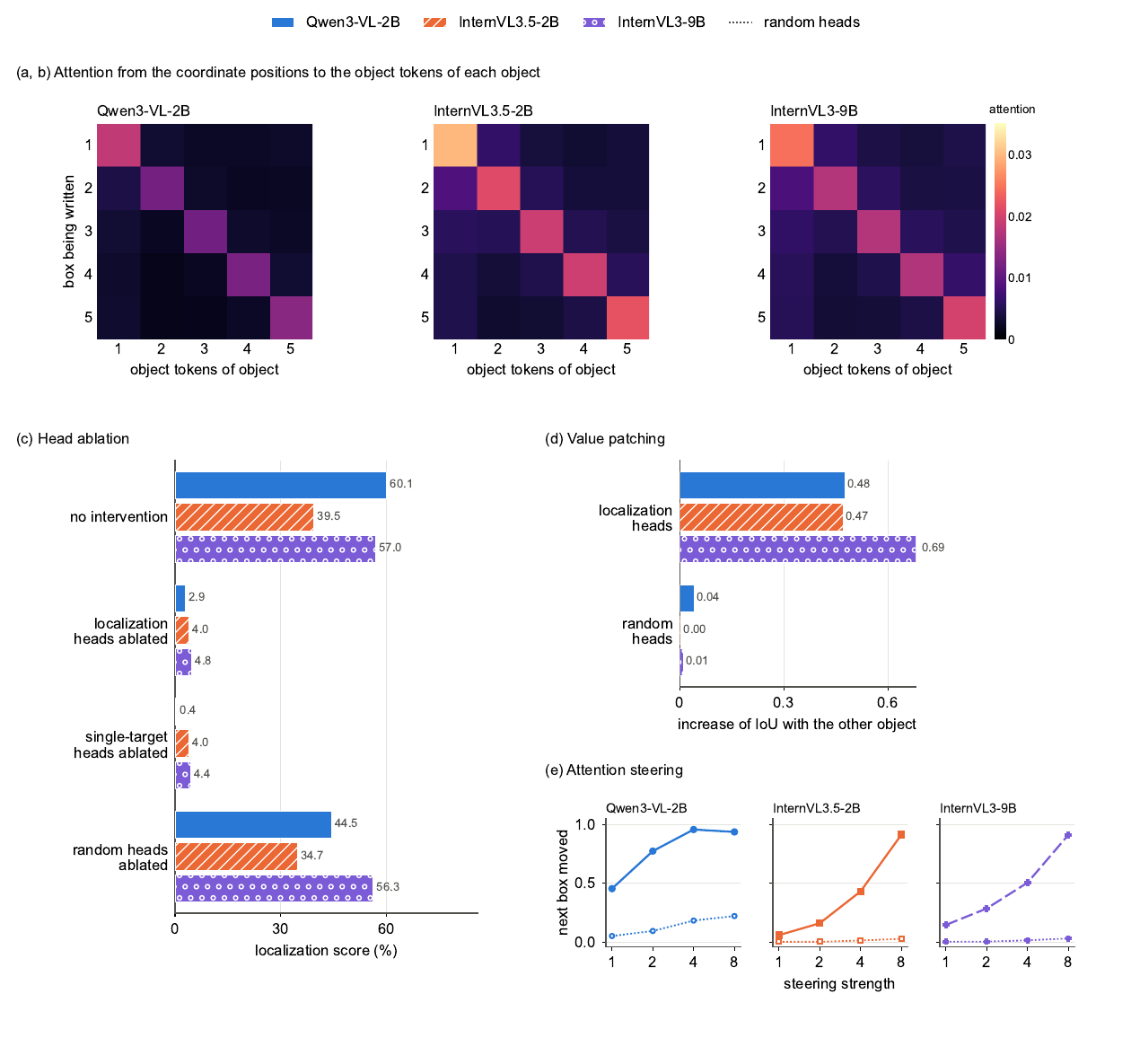}
\caption{Experiments on the localization heads in InternVL3-9B, shown alongside the results for the two models of the main paper (layout of \mainfig{fig:premise}).}
\label{fig:iv3-fig3}
\end{figure}

\begin{figure}[H]
\centering
\includegraphics[width=\linewidth]{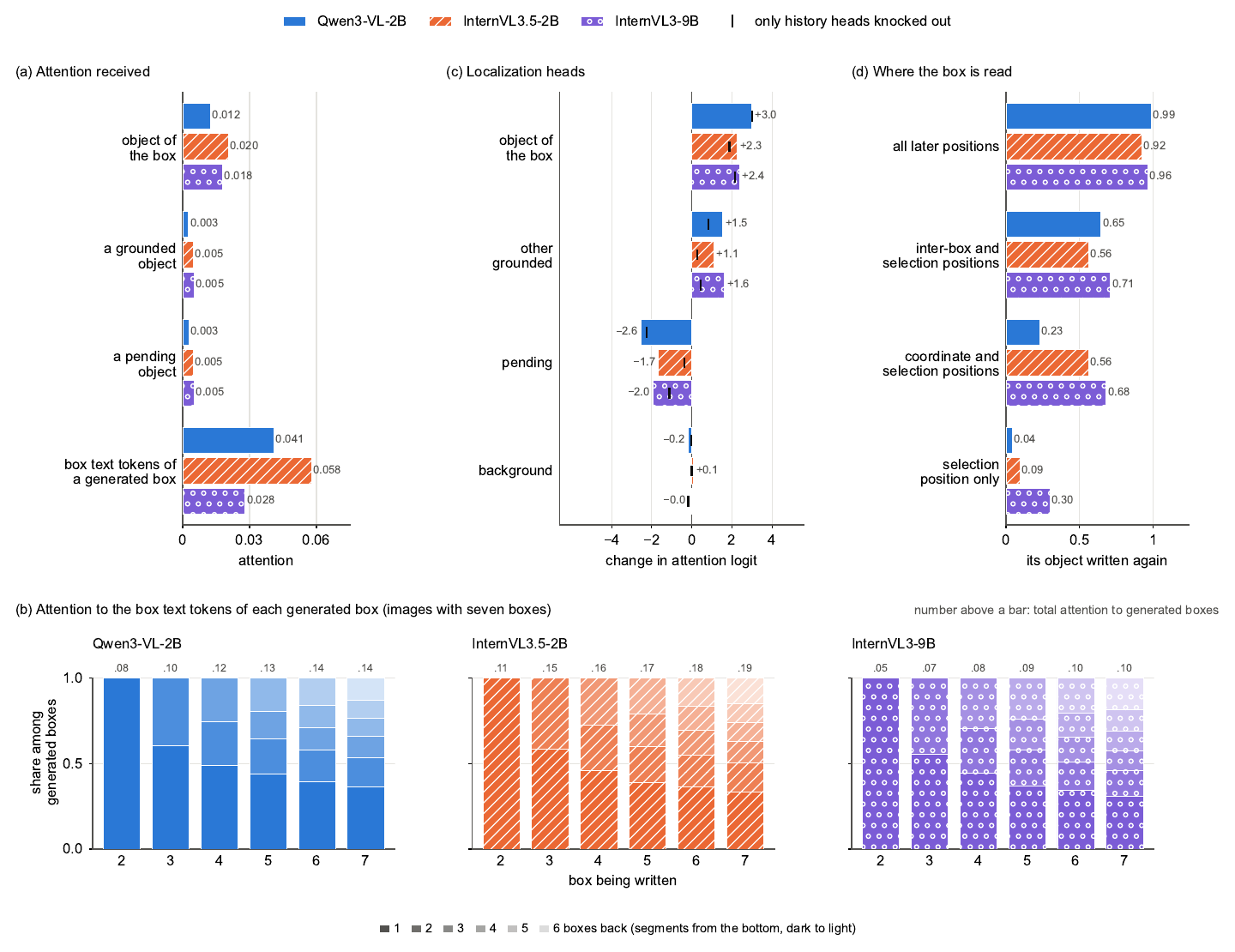}
\caption{Experiments on reading the generated boxes in InternVL3-9B, shown alongside the results for the two models of the main paper (layout of \mainfig{fig:read}). The rates in (d) are counted among well-formed outputs, as in \mainfig[d]{fig:read}.}
\label{fig:iv3-fig4}
\end{figure}

\begin{figure}[H]
\centering
\includegraphics[width=\linewidth]{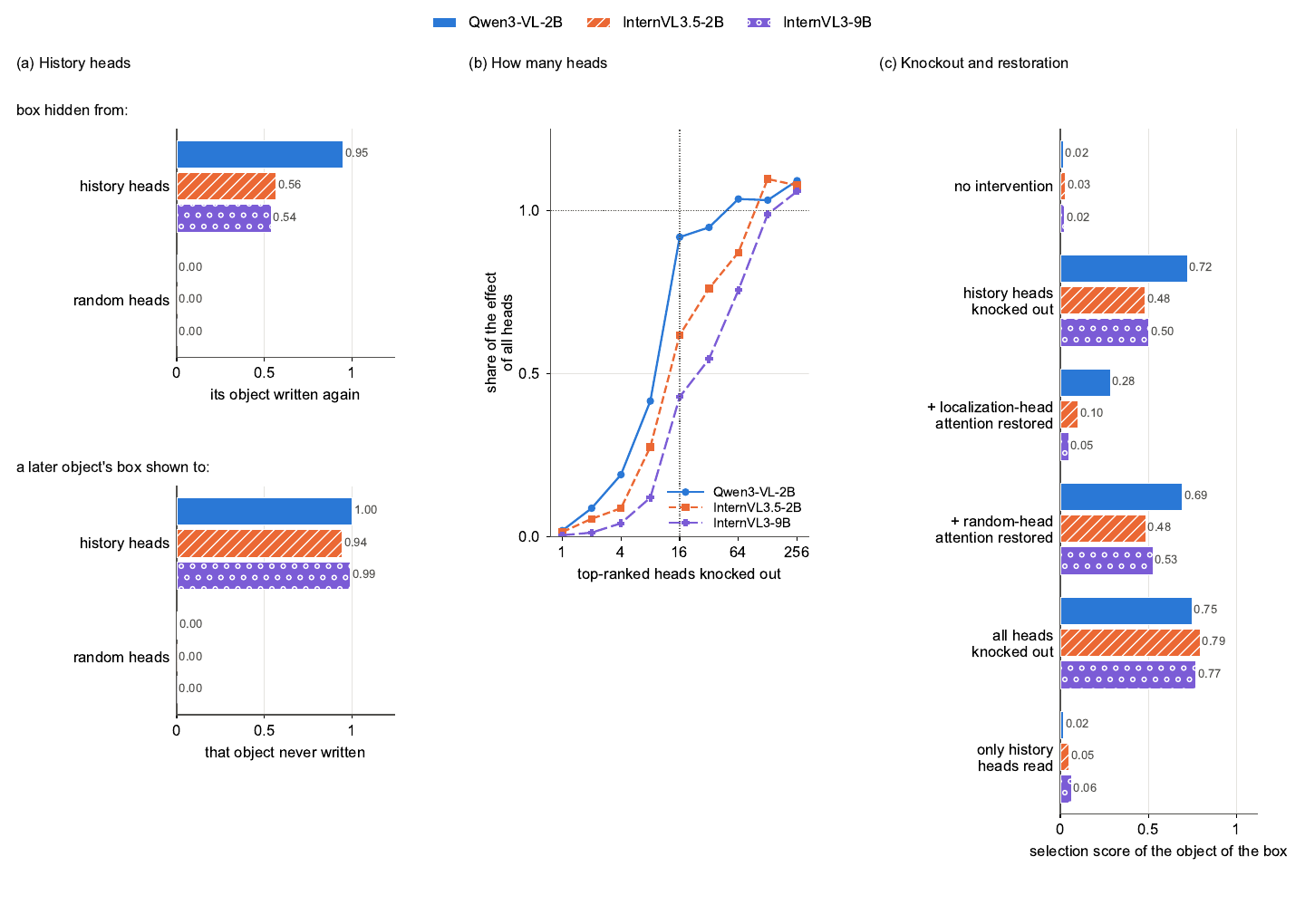}
\caption{Experiments on the history heads in InternVL3-9B, shown alongside the results for the two models of the main paper (layout of \mainfig{fig:heads}). In (b), the vertical dotted line marks 16 heads.}
\label{fig:iv3-fig5}
\end{figure}

\begin{figure}[H]
\centering
\includegraphics[width=\linewidth]{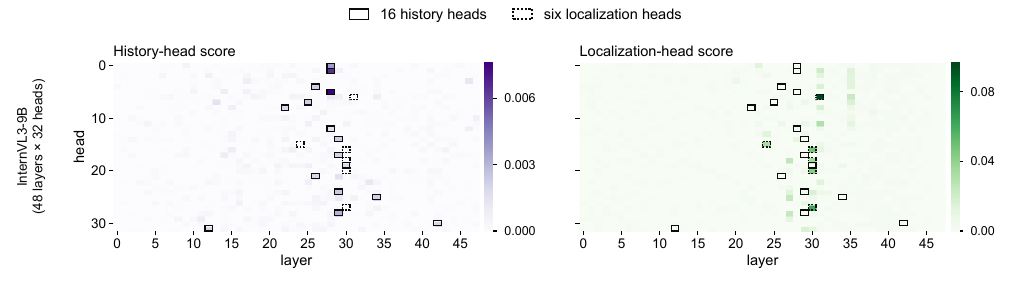}
\caption{History-head score and localization-head score of all 1,536 heads of InternVL3-9B (layout of \mainfig{fig:maps}). Solid outlines mark the 16 history heads, and dotted outlines mark the six localization heads.}
\label{fig:iv3-maps}
\end{figure}

\begin{figure}[H]
\centering
\includegraphics[width=\linewidth]{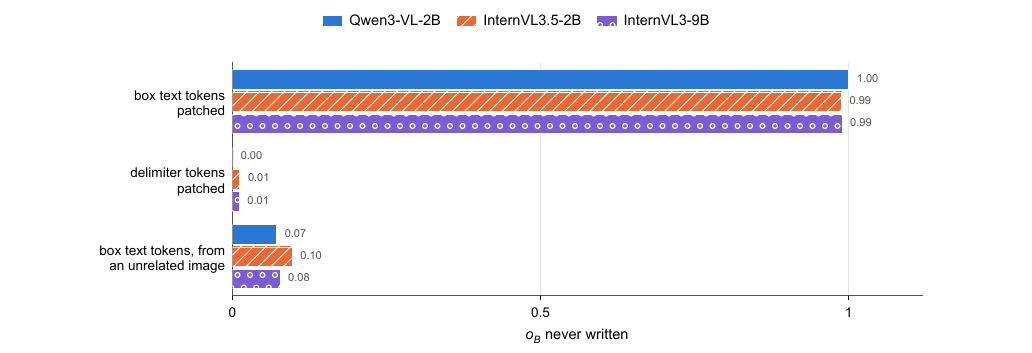}
\caption{Key-value patching in InternVL3-9B, shown alongside the results for the two models of the main paper (layout of \mainfig[a]{fig:region}).}
\label{fig:iv3-fig7a}
\end{figure}

\paragraph{Model and procedure.}
The language model of InternVL3-9B is InternLM3-8B, with 48 layers of 32 heads each (1,536 heads).
The prompt is that of the main paper, and the 16 history heads and the six localization heads were selected with the procedure of the main paper. The two sets share no head (\cref{fig:iv3-maps}).
The model grounds all objects correctly in 0.51 of the 600 evaluation images.
When the 100 images used to select the heads are split into two halves and the heads are selected on each half, the two sets of 16 history heads share 8.6 heads on average, against 0.17 expected by chance.
\Cref{fig:iv3-fig3,fig:iv3-fig4,fig:iv3-fig5,fig:iv3-fig7a} show the results next to those of the two models of the main paper, and \cref{tab:iv3-values,tab:iv3-positions,tab:iv3-formats} give the values.

\paragraph{Localization heads.}
While a box is written, attention from the coordinate positions goes to the object of that box (\cref{fig:iv3-fig3}).
Ablating the six localization heads lowers the localization score from 57.0 to 4.8, whereas ablating six random heads leaves it almost unchanged.
Value patching and attention steering on the localization heads move the written box to the other object, and the same interventions on random heads do not.

\paragraph{The model reads its generated boxes.}
From the coordinate positions, the box text tokens of a generated box receive more attention than the object of the box being written (\cref{fig:iv3-fig4}).
When the second box cannot be read from any later position, its object is written again in 0.96 of the outputs that stay well formed. When it cannot be read at the inter-box positions and the selection position, the rate is 0.71 (\cref{tab:iv3-positions}).
The knockout at the selection position alone already makes the model write the object again in 0.30 of the images, more often than in the models of the main paper. In this model, part of the reading takes place at the selection position.

The first two rates are counted among well-formed outputs, and in these two conditions about two thirds of the outputs run to the token limit. In nearly all of them, the model writes only whitespace after the second box and no further box.

\paragraph{History heads.}
When only the 16 history heads cannot read a box, the model writes its object again in 0.54 of the images. When only the history heads read the box of a later object, the fraction of images in which that object is never written is 0.99. With random heads, both rates are 0.00 (\cref{fig:iv3-fig5}).
Almost all outputs stay well formed when only the history heads cannot read the box, and the first rate is 0.55 over all outputs.
The top 16 heads carry 0.43 of the effect of knocking out all heads, less than in the models of the main paper, and 128 heads, or 8.3\% of all heads, carry almost all of it.
Knocking out the history heads raises the selection score of the object of the box from 0.02 to 0.50. Restoring the attention of the six localization heads brings it back to 0.05, and restoring that of random heads does not lower it.
Necessity and sufficiency, as defined in \mainsec{sec:chain}, are 0.64 and 0.95, close to the values of InternVL3.5-2B.

\paragraph{The history is in the box text tokens.}
When the keys and values of the box text tokens of $b_2$ are patched with those of a run that wrote the box of $o_B$ in that place, $o_B$ goes unwritten in almost every image (\cref{fig:iv3-fig7a}).
Patching the delimiter tokens alone has no such effect, and neither does patching the box text tokens with the keys and values of a run on an unrelated image.

\paragraph{The method of \mainsec{sec:application}.}
With the setting of the main paper, the loop rate is 0.021 for the baseline, 0.000 for the method, and 0.019 for a contrast with random heads (\cref{tab:iv3-table1}).
The corresponding F1 values are 0.500, 0.501, and 0.494.

\begin{table}[H]
\caption{Values for InternVL3-9B behind Figs.~\ref{M-fig:premise}c to \ref{M-fig:premise}e, \ref{M-fig:read}c, \ref{M-fig:heads}a (bottom), and \ref{M-fig:heads}c, and the fractions of \mainsec{sec:chain}.}
\label{tab:iv3-values}
\centering
\small
\input{supp_tables/iv3_values}
\end{table}

\begin{table}[H]
\caption{The experiments of \mainfig[d]{fig:read} and \mainfig[a]{fig:heads} (top) for InternVL3-9B, in the format of \cref{tab:positions} without the \emph{positions} column.}
\label{tab:iv3-positions}
\centering
\widetab
\input{supp_tables/iv3_positions}
\end{table}

\begin{table}[H]
\caption{Values of the experiments of \mainfig[b]{fig:heads} (top) and \mainfig[a]{fig:region} (bottom) for InternVL3-9B. In the top table, \emph{effect} is the increase in the sum of the selection scores of the grounded objects, and \emph{share} is this increase divided by the effect of knocking out all heads. The bottom table gives the fraction of images in which $o_B$ was never written.}
\label{tab:iv3-formats}
\centering
\small
\input{supp_tables/iv3_topk}

\vspace{6pt}
\input{supp_tables/iv3_kv}
\end{table}

\begin{table}[H]
\caption{The comparison of \maintab{tab:application} for InternVL3-9B on the 1,000 evaluation pairs.}
\label{tab:iv3-table1}
\centering
\small
\input{supp_tables/iv3_table1}
\end{table}

\section{Relation to prior and concurrent work}
\label{sec:supp-related}

This section describes, in more detail than Secs.~\ref{M-sec:related} and \ref{M-sec:discussion} of the main paper, how the results relate to the closest studies.

\paragraph{The record of counted objects.}
Haputhanthri et al.~\cite{haputhanthri2026binding} analyzed a VLM that counts objects by pointing at them one at a time and identified search heads that control this serial search. From their interventions they also report that the model has an intrinsic order and keeps a record of the objects it has already counted. They attribute the tracking of objects to the search heads, and they do not examine where the record resides or which components read the points already generated.
For VLMs that write boxes as text, we show where the record resides, in the box text tokens of the generated boxes (\mainsec{sec:where-history}), which heads read it (\mainsec{sec:hh}), and how what they read reaches the localization heads (\mainsec{sec:chain} and \cref{sec:supp-chain}).
In our models, the generated boxes are used as a set and not as an ordered sequence. When older boxes are deleted from the context, their objects are written again, and when an older box is moved to the end, the object with the highest selection score is still the one that the model would have written next (\mainfig[b]{fig:region}).

\paragraph{The corresponding result in language models.}
Yan and Jia~\cite{yan2025promote} showed that when a language model gives several answers to one query in turn, attention reads the tokens of the answers already generated and suppresses those answers, and MLPs amplify this suppression.
Our results extend this to inputs that include an image. The suppression appears in the attention of the localization heads to image regions (\mainsec{sec:lower}), and the record is not determined by the coordinate digits alone but depends on the image (\mainsec{sec:regions} and \mainsec{sec:context}).
The hypothesis of \mainsec{sec:discussion} that the history heads derive from the base language model rests on this correspondence.

\paragraph{Position indices.}
Assouel et al.~\cite{assouel2026symbolic} reported that VLMs bind the features of objects through spatial indices that do not depend on content, which they call position IDs.
The history in our models is tied to the region that the coordinates point to (\mainsec{sec:regions}), and it still works when it is rebuilt on an image from which the object tokens of that object were erased (\mainfig[d]{fig:region}). This fits the view that the record is keyed by location and not by the content of the object.
We did not examine whether the history uses the same representation as position IDs.

\paragraph{Definition of localization heads.}
We use the name localization heads for heads that are selected differently from those of Kang et al.~\cite{kang2025fewheads}.
Theirs are a few heads selected with criteria that use attention alone, without any intervention. Ours are selected by the drop in the likelihood of the coordinates when one head at a time is knocked out (\mainsec{sec:interventions}).

\paragraph{Contrastive decoding against a pass with masked heads.}
Decoding that contrasts the normal pass with a pass in which functionally selected heads are masked has been proposed before. DeCoRe~\cite{gema2025decore} masks the retrieval heads of a language model to reduce hallucination. MaskCD~\cite{deng2025maskcd} masks the heads of a VLM that attend strongly to the image.
The method of \mainsec{sec:application} has the same form.
Unlike in these methods, the heads and the tokens that they are blocked from reading are derived from a causal analysis of the behavior that the decoding targets, which is the avoidance of objects that already have a box. The method does not remove the outputs of the heads and only keeps them from reading the generated boxes, so the two passes are identical until the first box is written. In addition to random heads, the controls include a pass in which all heads are knocked out and a pass in which the knocked-out heads attend strongly to the generated boxes but are not history heads (\cref{sec:supp-intervention}).

\paragraph{Concurrent work on the cause of loops.}
WinARDet~\cite{wang2026winardet} associates box-repetition loops with growing attention to the answers generated so far. On a fine-tuned model, it observes that attention from coordinate tokens to the generated answers increases during generation and rises sharply near the onset of a loop, and it proposes a remedy that requires training.
This evidence is observational, whereas our analysis intervenes on specific heads. When outputs are generated with the history heads unable to read the generated boxes, the loop rate rises to several times that of the baseline (\cref{tab:k-controls} in \cref{sec:supp-intervention}). Reading the generated boxes is needed to avoid repetition.
The two results do not contradict each other, because the total amount of attention to the generated answers and what a few heads read from them are different quantities.
WinARDet measures the attention mass on each part of the context, which it divides into the system prompt, the image, the prompt, and the earlier answers. We did not measure this quantity on our models. The models differ, so a direct comparison is not possible.

\paragraph{Repetition in language models.}
Repetition in the outputs of language models has been analyzed~\cite{xu2022breakloop,hiraoka2025repetition}, and a remedy has been proposed~\cite{xu2022breakloop}.
We study a related form of repetition, that of boxes in the output of a VLM, and identify heads whose reading of the earlier boxes works against it (\cref{sec:supp-intervention}).

\end{document}